%% file: iclr2027_conference.tex
\pdfoutput=1 %

\documentclass{article} %
\usepackage{iclr2027_conference,times}

\input{math_commands.tex}

\usepackage{hyperref}
\usepackage{url}
\usepackage{lipsum}
\usepackage{graphicx}
\usepackage{wrapfig} 
\usepackage{xcolor}
\usepackage{xspace}
\usepackage{booktabs}
\usepackage{multirow}
\usepackage{graphicx}
\usepackage{xcolor}
\usepackage{amssymb}
\usepackage{pifont}
\usepackage{makecell}

\usepackage{}
\providecommand{\cmark}{\textcolor{green!50!black}{\ding{51}}}
\providecommand{\xmark}{\textcolor{gray}{\ding{55}}}

\title{Driving Video Generation from Code-Defined Blocks World with Instance-Level Memory}

\author{%
Min-Seop Kwak$^{3}$\thanks{Work done as a visiting researcher at the University of Michigan.} \quad Hyelin Nam$^{1}$ \quad Yunhao Luo$^{1}$ \quad Praveen Abbaraju$^{2}$ \\
\textbf{Subrata Kumar Kundu$^{2}$ \quad Seungryong Kim$^{3}$ \quad Jeong Joon Park$^{1}$} \\[4pt]
$^{1}$University of Michigan \qquad $^{2}$Astemo Americas, Inc. \qquad $^{3}$KAIST
}

\newif\ifshowrevisions
\showrevisionsfalse
\definecolor{rbtcolor}{RGB}{0,70,200}
\ifshowrevisions
  \newcommand{\rbt}[1]{{\color{rbtcolor}#1}}
  \newcommand{\rbtcolor}{\color{rbtcolor}}
\else
  \newcommand{\rbt}[1]{#1}
  \newcommand{\rbtcolor}{}
\fi
\newenvironment{rbtblock}{\par\rbtcolor}{\par}
\newif\ifshowchanges
\showchangesfalse
\definecolor{chgcolor}{RGB}{230,100,0}
\ifshowchanges
\newcommand{\chg}[1]{{\color{chgcolor}#1}}

\else
\newcommand{\chg}[1]{#1}

\fi

\newcommand{\eg}{e.g.\@\xspace}
\newcommand{\ie}{i.e.\@\xspace}

\newcommand{\ours}{\textbf{DriveBlox}\xspace}

\iclrfinalcopy %
\begin{document}

\maketitle
\lhead{} %

\ifshowrevisions
\vspace{-12pt}
\begin{center}
\end{center}
\vspace{-6pt}
\fi

\begin{abstract}

\input{Writing/0_abstract}
\vspace{-10pt}
\end{abstract}

\begin{figure}[h]
\centering
\includegraphics[width=\textwidth]{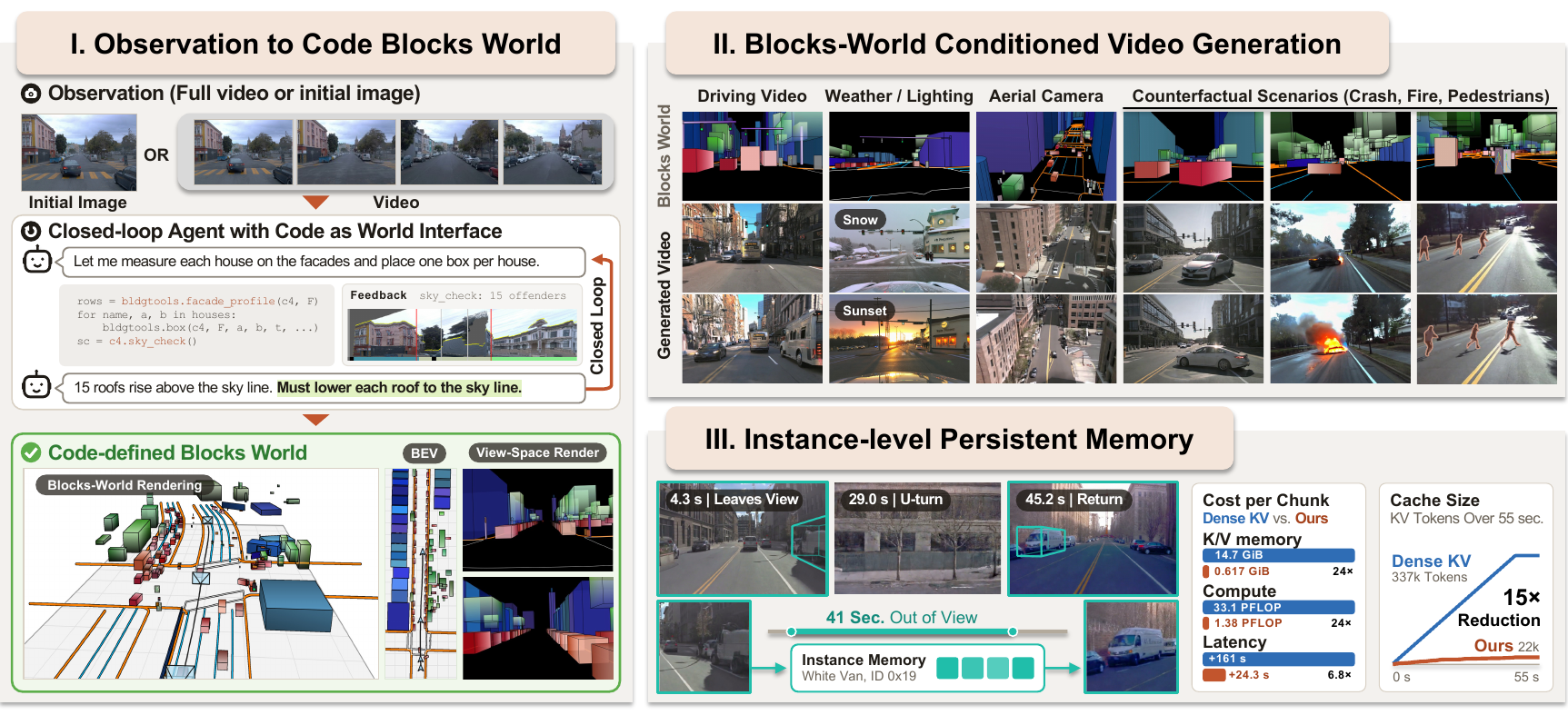}
\vspace{-20pt}
\caption{\textbf{Overview of \ours.} \textbf{(I)} A closed-loop coding agent turns a driving video or image into an editable \chg{code-defined blocks world}. \textbf{(II)} Its rendering conditions a video DiT for weather, camera, and out-of-distribution edits. \textbf{(III)} Per-instance token memory keeps returning objects consistent with 24$\times$ less memory and compute than a dense KV cache.}
\label{fig:teaser}
\vspace{-10pt}
\end{figure}

\input{Writing/1_introduction}
\input{Writing/2_related_work}
\input{Writing/4_methodology}

\input{Writing/5_experiments}

\input{Writing/6_conclusion}

\newpage

\subsection*{Reproducibility statement}

We have made every effort to ensure that our results can be reproduced. \ours{} builds on a publicly released video diffusion backbone and is trained exclusively on public driving datasets. The main paper and appendix describe the blocks-world curation pipeline\chg{ and the coding agent}, the model architecture, the training and sampling settings, and the \chg{instance-level} KV caching mechanism, together with all evaluation metrics, baseline settings, and benchmark construction. We will publicly release our code, curated data, and evaluation benchmarks upon publication.

\subsection*{Use of large language models}
We used large language models (LLMs) as assistants for writing and evaluation experiment-level engineering. For writing, LLMs helped polish author-written text and draft figure captions and table layouts, which the authors revised. For experiments, an LLM-based coding assistant helped implement evaluation and plotting scripts, launch and monitor inference and metric jobs on our cluster, and assemble result tables and qualitative figures under the authors' direction. LLMs were not used to conceive the research questions, design the method, or choose the evaluation protocols; all such decisions, the interpretation of results, and the selection of reported examples were made by the authors, who verified every reported number and figure against the underlying outputs and take full responsibility for the paper's content.

\bibliography{iclr2027_conference}
\bibliographystyle{iclr2027_conference}

\input{appendix}

\end{document}

%% file: math_commands.tex
\usepackage{amsmath,amsfonts,bm}

\def\eqref#1{equation~\ref{#1}}
\def\1{\bm{1}}

\DeclareMathAlphabet{\mathsfit}{\encodingdefault}{\sfdefault}{m}{sl}
\SetMathAlphabet{\mathsfit}{bold}{\encodingdefault}{\sfdefault}{bx}{n}

%% file: Writing/0_abstract.tex
Video generative models promise driving simulators that can render arbitrary traffic scenarios, but this requires both precise control over the scene and consistency across long rollouts. Existing driving generators condition only on traffic participants and road layout, leaving the static world, and with it the ego motion, underspecified, while frame-level memories grow quickly and cannot tell which cached tokens belong to which instance. We present \ours{}, a driving video diffusion model conditioned on a \emph{code-defined blocks world}, a controllable abstraction of the world defined in code that a closed-loop coding agent builds from a single image or video. This representation densely specifies both instance motion and the ego trajectory, and enables instance-level KV caching: each instance's tokens are cached from its most complete observations and re-embedded where its block projects when it reappears, attending to far fewer tokens than frame-level caching. \ours{} achieves the most accurate instance placement and ego-motion control among driving generators with competitive visual quality, faithfully places vehicles performing unseen maneuvers such as spin-outs, and substantially improves the identity consistency of returning vehicles. Project page: \url{https://minseop-kwak.github.io/DriveBlox/}.

%% file: Writing/1_introduction.tex
\section{Introduction}

\chg{In recent years, video diffusion models have become powerful generators of photorealistic content, with various uses ranging from simple video creation to full-on world simulators~\citep{bruce2024genie, agarwal2025cosmos} modeling real-life interactions. One of their most promising applications is driving simulation, where arbitrary traffic scenarios could be rendered, including out-of-domain, counterfactual and safety-critical cases for which real data are scarce and difficult to collect. Text prompts alone prove to be too coarse a control for such a purpose --- a driving simulator should ideally have explicit control over various instances within the scene, while remaining robust and consistent under long-term generation as chunk rollouts grow lengthy.}

To address these issues, prior works add explicit conditions such as dense per-frame maps~\citep{zhang2023adding, chen2023control} and point trajectories~\citep{geng2025motion}, while some driving generators~\citep{gao2025magicdrivev2, mei2024dreamforge} combine separately encoded BEV maps, 3D boxes, and camera poses for enhanced controllability. However, many limitations remain: they allow control over traffic participants and road layout, but leave the static surroundings unspecified, limiting both ego-motion accuracy and the diversity of the environment in which the scene unfolds. These conditions also derive from annotated recordings: building a new scene requires manual annotation or ground-truth sensor data, which is slow and costly to obtain. Lastly, long videos are generated chunk by chunk, so staying consistent across chunks requires a memory of past context. Existing methods cache KV tokens at the frame level~\citep{ji2025memflow, yu2025context}; their caches therefore grow quickly over a rollout and must be pruned, and these methods have difficulty identifying which tokens belong to which instance when multiple instances of the same class, such as vehicles or pedestrians, are present within the scene.

In this light, we propose \ours~(Fig.~\ref{fig:teaser}), a real-to-sim-to-real pipeline for driving simulation: it abstracts a single image or a video into a \emph{code-defined blocks world}, in which every static and dynamic instance is an editable 3D block, and renders that world back into photorealistic video. Our pipeline has two components. For real-to-sim abstraction, an LLM agent uses a \textbf{persistent code as its 3D world interface}, iterating in a closed loop with off-the-shelf models as perception tools to construct the code-defined blocks world from a single image or a video. For sim-to-real generation of blocks worlds that the user edits or constructs, we employ a video diffusion model~\citep{ali2025world} conditioned on view-space renderings of the blocks world. Within this model, we introduce \textbf{instance-level KV caching}: since every block carries an explicit identity and pose, we cache each instance's tokens from its most complete observations and, when it reappears, re-embed them where its block now projects, attending to roughly $24\times$ fewer tokens than with frame-level caching.

We find that grounding video generation in the blocks world condition gives the model precise controllability and zero-shot generalization capability to out-of-distribution scenarios. Because the rendered blocks world anchors the layout and structure of the generated scene within a plausible domain, the model can focus on the finer details of the driving scene, making it robust to difficult, sensitive ego-camera motions and enabling it to generate realistic counterfactual scenarios and viewpoints without being finetuned on them. Across various datasets, \ours{} achieves the most accurate instance placement and ego-motion control among driving video generators while maintaining competitive visual quality, places vehicles performing unseen maneuvers such as spin-outs at their commanded locations in 98.1\% of frames, and raises the re-identification accuracy of returning vehicles to 45.6\%, from at most 11.0\% for the baselines. Since the \chg{code-defined} blocks world is all the model requires, new scenes can be composed \chg{and edited} directly \chg{in code}, while an optional initial frame enables instance-level editing and extension of real footage.

%% file: Writing/2_related_work.tex
\section{Related Work}
\vspace{-5pt}

\subsection{Driving-Scene Video Diffusion Models}
\vspace{-5pt}
Advances in video diffusion models~\citep{ho2022video, blattmann2023stable, yang2024cogvideox, wan2025wan} have motivated their use for controllable driving-scene generation, where structured conditions offer more explicit control over scene layout and motion than text prompts.
\rbt{The MagicDrive lineage~\citep{gao2023magicdrive, gao2025magicdrivev2}, Panacea~\citep{wen2024panacea}, and DreamForge~\citep{mei2024dreamforge} condition multi-view driving video generation on BEV maps, 3D bounding boxes, and camera parameters.}
\rbt{
Other methods add sparse visual features, \chg{object} poses, and ego-motion cues~\citep{hassan2025gem, rahimi2026mad}.
For view-aligned geometric conditioning, InstaDrive~\citep{yang2025instadrive} combines projected boxes with depth for spatial alignment and occlusion modeling, while StreetCrafter~\citep{yan2025streetcrafter} uses colorized LiDAR renderings for camera-controlled street-view synthesis, which requires the LiDAR scans of an existing recording.
}
More recently, Cosmos~\citep{agarwal2025cosmos} and SWM~\chg{\citep{seo2026grounding}} provide video foundation models for world simulation, while OmniDreams~\citep{nvidia2026omnidreams} targets action-conditioned driving simulation. 
\rbt{
Our view-space blocks-world condition instead renders static and dynamic instances jointly as 3D blocks, extending control to the static surroundings.
Unlike feature tokens or LiDAR renderings, it requires no sensor data and can be edited directly by users or LLM agents.
}

\subsection{Explicit Scene and Motion Control in Generative Models}
\vspace{-5pt}
Prior work introduces structured visual conditioning for more precise control over generated scenes and motion, such as dense per-frame maps~\citep{zhang2023adding, kwak2026aligned} or sparse point trajectories~\citep{geng2025motion}.
For 3D spatial control, CC3D~\citep{bahmani2023cc3d} conditions scene generation on top-down semantic layouts derived from object bounding boxes.
Recently, the method of using code itself as a controllable world model, dubbed \textbf{code world models}, has been introduced\chg{,} representing the scene as an executable program that an LLM agent writes and revises. Code2Worlds~\citep{zhang2026code2worlds} retrieves and generates object assets for 4D world generation, and ChatSim~\citep{wei2024chatsim} edits driving scenes by inserting external digital assets.
Concurrent works pair a code world with a video model as the renderer and condition it on coarse primitives or oriented boxes~\citep{chen2026codeworldmodel, huang2026programmable}, but are demonstrated mainly in game environments using pre-defined assets.
We show that a blocks-level abstraction suffices for real driving scenes: our closed-loop \chg{coding} agent builds the blocks \chg{code} world directly from observations, including the static surroundings, leaving appearance to the video model.

\subsection{Long-Term Consistency in Video Generation}
\vspace{-5pt}
\label{rel:ar}
World models require extended video generation to represent environments as they evolve. A common approach generates videos autoregressively, conditioning each new chunk on previously generated content~\citep{song2025history, henschel2025streamingt2v, chen2024diffusionforcing, yin2025causvid, huang2026self, zhang2025framepack, yang2025longlive}, as in the chunk-wise generator MAGI-1~\citep{sandai2025magi1} and the driving world model Epona~\citep{zhang2025epona}. As separate chunk-generation calls do not retain past attention states, consistency beyond the most recent frames requires explicit memory, typically realized by caching, compressing or routing past context~\citep{guo2025long, yu2025context}. MemFlow~\citep{ji2025memflow} selectively retrieves historical KV features, while geometry-indexed memories~\citep{xiao2026worldmem, li2025vmem, wu2026video} retrieve whole past views by their camera overlap with a largely static scene.
\rbt{
Instance-level consistency is also explored through instance-masked attention in ConsisDrive~\citep{yang2026consisdrive} and flow-guided feature propagation in InstaDrive~\citep{yang2025instadrive}, but both keep instance identity consistent only within a single generation window, while the earlier frames remain in context.
Our \chg{code-defined blocks world} instead uses instance identities and geometry to retrieve and spatially align cached KV tokens across chunks, with over an order of magnitude less memory than full-frame caching.
}

%% file: Writing/4_methodology.tex
\section{Method}

\vspace{-5pt}
\subsection{Observation to Code-Defined Blocks World using closed-loop agents}
\label{Sec:pipeline}

Our real-to-sim pipeline aims to faithfully convert a real-world observation into a code world that is controllable at the instance level and physically grounded, yet can still be rendered photorealistically. Our approach differs from neural reconstruction methods based on 3DGS~\citep{yan2024street, chen2025omnire}: rather than recovering the detailed geometry and appearance of a static scene, we seek an \emph{abstract representation} of the real world that is intuitive and inexpensive to control, yet preserves its spatial accuracy and relevant physical properties. Our work also differs from recent approaches that use LLM agents (\eg, GPT-6 Astra~\citep{openai2026gpt6astra}) to reconstruct a scene explicitly from 3D object models~\citep{li2026lego}: our method relies on neither a specific graphics engine nor an asset library and does not aim to reconstruct the world in full detail; instead, it represents the world as a blocks-level abstraction purely in code, at a fraction of the cost. We find this abstraction sufficient for our goal: a single block per instance reliably preserves the scene's structure and each object's layout, identity, and motion, which a generative model can then render faithfully and photorealistically.

In this light, we propose \textbf{\chg{code-defined blocks world}}, constructed from an observation (\ie, a single initial image or a video) by \chg{a closed-loop coding} agent operating in a persistent Python kernel, following SpatialClaw~\citep{cho2026spatialclaw}. SpatialClaw shows that agents operating in a persistent kernel are effective for visual perception; we find this design also well suited to abstract 3D scene reconstruction, since the kernel keeps the blocks world in memory while the agent iterates through perceiving, building, observing, and revising it to match the given observation as precisely and accurately as possible.

\begin{figure}[t]
\includegraphics[width=1\textwidth]{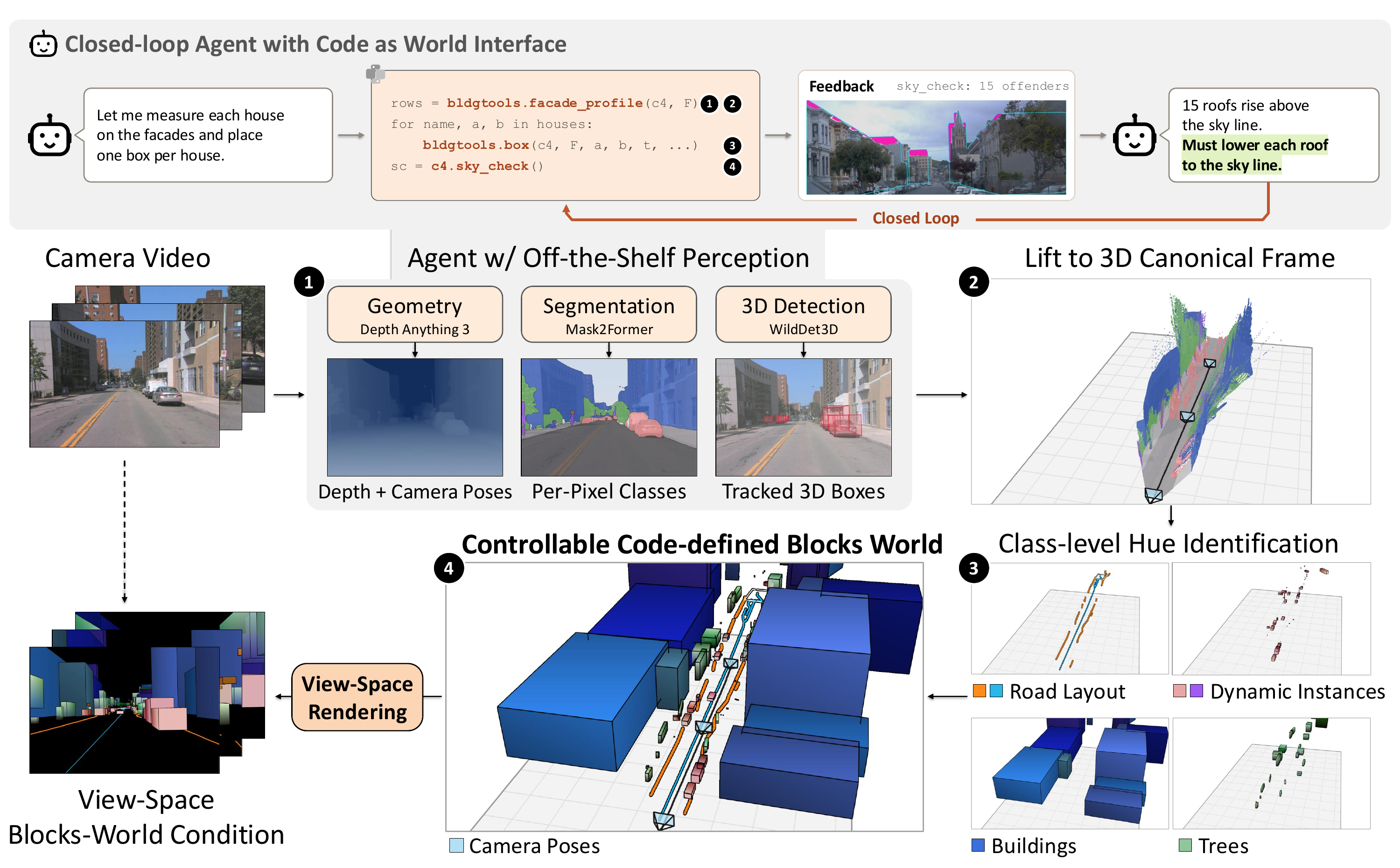}
\vspace{-20pt}
\caption{\chg{\textbf{Observation to code-defined blocks world.} A closed-loop coding agent runs perception tools \protect\ding{182}, lifts their outputs to 3D \protect\ding{183}, separates classes \protect\ding{184}, and fits one block per instance \protect\ding{185}, revising from rendered feedback. The world is rendered into each view as the condition.}}
\label{fig:main}
\vspace{-15pt}
\end{figure}

Specifically, a blocks-world construction run is initialized by a Markdown brief (target world, rules, tool API) and a single command that starts the persistent kernel. The kernel loads the input frames with precomputed outputs of off-the-shelf perception models (\eg, depth and camera poses from DA3~\citep{lin2025depth}, instance masks from SAM3~\citep{carion2026sam}, fully detailed in Appendix Sec.~\ref{app:perception}). The detection and segmentation models also stay loaded, so the agent can call them as tools whenever it deems necessary. The agent builds the world in a fixed order, from camera, ground, and road to buildings and then dynamic objects, fitting progressively smaller instances aligned with the world and with instances built in earlier steps. It then runs an audit--fix loop: it audits blocks-world renderings at three scales (scene-level scale, close-up region scale, instance-level scale) then triages problems into five severity levels by the predefined criteria. It then fixes the issues in order of severity, reassessing each fix after its completion, until no problem exceeds a severity cutoff.

We find that general skills emerge as the agents build their own tools for assessment and construction: we collect the tools and procedures that agents independently re-implemented across scenes, \eg, lifting image points to 3D along camera rays. Each skill is stored permanently in a shared library (Appendix Sec.~\ref{app:skills}) in its simplest form, a short general function that only proposes or reads, from which the agent composes scene-specific procedures, so that it generalizes to new scenes. Together, these keep our blocks-world construction cheap: blocks require no 3D assets, warm models and shared skills replace hand-derived geometry, and one combined rendering per change reduces model calls, the dominant cost. Compared with a Blender agent using 3D assets, our pipeline uses 39\% fewer input tokens and runs 2.0$\times$ faster, with matching or better accuracy on most metrics (Tab.~\ref{table:agent_cost}).

\vspace{-10pt}

\paragraph{Rendering into view space.}
To condition the video model, we render the \chg{code-defined blocks world} into each camera view \chg{as the blocks-world condition}, using a z-buffer for occlusion.
Blocks are colored by a class-level hue band plus a deterministic per-instance offset within $\pm 30^{\circ}$, so both class and instance are recoverable.
\rbt{The model sees only this condition, a text prompt, and optionally the real first frame. Training and evaluation \chg{code-defined blocks worlds} come from dataset 3D boxes and HD maps; without annotations, \chg{the coding agent} builds them from a single image or video.}

\subsection{Model Architecture and Training}
\label{Sec:training}
We train a ControlNet-style~\citep{zhang2023adding} control branch on a frozen Cosmos-Predict2.5~\citep{ali2025world} backbone, conditioned on the \chg{blocks-world condition}, with the standard rectified-flow objective:
\begin{equation}
  \mathcal{L} \;=\;
  \mathbb{E}_{x_0,\,\epsilon,\,\tau}
  \Bigl[\,
    \bigl\|\,
      v_\theta\bigl(x_\tau,\,\tau,\,C\bigr)
      \;-\;(\epsilon - x_0)
    \bigr\|_2^2
  \Bigr],
  \qquad
  x_\tau = (1-\tau)\,x_0 + \tau\,\epsilon,
  \label{eq:flow_loss}
\end{equation}
where $x_0$ is the clean video latent, $\epsilon \sim \mathcal{N}(0, I)$, $\tau \in [0,1]$ is the flow time, and $C$ is the \chg{blocks-world condition}. Following an injection sweep, we attach control blocks only to base layers 4--10, where the control signal is absorbed most effectively. 

To handle both unconditional and conditional generation, we apply initial-frame dropout: with 50\% probability, the first latent frame of $x_0$ is provided as a conditioning initial frame. The branch thus learns either to synthesize a clip from the blocks-world layout $C$ alone, or to extend a given observation, enabling image-to-video generation and video editing. It also enables long-horizon rollout: as the frozen backbone has a fixed temporal RoPE horizon, we generate autoregressively in overlapping chunks, feeding each chunk's final frame back as the clean initial frame of the next, while the \chg{blocks-world condition} carries the ego-motion state and scene layout. 

\subsection{Long-term Object Consistency via Instance-level KV Caching}
\label{Sec:instance}

\begin{figure}[t]
\includegraphics[width=1\textwidth]{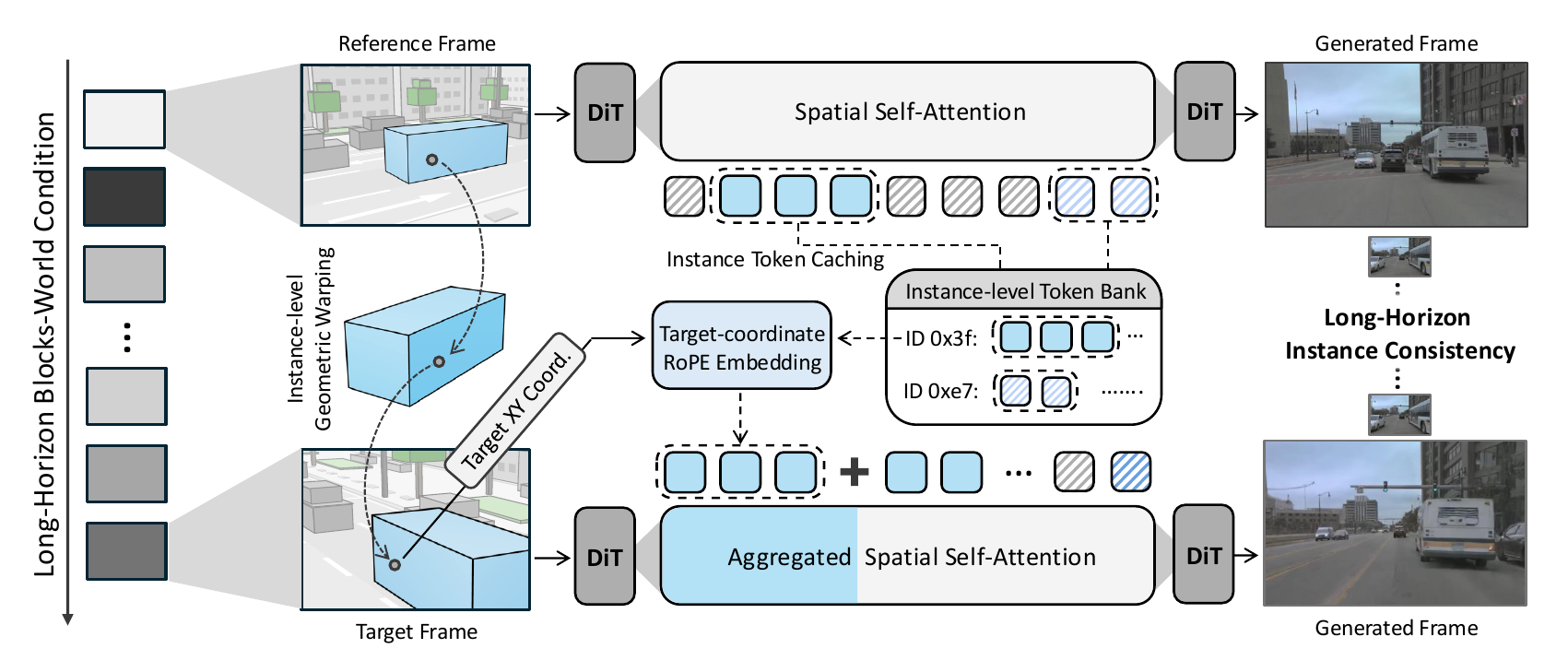}
\vspace{-20pt}
\caption{\textbf{Instance-level KV caching.} \emph{Caching} (top): in a generated chunk, the keys and values of each instance's tokens, taken from 4 frames where its block is most visible, are stored in a token bank indexed by instance ID. \emph{Reading} (bottom): when the instance reappears in a later chunk, its cached tokens' RoPE embeddings are re-embedded with the instance block's corresponding position in the target frame, and appended to the chunk's instance tokens for per-instance aggregated attention.}
\label{fig:kv_caching}
\vspace{-15pt}
\end{figure}

We propose instance-level KV caching, which maintains per-instance key-value entries across generation chunks using the known location and orientation of every block. Without memory, our model loses instance identity across chunk boundaries: a vehicle that leaves the view and returns in a later chunk has a different appearance, a problem shared with the autoregressive video models of Sec.~\ref{rel:ar}. Frame-level KV caching~\citep{yu2025context} mitigates this at a high memory cost, yet fails in scenes with many instances, where the model struggles to associate cached key-value pairs with the correct instance. Our \chg{instance-level} KV caching (Fig.~\ref{fig:kv_caching}) instead exploits the explicit per-instance identity and geometry of the blocks: the model caches each instance's tokens from its most visible observations in previous chunks and retrieves them whenever the instance reappears. As each instance contributes only a handful of highly informative tokens rather than entire frames, the cache is compact enough to persist throughout generation, enabling instance-consistent long-horizon rollout.

\paragraph{Instance-level KV token memorization.}
Let $\mathcal{I}$ denote the set of instances in a generated chunk, read from its \chg{blocks-world condition}. For each instance $i \in \mathcal{I}$, we select the tokens it owns at its most visible observations, determined by the box-surface completeness in each frame's rendered blocks world. We store their post-norm, pre-RoPE keys and values at diffusion timestep $t=0$, together with their box-local 3D surface coordinates, as the instance's bank entry $\mathcal{B}_i$:
\begin{equation}
  \mathcal{B}_i \;=\;
  \bigl(\,K_i,\; V_i,\; P_i\,\bigr),
  \qquad
  K_i, V_i \in \mathbb{R}^{N_i \times d},
  \qquad
  P_i \in [-1,1]^{N_i \times 3},
  \label{eq:kv_bank}
\end{equation}
where $N_i$ is the number of retained tokens for instance $i$, and each row of $P_i$ is the normalized box-local 3D coordinate of the token. The bank $\mathcal{B} = \{\mathcal{B}_i\}_{i \in \mathcal{I}}$ persists across all subsequent chunks.

\paragraph{Instance-aware KV token reading.}
When generating chunk $c$, the set of recurring instances $\mathcal{I}_c \subseteq \mathcal{I}$ is read directly from the chunk's \chg{blocks-world condition}. For each such instance $i \in \mathcal{I}_c$, its stored keys are retrieved from $\mathcal{B}_i$ and re-embedded at the RoPE positions of their locations in the target frame, obtained by mapping $P_i$ into the canonical world frame through the instance's box transform $\mathbf{T}_i^{\,c}$ and projecting the result into the token grid:
\begin{equation}
  \hat{K}_i \;=\;
  \mathrm{RoPE}\Bigl(K_i,\;
    \bigl(\,
      \underbrace{t_{\mathrm{obs}} - \Delta}_{\text{temporal}},\;
      \underbrace{%
        \bigl\lfloor \pi(\mathbf{T}_i^{\,c} P_i) \bigr\rceil
      }_{\text{spatial}}
    \,\bigr)
  \Bigr),
  \label{eq:rope_warp}
\end{equation}
where $\pi(\cdot)$ denotes camera projection into token-grid coordinates, $\lfloor\cdot\rceil$ rounds to the nearest token cell, $t_{\mathrm{obs}} \in \{0,\dots,T{-}1\}$ is the latent frame index of the observation within its source chunk, and $\Delta$ is the offset, in latent frames, between the source and target chunks. As RoPE encodes only relative position, the temporal component tells the model \emph{when} an instance was observed, and the spatial component \emph{where} it is in the current frame. The memory keys and values of all recurring instances are then concatenated with the chunk's own self-attention tokens $(Q_c, K_c, V_c)$:
\begin{equation}
\begin{aligned}
  Q = Q_c, \qquad
  K &= \bigl[\,K_c;\;
        \hat{K}_{i_1};\; \hat{K}_{i_2};\; \dots;\;
        \hat{K}_{i_{|\mathcal{I}_c|}}\,\bigr], \\
  V &= \bigl[\,V_c;\;
        V_{i_1};\; V_{i_2};\; \dots;\;
        V_{i_{|\mathcal{I}_c|}}\,\bigr],
\end{aligned}
\label{eq:kv_concat}
\end{equation}
and self-attention is computed with an instance-aware mask $M$ that permits each query to attend only to the memory of instances that own it:
\begin{align}
  \mathrm{Attention}(Q, K, V) \;&=\;
  \mathrm{Softmax}\!\left(
    \frac{QK^{\top}}{\sqrt{d_k}} + M
  \right) V, \nonumber \\
  \text{where}\quad
  M_{qj} \;&=\;
  \begin{cases}
    0 & \text{if } j \text{ is local } \textbf{or } 
        q \text{ is owned by } \mathrm{inst}(j), \\
    -\infty & \text{otherwise},
  \end{cases}
  \label{eq:masked_attention}
\end{align}
where $d_k$ is the key dimensionality and $\mathrm{inst}(j)$ returns the instance of memory column $j$. In practice, the local and memory tokens are attended separately and merged via \texttt{log-sum-exp}, which is mathematically equivalent to Eq.~\ref{eq:masked_attention} while retaining flash-attention efficiency on the local tokens.

\begin{wrapfigure}{r}{0.56\textwidth}
  \vspace{-22pt}
  \centering
  \includegraphics[width=0.56\textwidth]{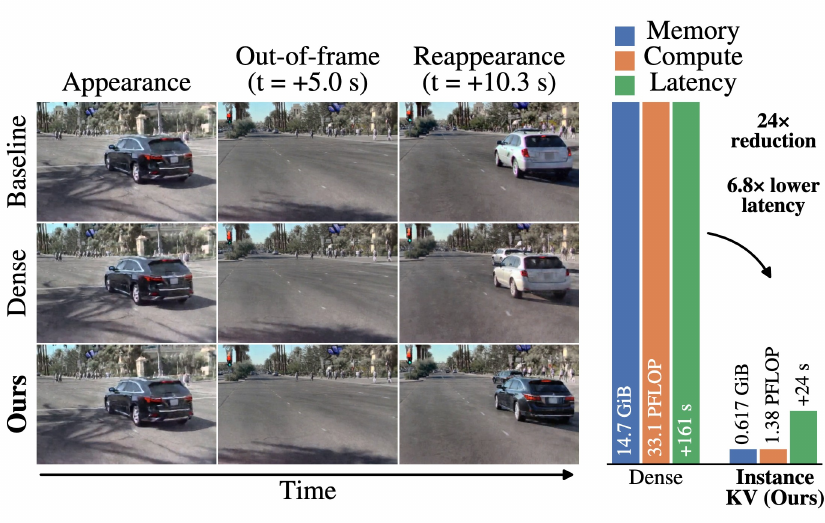}
  \vspace{-26pt}
  \caption{\textbf{Instance KV memory} preserves a vehicle's appearance through a 10.3\,s absence, where naive generation and dense KV caching fail.}
  \label{fig:inst_kv}
  \vspace{-15pt}
\end{wrapfigure}
Fig.~\ref{fig:inst_kv} compares our instance-aware KV caching with na\"ive chunk-by-chunk generation (no memory) and dense frame-level KV caching (no instance association). Na\"ive generation loses instance identity across chunk boundaries, and frame-level caching degrades when several same-class instances coexist, as it cannot tell which tokens belong to which instance. Ours preserves each instance's appearance even in crowded scenes and, because the per-instance bank persists throughout generation, also for instances that re-enter many chunks later. It is also far more efficient: compared with dense frame-level caching, it stores $\sim$93\% fewer tokens and attends to $\sim$96\% fewer, cutting memory and attention compute by 24$\times$ and making consistency across distant chunks practical.

%% file: Writing/5_experiments.tex
\section{Experiments}
\label{sec:experiments}

\subsection{Experimental Setup}
\label{sec:exp_setup}
\vspace{-5pt}

\paragraph{Implementation details.}
\ours is built on Cosmos-Predict2.5-2B~\citep{ali2025world}, whose DiT, VAE and text encoder are kept frozen while the control branch of seven blocks attached to base blocks 4--10 is trained; the KV caching stage then fine-tunes the base blocks with the control branch frozen. We train on ${\sim}$12k scenes from Waymo Open~\citep{waymo_open}, Argoverse~2~\citep{wilson2023argoverse}, nuPlan~\citep{caesar2021nuplan} training split's curated subset (${\sim}$3k), and the nuScenes~\citep{caesar2020nuscenes} training split, together with 3.3k Human3.6M~\citep{h36m_pami} composites; nuScenes validation is never seen in training. Training runs for ${\sim}$27k iterations on 8 NVIDIA L40S GPUs with a global batch size of 24, on 25-frame clips at $1056{\times}704$; at inference, videos are generated in 93-frame chunks extended autoregressively. \rbt{For the zero-shot experiments, we additionally fine-tune on longer 61-frame clips, which reduces the mismatch between the training and inference chunk lengths.} Full details are given in the appendix.

\vspace{-5pt}

\paragraph{Evaluation metrics.}
\label{sec:metrics}
We evaluate visual quality and controllability, the latter covering both the instances in the scene (other vehicles and pedestrians) and the ego motion. As controllability is measured with off-the-shelf detectors and camera estimators whose own errors are non-zero, we apply the identical pipeline to the real videos to obtain a ceiling (instance metrics) or floor (ego metrics), isolating the generator's control from measurement error.
\begin{itemize}
    \setlength{\itemsep}{1pt}\setlength{\parskip}{0pt}
    \item \textbf{\rbt{Visual} quality:} FVD~\citep{unterthiner2018towards} and FID~\citep{heusel2017gans} against the real clips of the same scenes.
    \item \textbf{Instance control:} Visible conditioning boxes are matched to YOLO11x~\citep{khanam2024yolov11} detections, giving mIoU, recall at IoU 0.3/0.5 (R@0.3/0.5), center error (CE) and the share of objects tracked over time (Track).
    \item \textbf{Ego control:} Using Depth-Anything-3~\citep{lin2025depth}, we recover the ego-camera trajectory from the generated videos and measure its position (ATE), speed errors, and heading errors against the ground-truth camera poses. \rbt{ATE is reported in meters and as a percentage of the path length; per-scene distributions are given in Tab.~\ref{table:ego_dist}.}
\end{itemize}

\paragraph{Baselines.}
We compare against TrackDiffusion~\citep{li2025trackdiffusion}, Panacea~\citep{wen2024panacea}, DreamForge~\citep{mei2024dreamforge} and MagicDrive-V2~\citep{gao2025magicdrivev2}, run from public checkpoints with the same annotations and text prompting as ours. \rbt{The methods differ in their inputs: on nuScenes (Tab.~\ref{table:ex1a}), \ours, TrackDiffusion and Panacea receive a real initial frame, whereas MagicDrive-V2 and DreamForge, by their default setting, do not. We therefore also compare with them under matched inputs, each given the same real initial frame, on a dataset unseen by every method. There, \ours outperforms both baselines in controllability and visual quality, and two controls attribute its controllability to the blocks world rather than to the backbone or the initial frame (Tab.~\ref{table:zeroshot}).}

\subsection{Normal Driving Video Generation}
\label{sec:exp_normal}
\begin{table}[htb!]
\begin{center}
    \centering
    \caption{\textbf{Evaluation on normal scenarios.} In-domain comparison on the 111 clear-day scenes of the nuScenes~\citep{caesar2020nuscenes} validation set (15\,s clips), with the gray row giving the real-video detector ceiling. \rbt{Init.\ marks methods that receive the real initial frame; see Tab.~\ref{table:zeroshot} for an input-matched comparison. Ego errors are medians over scenes, with ATE in meters and in \% of the path length.}}
    \vspace{-5pt}
    \resizebox{\linewidth}{!}{%
        \begin{tabular}{c c ccc cc cccc cc}
            \toprule
            \multirow{3}{*}{\textbf{Method}}
              & \multirow{3}{*}{\rbt{Init.}}
              & \multicolumn{9}{c}{\textbf{Controllability}}
              & \multicolumn{2}{c}{\multirow{2}{*}{\textbf{Visual quality}}} \\
            \cmidrule(lr){3-11}
              &
              & \multicolumn{3}{c}{Instance location}
              & \multicolumn{2}{c}{Instance motion}
              & \multicolumn{4}{c}{Ego-motion}
              & \multicolumn{2}{c}{} \\
            \cmidrule(lr){3-5}\cmidrule(lr){6-7}\cmidrule(lr){8-11}\cmidrule(lr){12-13}
              &
              & {\footnotesize mIoU$\uparrow$} & {\footnotesize R@0.3$\uparrow$} & {\footnotesize R@0.5$\uparrow$}
              & Track$\uparrow$ & CE$\downarrow$
              & {\footnotesize ATE}{\scriptsize (m)}{\footnotesize $\downarrow$}
              & \rbt{{\footnotesize ATE}{\scriptsize (\%)}{\footnotesize $\downarrow$}}
              & {\footnotesize Speed}{\scriptsize (m/s)}{\footnotesize $\downarrow$}
              & {\footnotesize Heading}{\scriptsize ($^\circ$)}{\footnotesize $\downarrow$}
              & FVD$\downarrow$ & FID$\downarrow$ \\
            \midrule
            \textcolor{gray}{Real video} & \textcolor{gray}{--}
              & \textcolor{gray}{0.761} & \textcolor{gray}{96.6} & \textcolor{gray}{94.2}
              & \textcolor{gray}{95.9} & \textcolor{gray}{4.7}
              & \textcolor{gray}{2.00} & \rbt{\textcolor{gray}{2.8}} & \textcolor{gray}{0.15} & \textcolor{gray}{1.06}
              & \textcolor{gray}{--} & \textcolor{gray}{--} \\
            \midrule
            TrackDiffusion~\citep{li2025trackdiffusion} & \rbt{\cmark}
               & 0.590 & 37.5 & 24.9 & 34.5 & 13.0 & 22.68 & \rbt{55.8} & 5.58 & 5.59 & 905.2 & 64.94 \\
            Panacea$^\dagger$~\citep{wen2024panacea} & \rbt{\cmark}
               & \underline{0.695} & 56.3 & 50.8 & 59.7 & \underline{7.6} & 12.10 & \rbt{15.2} & 2.69 & \textbf{1.52} & 323.0 & \textbf{12.93} \\
            DreamForge~\citep{mei2024dreamforge} & \rbt{\xmark}
               & 0.455 & 44.7 & 12.4 & 44.0 & 18.6 & \underline{6.03} & \rbt{\underline{8.6}} & \underline{0.92} & 2.49 & 298.0 & 28.75 \\
            MagicDrive-V2~\citep{gao2025magicdrivev2} & \rbt{\xmark}
               & 0.671 & \underline{85.1} & \underline{75.6} & \underline{88.6} & 8.4 & 9.29 & \rbt{13.6} & 1.45 & \underline{1.88} & \textbf{228.4} & 25.99 \\
            \midrule
            \textbf{Ours} & \rbt{\cmark}
              & \textbf{0.705} & \textbf{91.8} & \textbf{84.9} & \textbf{90.9} & \textbf{7.0} & \textbf{4.50} & \rbt{\textbf{6.1}} & \textbf{0.68} & 1.91 & \underline{236.7} & \underline{25.43} \\
            \bottomrule
        \end{tabular}
    }
    \label{table:ex1a}
    \vspace{-15pt}
\end{center}
\end{table}

\begin{figure}[htb!]
    \centering
    \includegraphics[width=\linewidth]{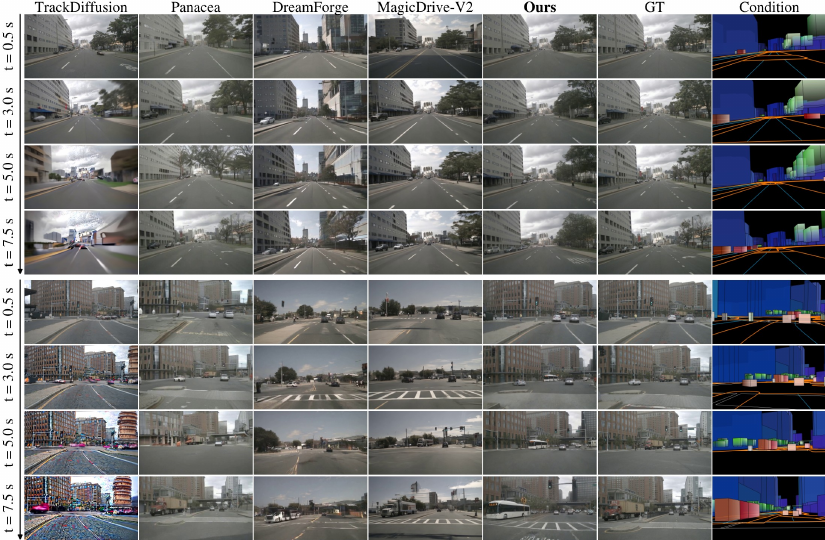}
    \vspace{-16pt}
    \caption{\textbf{Qualitative comparison in normal scenarios.} Generated frames of all methods on nuScenes validation scenes, shown with the blocks-world condition and the real video. \rbt{As in Tab.~\ref{table:ex1a}, \ours, TrackDiffusion and Panacea receive the real initial frame, while MagicDrive-V2 and DreamForge do not.}}
    \label{fig:normal_qual}
    \vspace{-10pt}
\end{figure}

We generate 15-second front-camera videos for the 111 clear-day scenes of the 150 nuScenes validation scenes, following standard convention~\citep{gao2025magicdrivev2}; the 24 rain and 15 night scenes are reported separately (Tab.~\ref{table:rain_night}). \ours is competitive in visual quality and outperforms all baselines on nearly all controllability metrics (Fig.~\ref{fig:normal_qual}, Tab.~\ref{table:ex1a}), as the view-space blocks world gives the model dense information from which to determine the precise speed and motion of the ego vehicle and of the other instances in the scene.

\subsection{Counterfactual Driving Video Generation}
\label{sec:exp_cf}
\vspace{-5pt}

\begin{figure}[t]
    \centering
    \includegraphics[width=\linewidth]{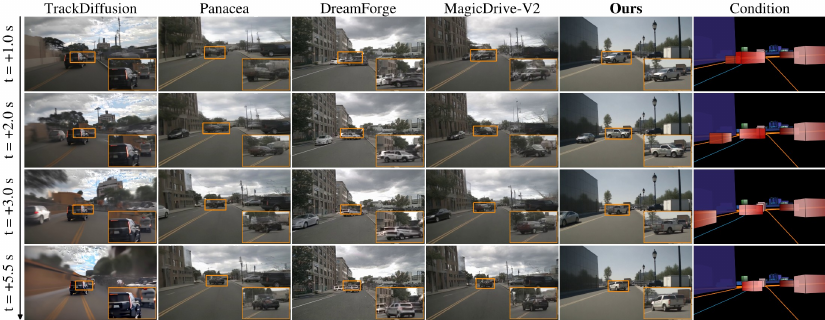}
    \vspace{-20pt}
    \caption{\textbf{Qualitative comparison in counterfactual scenarios.} Generated frames around the critical event of the counterfactual scenarios, shown with the blocks-world condition.}
    \label{fig:ex2_qual}
\end{figure}

To probe controllability beyond the training distribution, we build 20 counterfactual scenes on nuScenes validation clips by injecting out-of-distribution vehicle motions (spin-outs, loss-of-control trajectories, skids) into the real box annotations, either by having an existing vehicle take over the motion or by introducing a new vehicle from outside the view. Map, camera, and ego motion come from nuScenes validation data, and no method receives an initial frame. We measure controllability and whether the vehicle follows the commanded orientation (heading error from the 3D detector WildDet3D~\citep{huang2026wilddet3dscalingpromptable3d}). TrackDiffusion and DreamForge frequently lose the maneuvering vehicle (R@0.5 of 26.3\% and 29.2\%), and even the strongest baseline, MagicDrive-V2, places it less accurately (mIoU 0.67). \ours renders the vehicle in 98.1\% of frames with the highest IoU (0.79) and the lowest center and heading errors (Tab.~\ref{table:ex2}, Fig.~\ref{fig:ex2_qual}), showing superior controllability on unseen, out-of-domain motions.

\begin{table}[t!]
\centering
\begin{minipage}[t]{0.49\linewidth}
\centering
\caption{\textbf{Controllability in counterfactual scenarios.} Injected out-of-distribution vehicle motions (spin-outs, skids, control loss) in 20 counterfactual nuScenes val scenes.}
\resizebox{\linewidth}{!}{%
\begin{tabular}{c ccccc}
\toprule
\textbf{Method} & R@0.3{\scriptsize(\%)}$\uparrow$ & R@0.5{\scriptsize(\%)}$\uparrow$ & mIoU$\uparrow$ & \makecell{Center\\Err.}$\downarrow$ & \makecell{Heading\\Err.{\scriptsize($^\circ$) [3D]}}$\downarrow$ \\
\midrule
TrackDiffusion~\citep{li2025trackdiffusion} & 60.7 & 26.3 & 0.326 & 2.97 & 49.2 \\
DreamForge~\citep{mei2024dreamforge} & 92.1 & 29.2 & 0.443 & 2.75 & 12.9 \\
Panacea$^\dagger$~\citep{wen2024panacea} & 96.8 & 87.2 & 0.648 & 1.00 & 10.7 \\
MagicDrive-V2~\citep{gao2025magicdrivev2} & \underline{97.8} & \underline{93.6} & \underline{0.673} & \underline{0.86} & \underline{7.4} \\
\midrule
\textbf{Ours} & \textbf{99.9} & \textbf{98.1} & \textbf{0.791} & \textbf{0.60} & \textbf{6.9} \\
\bottomrule
\end{tabular}
}
\label{table:ex2}
\end{minipage}\hfill
\begin{minipage}[t]{0.49\linewidth}
\centering
\caption{\textbf{Instance consistency.} Identity (vehicle ReID) and photometric consistency of disappearing-then-reappearing vehicles.}
\resizebox{\linewidth}{!}{%
\begin{tabular}{c ccccc}
\toprule
\textbf{Method} & \makecell{ReID\\Sim.$\uparrow$} & \makecell{ReID\\Top-1{\scriptsize(\%)} $\uparrow$} & PSNR$\uparrow$ & SSIM$\uparrow$ & LPIPS$\downarrow$ \\
\midrule
\color{gray}GT (VAE recon.) & \color{gray}0.873 & \color{gray}99.7 & \color{gray}31.50 & \color{gray}0.904 & \color{gray}0.086 \\
\midrule
TrackDiffusion~\citep{li2025trackdiffusion} & 0.136 & \underline{11.0} & 10.45 & \underline{0.313} & 0.720 \\
Panacea$^\dagger$~\citep{wen2024panacea} & 0.150 & 5.4 & 12.70 & 0.237 & 0.682 \\
DreamForge~\citep{mei2024dreamforge} & \underline{0.178} & 5.7 & 12.56 & 0.237 & 0.627 \\
MagicDrive-V2~\citep{gao2025magicdrivev2} & 0.173 & 7.5 & \underline{13.17} & 0.294 & \underline{0.590} \\
\midrule
\textbf{Ours} & \textbf{0.310} & \textbf{45.6} & \textbf{14.74} & \textbf{0.379} & \textbf{0.512} \\
\bottomrule
\end{tabular}
}
\label{table:ex3}
\end{minipage}
\vspace{-10pt}
\end{table}

\vspace{-10pt}

\begin{figure}[htb!]
    \centering
    \includegraphics[width=\linewidth]{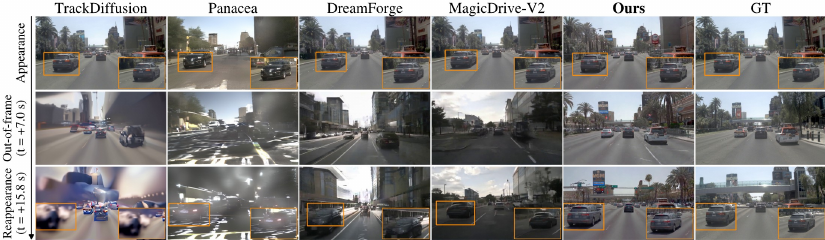}
    \vspace{-20pt}
    \caption{\textbf{Instance consistency after re-appearance.} A vehicle before leaving the view and after returning, generated by each method and compared with the real video.}
    \label{fig:inst_consistency}
    \vspace{-20pt}
\end{figure}

\subsection{Long-horizon Instance Consistency Evaluation}
\label{sec:exp_c2}
\vspace{-5pt}

We evaluate instance consistency on 29 held-out nuPlan validation scenes in which a vehicle leaves the view for 2--15\,s before returning. Given the real initial frames, we compare the returning vehicle with the ground truth through vehicle re-identification (ReID Sim.\ and Top-1) and crop-level PSNR, SSIM and LPIPS (Sec.~\ref{sec:metrics}). \ours best preserves the instance's identity (ReID Sim.\ 0.310 vs.\ at most 0.178; Top-1 45.6\% vs.\ at most 11.0\%), as its instance-aware KV cache retrieves the stored tokens of the vehicle upon re-entry, whereas the baselines, lacking a per-instance memory, lose its identity (Tab.~\ref{table:ex3}, Fig.~\ref{fig:inst_consistency}).

\begin{figure}[t]
\rbtcolor
\centering
\setlength{\tabcolsep}{0.5pt}
\renewcommand{\arraystretch}{0.25}
\newcommand{\wtlab}[1]{\rotatebox{90}{\makebox[0.1075\linewidth][c]{\scriptsize #1}}}
\begin{tabular}{@{}c@{\hspace{2pt}}ccccc@{}}
\wtlab{Naive} & \includegraphics[width=0.19\linewidth]{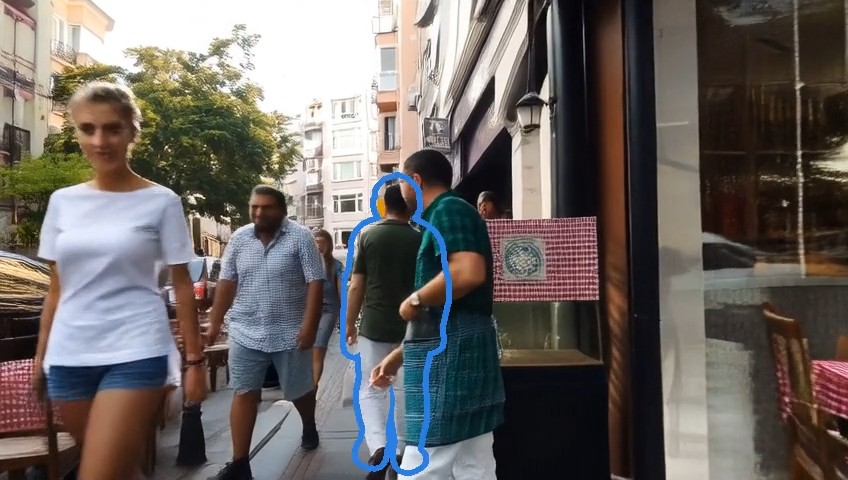} & \includegraphics[width=0.19\linewidth]{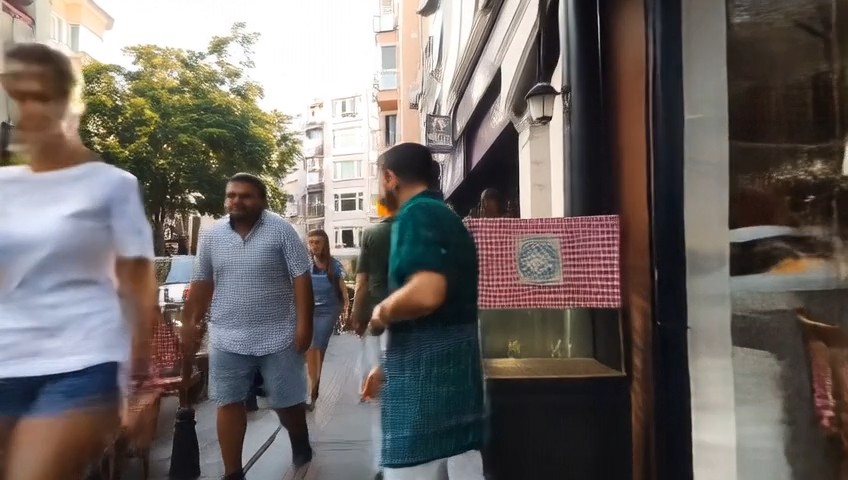} & \includegraphics[width=0.19\linewidth]{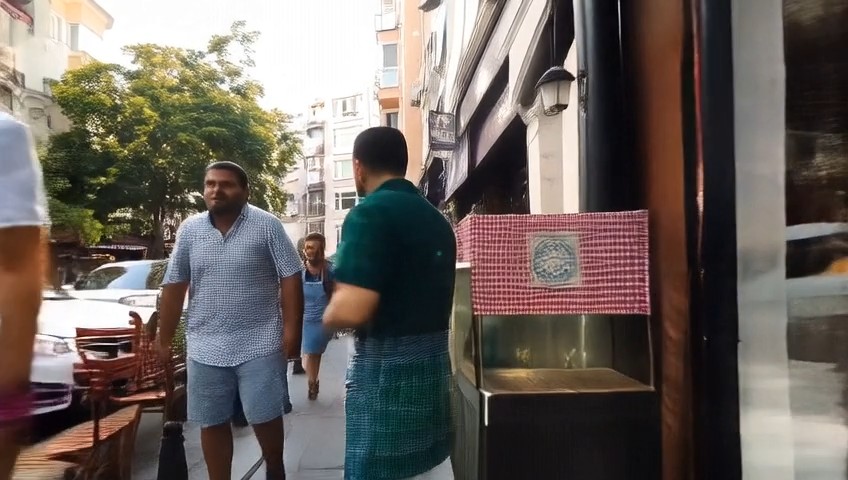} & \includegraphics[width=0.19\linewidth]{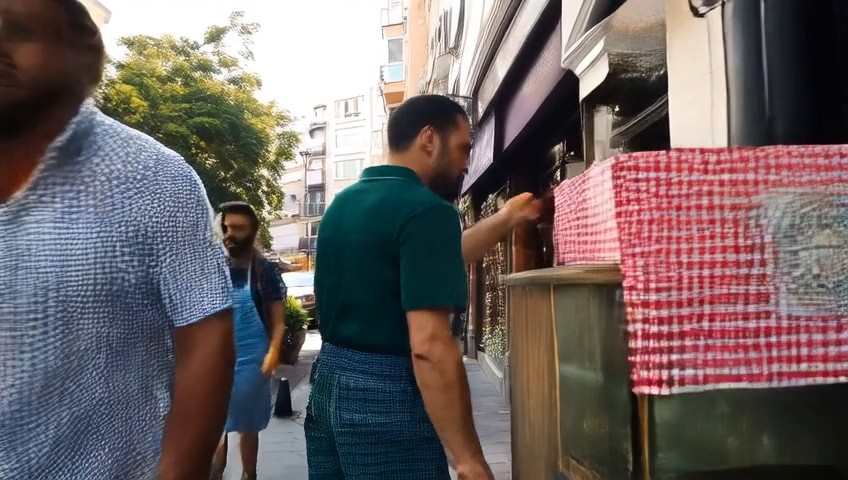} & \includegraphics[width=0.19\linewidth]{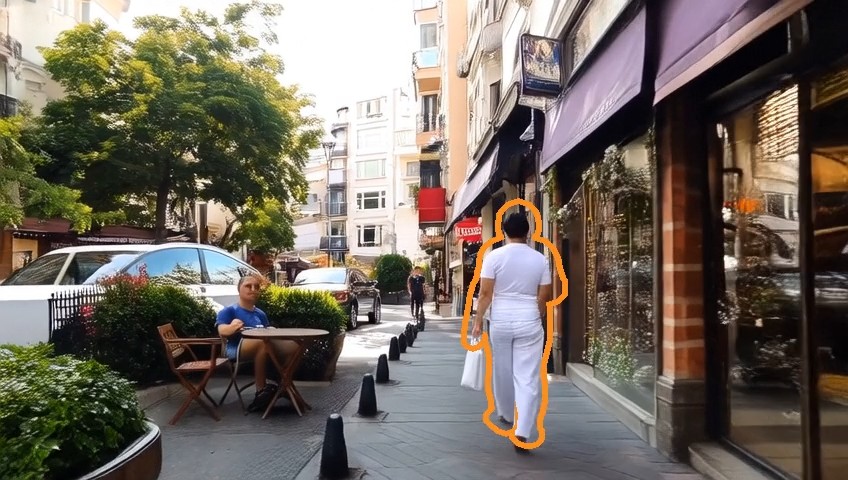} \\
\wtlab{\textbf{Ours}} & \includegraphics[width=0.19\linewidth]{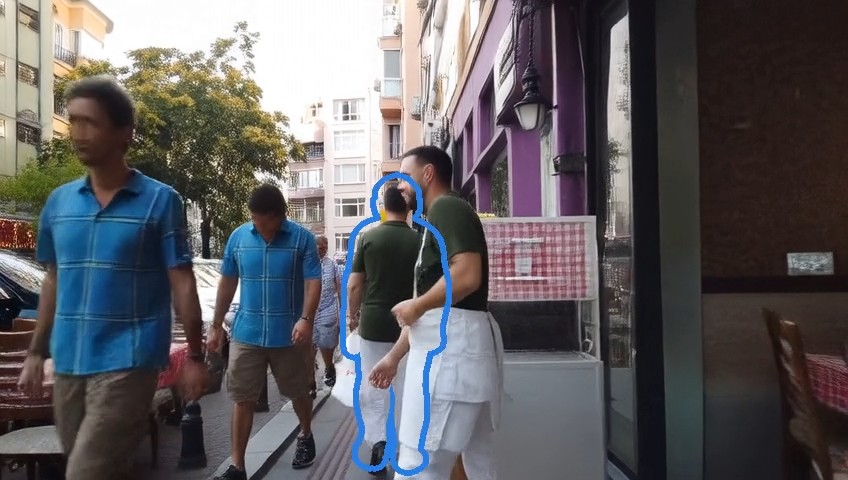} & \includegraphics[width=0.19\linewidth]{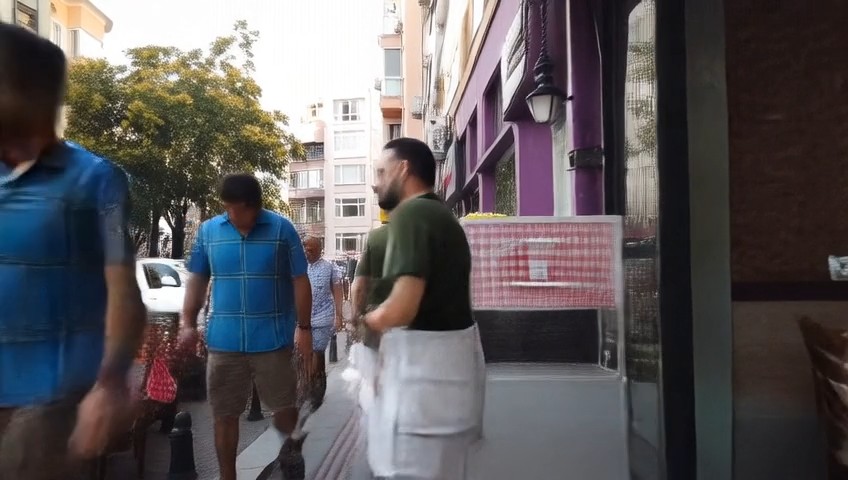} & \includegraphics[width=0.19\linewidth]{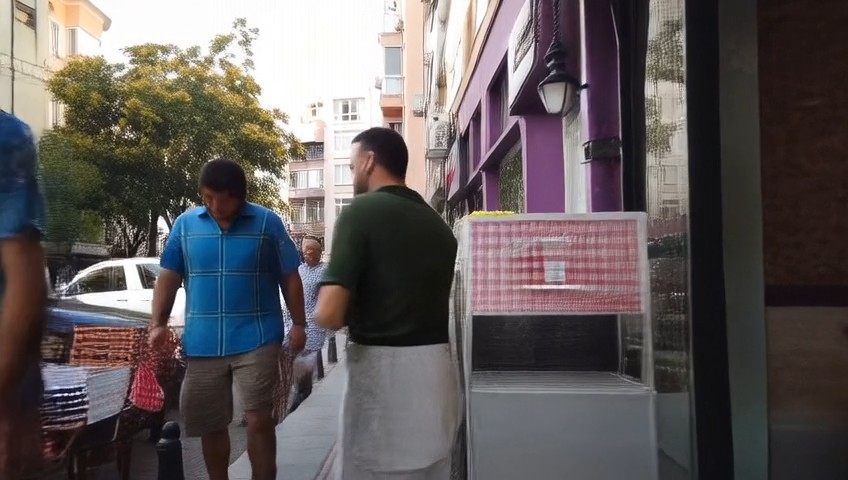} & \includegraphics[width=0.19\linewidth]{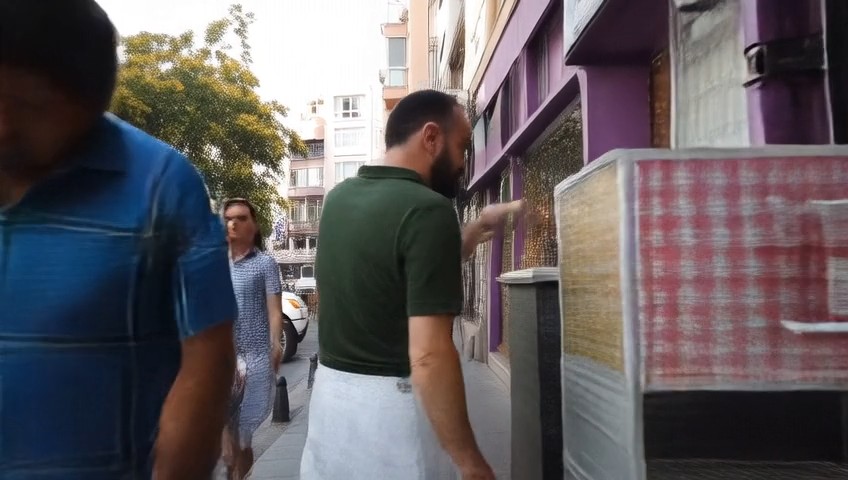} & \includegraphics[width=0.19\linewidth]{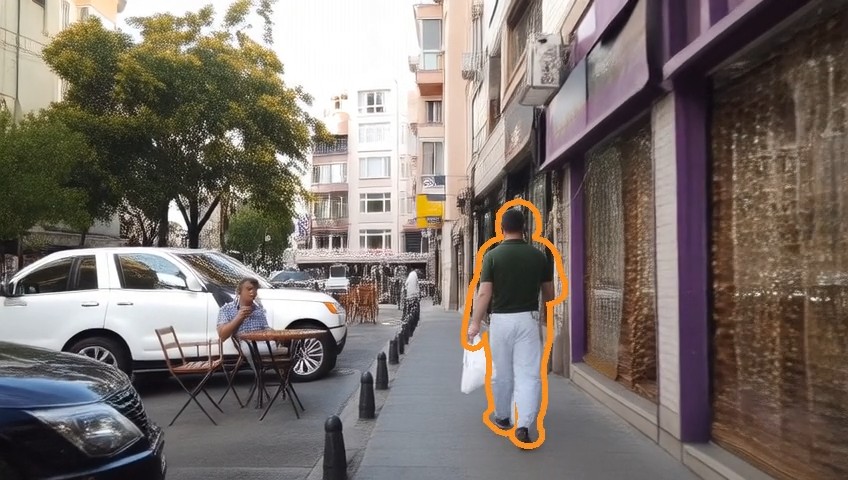} \\
\wtlab{Naive} & \includegraphics[width=0.19\linewidth]{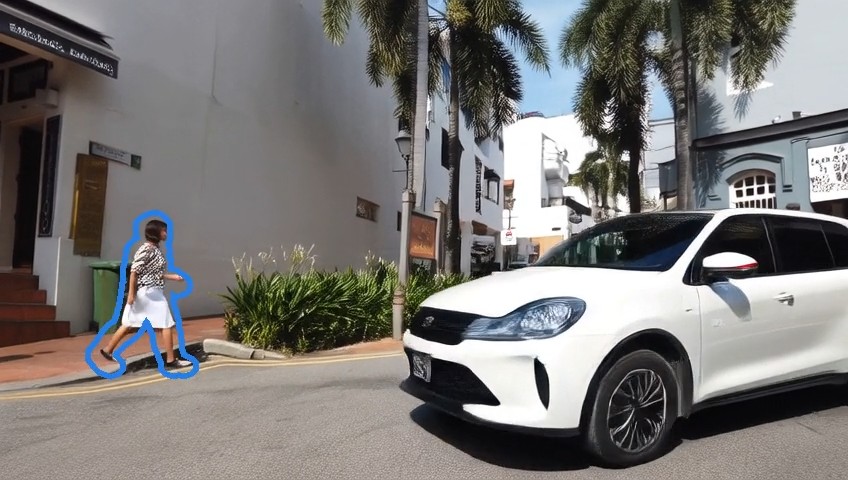} & \includegraphics[width=0.19\linewidth]{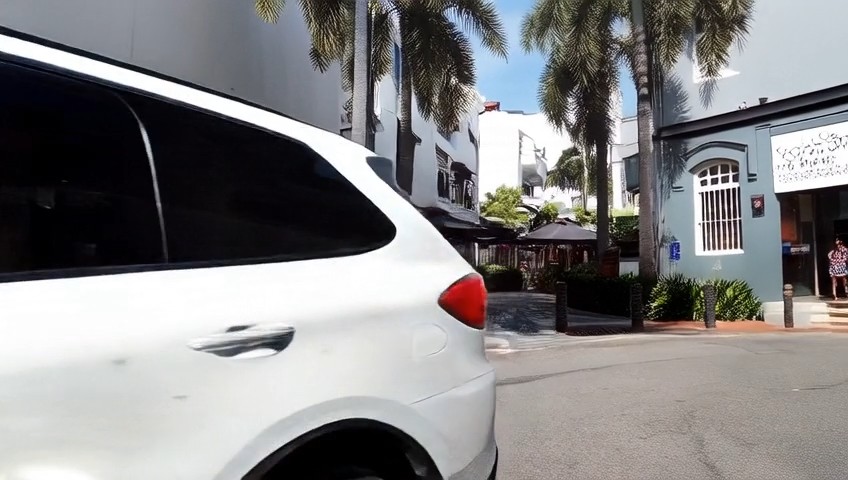} & \includegraphics[width=0.19\linewidth]{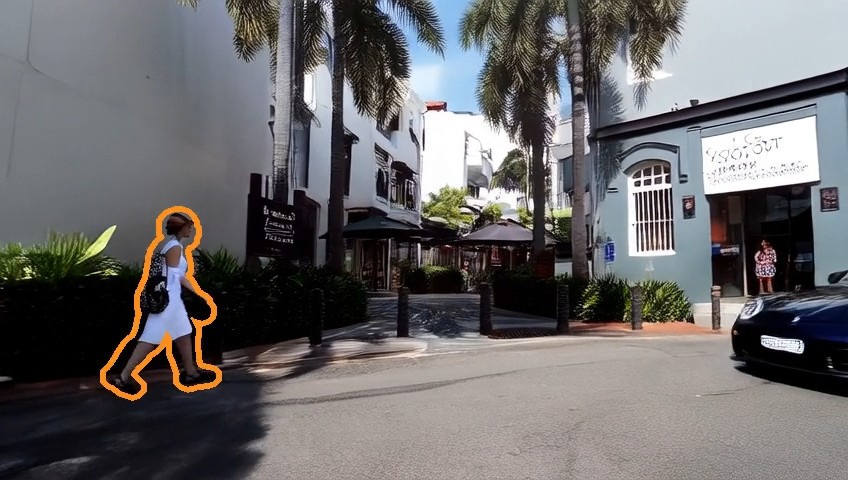} & \includegraphics[width=0.19\linewidth]{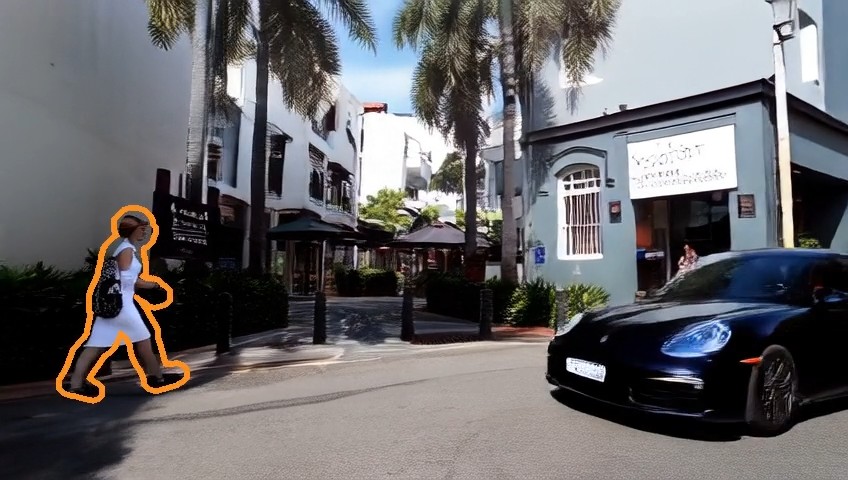} & \includegraphics[width=0.19\linewidth]{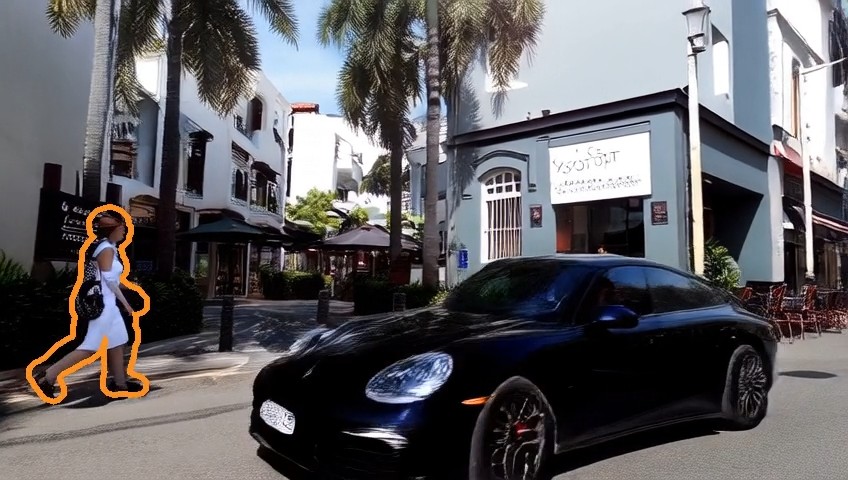} \\
\wtlab{\textbf{Ours}} & \includegraphics[width=0.19\linewidth]{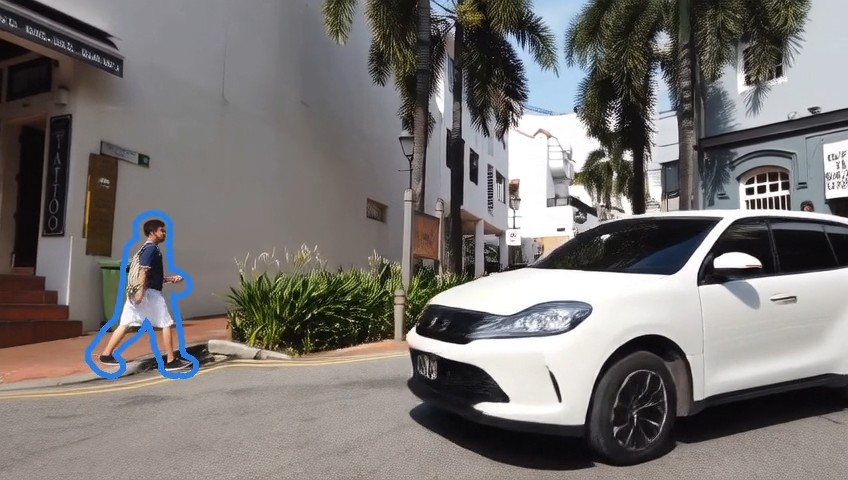} & \includegraphics[width=0.19\linewidth]{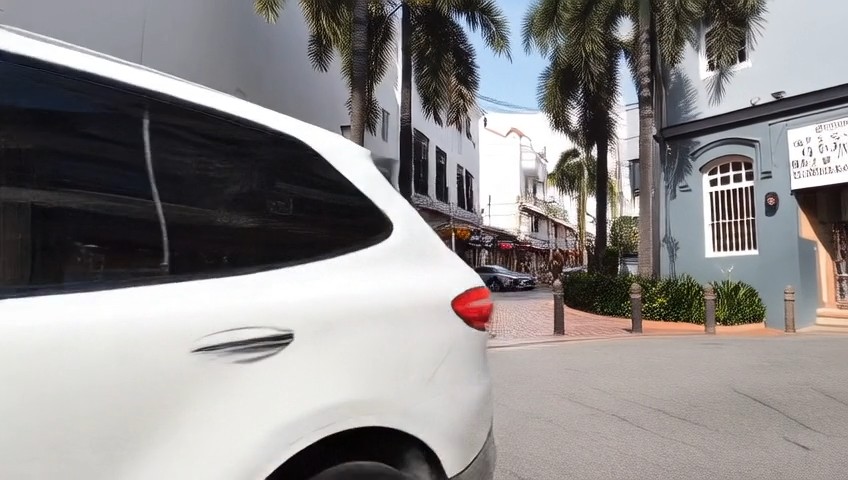} & \includegraphics[width=0.19\linewidth]{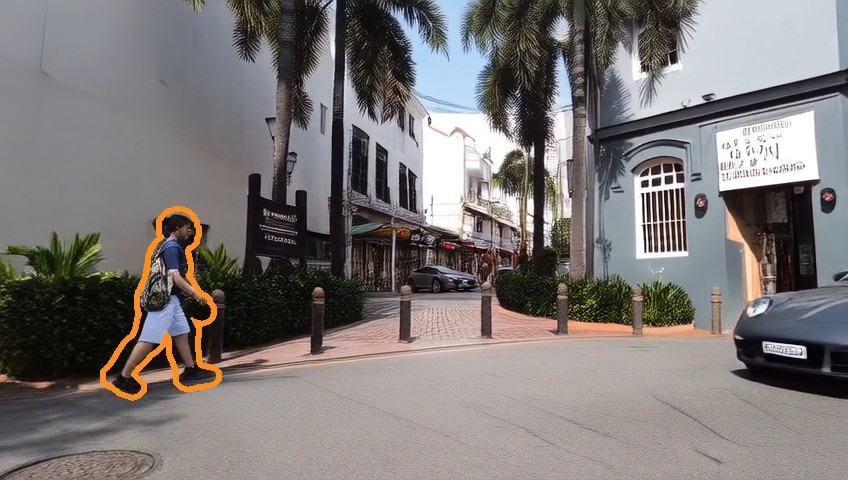} & \includegraphics[width=0.19\linewidth]{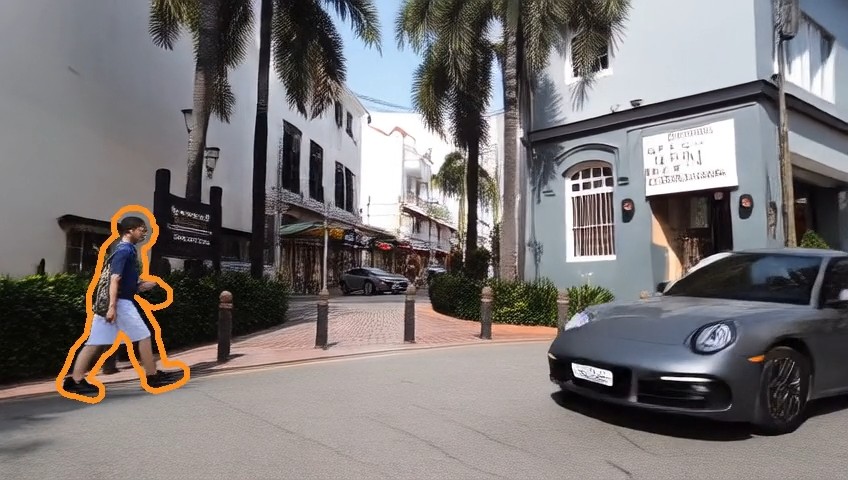} & \includegraphics[width=0.19\linewidth]{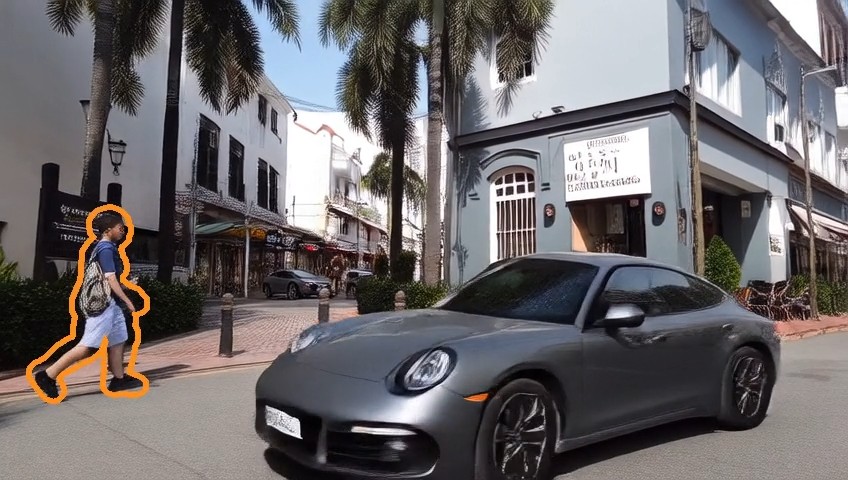} \\
\end{tabular}
\vspace{-6pt}
\caption{\textbf{Pedestrian identity across the chunk boundary.} Naive: Wan2.1-VACE without memory. The target is outlined in blue before it leaves the view and in orange after it returns.}
\label{fig:mem_general}
\vspace{-10pt}
\end{figure}

\begin{rbtblock}
\paragraph{Beyond vehicles and beyond our backbone.}
\label{sec:exp_general}
Instance consistency is not tied to vehicles, to the driving domain, or to our backbone. We integrate the instance-level memory unchanged into Wan2.1-VACE~\citep{jiang2025vace} and evaluate \emph{pedestrians} re-entering the frame on WalkingTours~\citep{venkataramanan2024walkingtours} and \emph{faces} after a turn-away on CelebV-HQ~\citep{zhu2022celebvhq}, placing the chunk boundary where the identity is not visible. With memory, ReID Top-1 rises from 38.5\% to 53.8\% and face-identity similarity from 0.256 to 0.347 (Tab.~\ref{table:mem_general}): the backbone alone generates a plausible but different person or face, whereas memory restores the original identity (Fig.~\ref{fig:mem_general}). In driving scenes, the memory likewise preserves the facade details of revisited \emph{buildings} (Tab.~\ref{table:mem_class}).
\end{rbtblock}

\begin{table}[htb!]
\rbtcolor
\centering
\caption{\textbf{Instance consistency beyond vehicles and beyond our backbone.} Instance-level memory in Wan2.1-VACE, with the chunk boundary where the identity is not visible. \emph{Left:} person re-entering the frame (WalkingTours, 26 clips); ReID similarity to the first appearance and to the real person. \emph{Right:} face after a turn-away (CelebV-HQ, 29 clips).}
\vspace{3pt}
\begin{minipage}[c]{0.53\linewidth}
\centering
\resizebox{\linewidth}{!}{%
\begin{tabular}{l ccccc}
\toprule
\textbf{Pedestrians} & \makecell{ReID sim.\\(first)$\uparrow$} & \makecell{ReID sim.\\(real)$\uparrow$} & \makecell{ReID\\Top-1{\scriptsize(\%)}$\uparrow$} & LPIPS$\downarrow$ & PSNR$\uparrow$ \\
\midrule
Wan2.1-VACE & 0.546 & 0.584 & 38.5 & 0.490 & 11.35 \\
\textbf{+ Instance-level memory} & \textbf{0.603} & \textbf{0.664} & \textbf{53.8} & \textbf{0.434} & \textbf{13.06} \\
\bottomrule
\end{tabular}
}
\end{minipage}\hfill
\begin{minipage}[c]{0.46\linewidth}
\centering
\resizebox{\linewidth}{!}{%
\begin{tabular}{l cc}
\toprule
\textbf{Faces} & ArcFace$\uparrow$ & CurricularFace$\uparrow$ \\
\midrule
Wan2.1-VACE & 0.256 & 0.262 \\
\textbf{+ Instance-level memory} & \textbf{0.347} & \textbf{0.356} \\
\bottomrule
\end{tabular}
}
\end{minipage}
\label{table:mem_general}
\end{table}

\vspace{-10pt}

\begin{table}[t]
\centering
\begin{minipage}[t]{0.44\linewidth}
\centering
\caption{\textbf{Stationary instances.} Ego-motion with and without them (1K iterations, from scratch).}
\resizebox{\linewidth}{!}{%
\begin{tabular}{c ccc}
\toprule
\textbf{Condition}
& ATE (m)$\downarrow$ & Speed (m/s)$\downarrow$ & Heading ($^\circ$)$\downarrow$ \\
\midrule
w/o stationary & 8.21 & 1.08 & 9.54 \\
\textbf{Full (ours)} & \textbf{5.88} & \textbf{0.95} & \textbf{6.53} \\
\bottomrule
\end{tabular}
}
\label{table:abl_static}
\end{minipage}\hfill
\begin{minipage}[t]{0.54\linewidth}
\centering
\caption{\textbf{Ablation on instance-KV caching.} Memory components on the re-appearance benchmark.}
\resizebox{\linewidth}{!}{%
\begin{tabular}{l ccccc}
\toprule
\textbf{Component} & \makecell{ReID\\Sim.$\uparrow$} & \makecell{ReID\\Top-1 (\%)$\uparrow$} & PSNR$\uparrow$ & SSIM$\uparrow$ & LPIPS$\downarrow$ \\
\midrule
\rbt{No memory} & 0.245 & 26.1 & 14.21 & 0.367 & 0.522 \\
+ Dense \rbt{frame} KV caching & 0.257 & 27.3 & \underline{14.52} & \textbf{0.383} & 0.522 \\
+ Instance-level caching & \underline{0.297} & \underline{38.1} & 14.40 & 0.364 & \underline{0.520} \\
+ Warped RoPE \textbf{(Ours)} & \textbf{0.310} & \textbf{45.6} & \textbf{14.74} & \underline{0.379} & \textbf{0.512} \\
\bottomrule
\end{tabular}
}
\label{table:abl_kv}
\end{minipage}
\vspace{-10pt}
\end{table}

\subsection{Ablation Studies}
\label{sec:ablation}
\vspace{-5pt}

\paragraph{\rbt{Stationary instances.}}
\rbt{We isolate the stationary instances (\ie, buildings and vegetation), the main difference between our canvas and HD-map conditioning, by training two models from scratch for 1K iterations with and without them, and evaluating ego-motion on nuScenes validation scenes with abrupt ego motion. Removing them raises the ATE by 40\% (Tab.~\ref{table:abl_static}), up to 3.9\,m $\rightarrow$ 49.1\,m in a U-turn facing a building: stationary instances densely fill the image with structures from which ego-motion is deducible. The component analysis of Tab.~\ref{table:zeroshot}, with both variants trained to convergence and evaluated on unseen scenes, confirms that the canvas, not the backbone or the initial frame, accounts for the controllability.}

\paragraph{Instance-level KV caching.}

\begin{figure}[htb!]
    \centering
    \includegraphics[width=\linewidth]{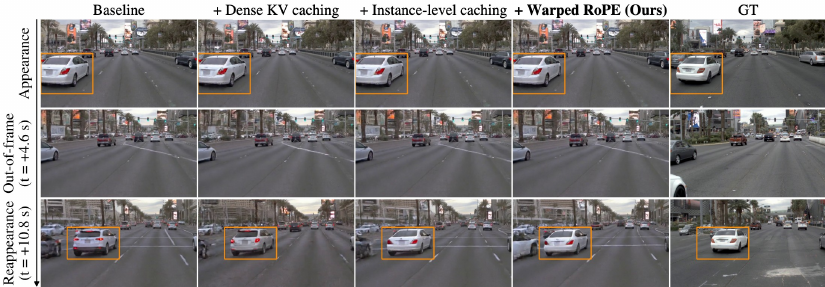}
    \vspace{-20pt}
    \caption{\textbf{Qualitative ablation on instance-level KV.} A white sedan leaves the view and returns about 8\,s later, its consistency increasing as the components are added.}
    \label{fig:ablation_qual}
    \vspace{-12pt}
\end{figure}

\rbt{We ablate the memory on the re-appearance benchmark of Sec.~\ref{sec:exp_c2}, on the same clips and seeds; each variant is fine-tuned separately from the same initialization under an identical protocol and budget.} Without memory, the returning vehicle is re-generated from scratch and all photometric metrics drop sharply (Tab.~\ref{table:abl_kv}, Fig.~\ref{fig:ablation_qual}). \rbt{Dense frame KV, caching all tokens of the previous chunk's last 24 latent frames, reads far more tokens than instance memory yet reaches a lower ReID Top-1 (27.3\% vs.\ 45.6\%), so the gain comes from selecting and placing memory per instance, not from memory capacity.}

\begin{figure}[htb!]
    \centering
    \includegraphics[width=\linewidth]{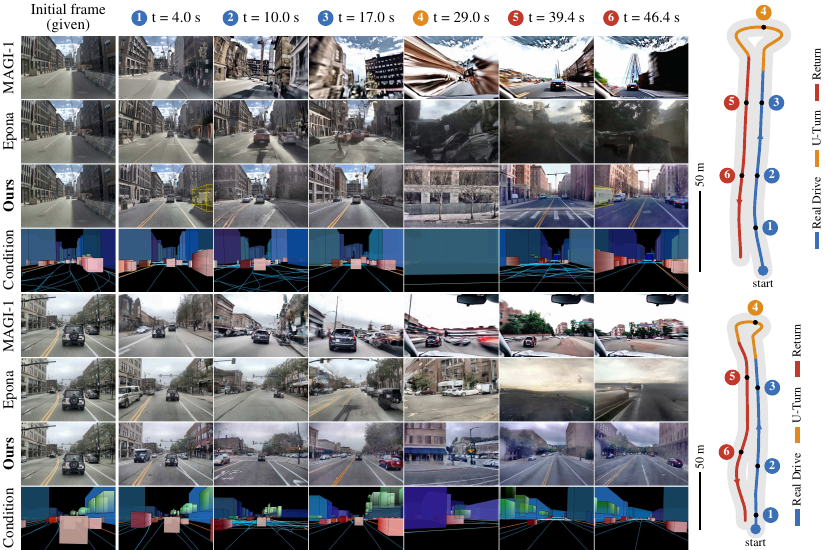}
    \vspace{-20pt}
    \caption{\textbf{Long-horizon generation (55\,s).} Starting from the same initial frame, the ego vehicle drives along a real street for 20\,s, makes a U-turn, and returns in the opposite lane (BEV, right; markers match the columns). MAGI-1 and Epona collapse after the U-turn, while ours stays consistent with the given layout (bottom rows) and remembers what it passed: the van highlighted in yellow (top) reappears at the same spot 42\,s later.}
    \label{fig:longhorizon}
    \vspace{-5pt}
\end{figure}

\subsection{Persistent Long-horizon Driving Video Generation}
We qualitatively compare \ours{} with two autoregressive long-horizon generators, Epona~\citep{zhang2025epona} and MAGI-1~\citep{sandai2025magi1} (Fig.~\ref{fig:longhorizon}). \ours{} remains coherent and layout-faithful over the full 55-second rollout, whereas both baselines degrade within 20 seconds and collapse once the vehicle turns around. Instance-level memory is decisive: buildings keep their appearance across every chunk boundary, the white van passed at keyframe~1 reappears intact from the opposite side at keyframe~6, over 40 seconds later, and the blue awning glimpsed at keyframe~3 is preserved when faced head-on at keyframe~4.

%% file: Writing/6_conclusion.tex
\section{Conclusion}
We presented \ours{}, a driving video diffusion model conditioned on a view-space blocks world that abstracts every dynamic and static instance as a 3D block\chg{ in a code-defined blocks world that a closed-loop coding agent builds from a single image or video}. This single representation enables precise control over scene \chg{instances} and ego motion, and \chg{instance-level} KV caching at a fraction of the cost of frame-level memory, yielding state-of-the-art controllability, faithful rare maneuvers, and persistent instance identity across long rollouts. We believe blocks-world conditioning offers a practical path toward controllable, persistent world models for driving and beyond.

%% file: appendix.tex
\appendix
\clearpage
\setcounter{figure}{0}
\renewcommand{\thefigure}{A\arabic{figure}}  %
\setcounter{table}{0}
\renewcommand{\thetable}{A\arabic{table}}

\section{Code-Defined Blocks World Construction}
\label{app:agent}

This section details the closed-loop coding agent of Sec.~\ref{Sec:pipeline}, which follows SpatialClaw~\citep{cho2026spatialclaw}. The agent converts one observation, a single photo with its camera intrinsics or a front-camera clip with its calibration, into a code-defined blocks world. It never reads dataset annotations (3D boxes, HD maps or LiDAR). Every perception model is off the shelf, and nothing is trained. Like Ctrl-V~\citep{luo2025ctrlv} and DriveDreamer-2~\citep{zhao2025drivedreamer2}, which prepare generation inputs from an initial image or from text, the agent addresses the practical step of creating the inputs needed for generation.

We describe the agent with its lean skill set (App.~\ref{app:skills}), one world program with one feedback sheet per change (App.~\ref{app:cells}), the build order and audit--fix procedure of our full procedure brief (App.~\ref{app:build_order} and~\ref{app:audit}), and the warm perception server (App.~\ref{app:perception}). The landmark worlds shown in the paper (ten street photos, \eg, of Elizabeth Tower in London) were built by Claude Opus~5.5 at high effort with the previous version of the harness (the \emph{earlier harness} below), which had a non-agent start world and one-call measuring tools instead of the lean skills. The video worlds were built by Claude Sonnet~5.5 at medium effort with the full procedure brief.

\subsection{The Blocks World as a Program}
\label{app:codeworld}

Every instance is one block (Tab.~\ref{table:blocks}). The world frame is the ego frame on the ground under the camera for an image ($x$ forward, $y$ left, $z$ up, in meters), and the ego frame of the first frame for a video. Every element carries a source tag: \emph{observed}, placed from what the observation shows, or \emph{built}, never in view but added so that the street continues past the camera and a vehicle can drive through it.

\begin{table}[h]
\centering
\caption{\textbf{Block types of the code-defined blocks world.} Every instance is one block.}
\small
\begin{tabular}{@{}l p{5.7cm} p{4.6cm}@{}}
\toprule
\textbf{Block} & \textbf{Parameters} & \textbf{Used for} \tabularnewline
\midrule
Track (video) & \raggedright id, class, size $(l,w,h)$, per-frame center and heading, moving or parked, per-frame attributes & \raggedright vehicles, cyclists; traffic lights with a per-frame state \tabularnewline
Static box & \raggedright class, center, size, heading, attributes & \raggedright parked cars (image), poles, street lights, traffic lights, signs (stop, yield, speed limit with its value, one-way, street name with its text), barriers, cones, hydrants \tabularnewline
Prism & \raggedright footprint polygon, base and top heights, building or wall & \raggedright buildings, walls; a landmark as 2--$N$ stacked prisms following its silhouette \tabularnewline
Tree & \raggedright center, size, yaw & \raggedright vegetation crowns \tabularnewline
Line & \raggedright road edge; lane line (solid or dashed white, solid, dashed or double yellow); crosswalk polygon & \raggedright the road model \tabularnewline
Pedestrian plate & \raggedright upright, camera-facing plate around the RTMPose skeleton, on the ground, tracked & \raggedright pedestrians (video) \tabularnewline
\bottomrule
\end{tabular}
\label{table:blocks}
\end{table}

During a run, the world is one Python program: decision tables and a \texttt{build()} function, re-executed whole after every edit (App.~\ref{app:cells}). The world programs of our ten landmark scenes have 140--247 lines. After the run, the world is exported as a readable Python file that represents the whole scene. Buildings, trees, lines and objects are plain editable lists, and every agent in the scene accepts chained scenario edits, \eg:
{\footnotesize
\begin{verbatim}
car.set_speed(8.0, from_t=40)     car.stop(at_t=60, decel=3.0)
car.delay(15)                     car.lane_change(3.5, t0=50, t1=80)
car.reroute([...])                scene.remove(...)
scene.clone("veh012", "veh900").delay(30)
\end{verbatim}}
\noindent An export check reloads the file, renders it, and compares the rendering with that of the original world pixel by pixel.

\subsection{Initialization}
\label{app:init}

\paragraph{Brief and launch prompt.} A run is specified by one Markdown brief, the agent's only instruction, whose API card is the whole toolkit (Fig.~\ref{fig:brief}). The lean briefs state the goal, the loop (one program, one sheet per change), the API card, and the order of the run: the complete world early, then the fixes, then the finish. They have about 4.8k (image) and 5.8k (video) characters; the briefs of the earlier harness had 7.7k and 11.3k. The build phases, check bars, triage table and severity cutoff (App.~\ref{app:build_order} and~\ref{app:audit}) are given in the full procedure brief. A short launch prompt names the scene and the task (\eg, for a landmark, its real dimensions and the planned drive) and points to the brief.

\begin{figure}[h]
\centering
\noindent\rule{\linewidth}{0.4pt}
\footnotesize
\begin{verbatim}
This file is all you need.

GOAL   The world is right when you look at it:
       - on the image: every box sits on its pixels;
       - in the BEV: lanes parallel, cars in lanes or parking rows,
         nothing overlapping, buildings in rows behind the kerb;
       - through time: one id, one size, one path per object,
         no pop-ins;
       - on the ground;
       - a whole street that continues past the view (built elements).

RULES  - You have the final call; tools only propose.
       - Class size priors: car 4.5 x 1.85 x 1.5 m,
         bus 12 x 2.55 x 3.2 m.
       - Vehicle heading = lane direction. One box per building.
       - Inference inputs only. Every call returns in under 4 min.

LOOP   - One world program, rebuilt after every edit.
       - One feedback sheet per change.
       - The complete world early, then the fixes, then finish.

API    This is ALL of the toolkit. [one line per skill]
\end{verbatim}
\vspace{-8pt}
\noindent\rule{\linewidth}{0.4pt}
\caption{\textbf{Condensed excerpt of the agent briefs.} Goal, rules, loop and API card, abridged.}
\label{fig:brief}
\end{figure}

\paragraph{Kernel.} One command starts the persistent Python kernel; the runner pre-starts it, so that the agent only runs cells:
{\footnotesize
\begin{verbatim}
python cell.py start --video --budget --ds DS --scene SCENE --run RUN
python cell.py run --ds DS --scene SCENE --run RUN --timeout 240 <<EOF
<one cell>
EOF
\end{verbatim}}
\noindent At start, the kernel loads the observation and fits the camera height and pitch, creates the world, starts or joins the warm perception server (App.~\ref{app:perception}), loads the problem notepad and the review views, and enables kernel-local tool adaptation and the shared-helper store (App.~\ref{app:skills}). In budget mode, it also caps viewing images at 0.75\,MP and each cell's output at 4{,}000--8{,}000 characters, rounds printed arrays, and prints each kind of toolkit note once.

\paragraph{Start program.}
\label{app:single_image}
With the lean skills, the agent builds the world itself. On an image, the start program holds only the camera, fitted to the DA3 road plane, and empty tables; the kernel starts in about 34\,s. On a video, it is a 35-line starter that makes one track per SAM~3 vehicle instance, from the WildDet3D box overlapping its mask in each frame, with no smoothing and no size, heading or parked decisions; the agent rewrites or extends it. The video kernel starts in about 90\,s, a rebuild takes about 4.6\,s, and the starter yields 52 tracks on a San Francisco clip.

The landmark worlds instead started from a world built without the agent, at no token cost, by a fixed pipeline in six stages: (1)~\emph{ground}: a RANSAC plane on DA3 road points gives the camera height, pitch and roll; (2)~\emph{objects}: WildDet3D boxes; (3)~\emph{poles, lights and signs}: Mapillary Vistas masks lifted through DA3; (4)~\emph{road}: road edges, painted lines with their color mapped to a line type, and crosswalks; (5)~\emph{buildings}: SAM~3 and Vistas masks lifted through DA3, clustered in the BEV into oriented footprints, with heights from the photo; (6)~\emph{trees}. The result was written into the world program as tables (camera, buildings, objects, signs, trees, lines); for London, it has 56 boxes, 17 buildings, 6 trees and 17 road lines in a 132-line program.

\subsection{Perception Models and the Warm Server}
\label{app:perception}

Before the agent starts, a preparation step runs the models of Tab.~\ref{table:perception} once per clip as GPU jobs (about 15--30\,min for a few clips). The agent reads their outputs through its skills (App.~\ref{app:skills}). Five of them also stay loaded on a warm server, so that the agent can re-run them on frames, regions and prompts that it chooses.

\begin{table}[h]
\centering
\caption{\textbf{Off-the-shelf perception models.} Cadence on video, use on images, and whether the model stays loaded on the warm server. None is trained.}
\small
\setlength{\tabcolsep}{4pt}
\begin{tabular}{@{}p{3.5cm} p{4.8cm} p{2.5cm} c c@{}}
\toprule
\textbf{Model} & \textbf{Output used} & \textbf{Video} & \textbf{Image} & \textbf{Warm} \tabularnewline
\midrule
\raggedright DA3~\citep{lin2025depth} & \raggedright depth; camera poses (multi-view, video) & \raggedright every frame & \cmark & \xmark \tabularnewline
\raggedright WildDet3D~\citep{huang2026wilddet3dscalingpromptable3d} & \raggedright open-vocabulary 3D boxes (class, center, size, heading) & \raggedright every frame & \cmark & \cmark \tabularnewline
\raggedright SAM~3~\citep{carion2026sam} & \raggedright instance masks for text prompts (dynamic, static, wall and building groups) & \raggedright segments over the clip & \cmark & \cmark \tabularnewline
\raggedright Mask2Former~\citep{cheng2022masked}, Mapillary Vistas~\citep{neuhold2017mapillary} & \raggedright panoptic street classes: lane markings, crosswalks, curbs, poles, lights, signs & \raggedright every 10th frame & \cmark & \cmark \tabularnewline
\raggedright Mask2Former, tracked & \raggedright semantic classes: building, sky, road, sidewalk, \dots & \raggedright every frame & \cmark & \xmark \tabularnewline
\raggedright D-FINE-X~\citep{peng2025dfine} & \raggedright 2D boxes: person, car, truck, bus, bicycle, traffic light, stop sign, \dots & \raggedright every frame & \xmark & \cmark \tabularnewline
\raggedright RTMPose~\citep{jiang2023rtmpose} & \raggedright human skeletons (pedestrians, cyclists) & \raggedright where D-FINE sees people & \xmark & \xmark \tabularnewline
\raggedright SeedVR2-3B~\citep{wang2026seedvr2} & \raggedright $\times4$ super-resolution of close-ups & \raggedright on demand & \xmark & \cmark \tabularnewline
\bottomrule
\end{tabular}
\label{table:perception}
\end{table}

The procedure brief states what each source is trusted for. WildDet3D is a proposal source: its range is accurate for far vehicles (3--6\% error up to 70\,m), but its boxes are about 13\% too large. DA3 depth runs 10--20\% short at range and flattens beyond about 80\,m, so far objects are ranged from a known size (distance $=$ focal length $\times$ height $/$ pixel height, \eg, from a landmark's true height) or from the street geometry, never from DA3. A person's position comes from the ankle pixels cast onto the ground, building tops from the Mask2Former sky boundary, and traffic-light states and sign text from raw crops only.

\paragraph{Warm server.} One cluster job runs three workers on one GPU each: WildDet3D and Mask2Former-Vistas; D-FINE-X and SAM~3, the same functions as the preparation step; and SeedVR2. Each kernel renews a lease every 60\,s and resubmits the server if it has died; the server serves while any lease is fresh and exits 15\,min after the last one lapses, so parallel runs share one server. Requests pass through a file queue. A worker claims a request by an atomic rename and writes a result for every request, success or failure, so a caller never hangs; without a server, a request falls back to a one-off GPU job. The agent calls these models mid-construction through the skills \texttt{sam3} and \texttt{wd3d}, on a frame or a close-up box, \eg, for a car that WildDet3D missed, a sign that SAM~3 never proposed, a class that the cached prompts do not cover, or a landmark silhouette. For a \emph{close-up}, the agent picks a region, which is upscaled $\times4$ by SeedVR2 and, as a cross-check, by Lanczos resampling; the tool runs on both, and its detections are mapped back to full-frame pixels and 3D. A detection found only in the super-resolved crop is flagged as unconfirmed, as super-resolution may invent detail, and range is always taken from the full frame, as the depth of WildDet3D ignores the $\times4$ focal length. With the models loaded, SAM~3 on two frames takes 3.6\,s, WildDet3D on three frames about 10\,s, and a two-frame close-up 5\,s instead of about 4\,min as a fresh GPU job; loading the models takes 143\,s (WildDet3D and Mask2Former-Vistas) and 68\,s (SeedVR2) once.

\subsection{Construction Order}
\label{app:build_order}

The full procedure brief builds a video world environment first, in the phases of Tab.~\ref{table:build_order}. Each phase ends when its check bar is met; for phase A, lines and kerbs must sit on the paint and kerb pixels in the first, middle and last frames and in the BEV. Smaller problems go to the problem notepad for the audit--fix loop. After each step from camera and ground onward, the agent looks at what the step made (an overlay sheet or crops, and the BEV); a gross problem is triaged, planned, fixed and reassessed right there, before the next step builds on it. With the warm models, this makes the initial build already accurate.

\begin{table}[h]
\centering
\caption{\textbf{Construction order on video.} Each phase ends at its check bar.}
\small
\renewcommand{\arraystretch}{1.15}
\begin{tabular}{@{}p{2.3cm} p{11.0cm}@{}}
\toprule
\textbf{Phase} & \textbf{Steps} \tabularnewline
\midrule
\raggedright A.~Environment & \raggedright (1)~Look at the clip: 6--8 frames, ego speed and yaw, day or night, camera jolts. (2)~Camera and ground: a metric-scale check, one ground layer. (3)~Road model: a road frame per street, lane lines at measured offsets, kerbs and crosswalks, continued past the view. \tabularnewline
\raggedright B.~Buildings, street furniture & \raggedright (4)~Buildings: static-world proposal; facade strips cut where a building ends; squared to the road at least 2\,m behind the kerb; no box over the sky; bases on the ground; far frontage filled. (5)~Lights, signs and poles: each reviewed on raw crops, light states pinned. \tabularnewline
\raggedright C.~Objects & \raggedright (6)~Vehicles: tool tracks; 2D check (does D-FINE see a vehicle under each box?), weak tracks settled first; one car, one track; moving or parked; movers straight along their lanes; headings and sizes; missed cars added; parked rows on their kerbs; persistence (parked cars held for the whole clip, movers continued before and after the view, no pop-ins); overlaps; ground; buildings checked against the cars. (7)~Pedestrians: plates from D-FINE boxes and RTMPose skeletons, each reviewed on crops and kept only where a clear skeleton exists; cyclists as 3D boxes. (8)~Trees. \tabularnewline
\raggedright D.~Audit & \raggedright Whole-scene audit--fix loop (App.~\ref{app:audit}), then the final step. \tabularnewline
\bottomrule
\end{tabular}
\label{table:build_order}
\end{table}

On an image, the agent builds the complete world early, in the same layer order, and patches it in later steps. For the landmark worlds, the first cell ran the one-call measuring tools of the earlier harness together (App.~\ref{app:cells}), and the first build was then a complete world: the camera fixed, the landmark placed from its true size, junk removed, and the road, frontage and imagined rows added. A landmark world must also pass a drive check: the planned 185-frame drive is rendered exactly as the generation condition at nine sample frames on one sheet, and the drive lane must be clear, both sides furnished, the landmark silhouette kept and the traffic realistic.

\subsection{Cells and Feedback}
\label{app:cells}

\paragraph{Cell format.} Every cell starts with a header:
{\footnotesize
\begin{verbatim}
# STAGE: build <step> | assess <checklist> <coarse|mid|fine> | triage
#        | plan P# | fix P# | reassess P# | final
# SAW:   what the previous output / the photo showed
# DO:    what this cell does
# OBJECTIVE: target state in code-world terms       (plan cells only)
# ROUTE:     edits in order, mid-checks             (plan cells only)
\end{verbatim}}
\noindent The kernel runs a cell only if these fields are present. Following SpatialClaw, it validates only this format, not the reasoning.

\paragraph{Record.} After each cell, the harness prints the elements added, removed or changed under their code-world names (\eg, \texttt{agent:veh012}, \texttt{building:b003}) and appends one record (stage, problem id, header fields and changes) to a construction log. The problem notepad only records; it decides nothing.

\paragraph{One program per step.} A build step edits the world program and runs one rebuild, which resets the world and re-runs the whole program. Tool proposals are memoized per kernel, so a rebuild takes seconds: about 4.6\,s for the video starter, and a median of 7\,s and 15\,s for the image and video worlds of the earlier harness (90th percentile 16\,s and 47\,s). The first build is a complete draft of every layer, and later steps patch it.

\paragraph{One feedback sheet per change.} After every cell that changes the world, the kernel prints one combined sheet and a short digest; the agent opens other views only for a specific question. The video sheet shows overlays at the first, middle and last frames, the condition rendering of the middle frame, and a BEV with every trajectory. The image sheet shows the overlay, the condition rendering with the BEV road, and the BEV world. The digest gives counts per class (observed or built, moving or static), the camera height and pitch, and rule violations: buildings overlapping by more than 0.5\,m$^2$, vehicles more than 15$^\circ$ off the nearest road line or inside a building, moving tracks shorter than 10 frames, tracks jumping faster than 25\,m/s, and same-frame track overlaps.

\paragraph{Measure cells.} A measure cell is the agent's own code on the skills of App.~\ref{app:skills}: several measurements in one cell, printed as compact tables. The earlier harness instead had one-call measuring tools that answer one question with a short table and change nothing: on images, the camera height, pitch and roll from three cues (vanishing point, DA3 road plane, their combination); a landmark's SAM~3 silhouette, its distance from the true size, its bearing and its widths at 10 heights; the road heading, lane lines and widths; every box's heading relative to the road; and building tops against the Mask2Former skyline; on video, per-track motion, speed, heading, size and D-FINE support with in-building, overlap, jump and pop flags.

\paragraph{Context.} \texttt{api} prints a skill's signature and its one-line docstring instead of the toolkit source; with the earlier toolkit, reading source cost 26 of 108 model calls in one video run. Every command prints its measured median and 90th-percentile duration and the one poll to make, as 35 of 108 calls in that run were re-polls of a running command. Cell outputs are capped.

\subsection{Audit--Fix Loop}
\label{app:audit}

The loop follows the full procedure brief.

\paragraph{Audit.} The agent audits at three scales. At scene scale, \texttt{assess.coarse} gives overlay sheets, physical problems (overlaps, floating boxes, buildings on the road, over the sky or hiding objects, camera jolts), timelines (pops, gaps, blinks), lights and signs, and the static layout in the BEV, together with stills across the clip of the world and of the BEV. At region scale, \texttt{assess.mid} and BEV close-ups cover one crowded area or time span. At element scale, \texttt{assess.fine} shows one element, \texttt{assess.strip} one element over the clip, and \texttt{assess.track\_sheet} one crop per track. The agent goes closer until the problem is clear (which element, which frames, how wrong) and opens it in the notepad.

\paragraph{Triage.} Each problem gets one of five severity levels, by instance class and error magnitude (Tab.~\ref{table:triage}). Gross errors include a car with no box or a box with no car; a box flying, sunk, sliding, blinking, facing backwards or meters off its pixels; a building on the road or over the sky; and a lane line across the road. An error that damages a vehicle or a person takes their row.

\begin{table}[h]
\centering
\caption{\textbf{Severity triage.} Severity by instance class and error magnitude, from S1 (critical) to S5 (negligible).}
\small
\setlength{\tabcolsep}{5pt}
\begin{tabular}{@{}p{4.2cm} cccc@{}}
\toprule
\textbf{Class} & \makecell{\textbf{Gross}\\{\scriptsize broken in}\\{\scriptsize plain view}} & \makecell{\textbf{Clear}\\{\scriptsize visible,}\\{\scriptsize near or mid}} & \makecell{\textbf{Small}\\{\scriptsize tenths of m,}\\{\scriptsize far, border}} & \textbf{Trivial} \tabularnewline
\midrule
\raggedright Vehicles, then pedestrians and cyclists & S1 & S2 & S3 & S5 \tabularnewline
\raggedright Buildings & S2 & S3 & S4 & S5 \tabularnewline
\raggedright Road (lanes, kerbs, crosswalks, the street beyond the view) & S2 & S3 & S4 & S5 \tabularnewline
\raggedright Traffic lights, signs and poles; trees & S3 & S4 & S5 & S5 \tabularnewline
\bottomrule
\end{tabular}
\label{table:triage}
\end{table}

\paragraph{Plan, fix and reassess.} A plan states the fixed state in code-world terms and the cheapest route to it. Fixes proceed most severe first and are checked as they go. A reassessment looks at the scale where the problem was found, at the elements that the cell record lists as changed, and at their neighbors. The problem is then closed as fixed, partial, unresolved or not a problem; after two failed fixes, it is closed as unresolved, with the reason. The severity cutoff tightens as the budget runs out: S1--S4 in the first round, S1--S3 in the second, S1--S2 in the third, and S1 only near the time limit. The loop ends when a fresh audit finds no problem above the cutoff. The final step snaps the world to the ground, saves and exports it, reloads it and renders a few frames, including the first and last, takes one last look at the goals, submits the full-rate renderings and stops the kernel.

\paragraph{Sessions.} With the lean briefs, a run is one session of at most 20 cells plus build steps, with no handoff. The landmark worlds used two sessions of the earlier harness, with the kernel persisting between them. The first (at most 12 cells) measured, built the complete world, made the biggest fixes, and wrote a handoff of at most 40 lines: what is good, the remaining problems ranked, and the last sheet. The second, a fresh session of at most 10 cells, read the handoff, the program and the last sheet, then fixed and finished. On London, for example, the first cell ranged Elizabeth Tower from its true height of 96\,m, and the final world program has 212 lines.

\paragraph{Design principles.} (i)~The agent has the final call and tools only propose: the agent keeps, changes or undoes every tool output, and can lock its decisions. Automatic end-of-run passes that overrode the agent made the worlds worse and were removed. (ii)~The reasoning structure (the cell header, the audit--triage--plan--fix--reassess cycle, the severity table and the cutoff) is scaffolding in the brief; code checks only the header format, keeps records and offers optional tools. (iii)~Fast defaults keep the cost down: a proposal that cannot be confirmed on its crop in one look is left out, a tool result that already sits on the photo is accepted, a track with no D-FINE vehicle under it is deleted, and two failed fixes close a problem. (iv)~Fewer, bigger calls (App.~\ref{app:agent_cost}).

\subsection{Skill Library}
\label{app:skills}

The skill library was found in three steps: the agents wrote their own tools, we collected them, and we then reduced them to the few general skills that every procedure was built from.

\paragraph{Discovery.} Where no tool fits, the agent writes its own code. It can read, patch or replace any toolkit function in its own kernel only: the files on disk never change, and every adapted version is recorded. A helper that the agent will call again is saved to a shared helper file; we added this store after agents spent 55--78\% of the code they wrote rewriting the same helpers (overlays, crop sheets, pixel lifts, kerb shifts). Every cell's code goes into the construction log, and every run ends with a tool wishlist that includes the tools the agent wrote itself.

\paragraph{Collection.} We extracted the code of six video runs into seven modules (geometry, road, buildings, static objects, vehicles, pedestrians and vegetation): 72 public functions in about 3{,}200 lines, with scene constants turned into parameters, a dry run by default, and all 60 self-tests passing. Agents kept re-implementing some procedures independently: the pixel-to-3D lifts onto the ground, onto a facade plane or by triangulation (five agents of one round); lane offsets from lane-marking pixels (agents on Pittsburgh, Miami and Detroit clips); a building's height from the skyline; far buildings placed from their pixel extent; and gap filling for vehicles that pop in and out of view (3 of 5 runs of one round).

\paragraph{Reduction.} Off-the-shelf models are free to query, and the large heuristic toolkit no longer helped the build. We therefore removed its scene-specific, redundant layer (track fusion, the static-world proposal, the road model, and the building, vehicle, pedestrian and vegetation heuristics) and kept the general skills from which all these procedures were built (Tab.~\ref{table:skills}). The agent composes each recurring procedure from them in a few lines: lane offsets, for example, are a Vistas lane-marking mask from \texttt{mask}, cast onto the ground by \texttt{ray\_ground}, and a histogram across the road. The pixel-to-3D lift that five agents had rewritten survives as \texttt{ray\_ground} and \texttt{points}. The skill set has 379 lines in all (261 for video, 118 for images). Most skills are 3--10 lines and take at most 3 arguments; the largest are \texttt{I.fit\_camera} (13 lines) and \texttt{D.det3d} (17), and \texttt{W.track} takes 10 arguments because it constructs a block.

\begin{table}[h]
\centering
\caption{\textbf{The lean skill set.} \texttt{I}: image, \texttt{D}: video clip, \texttt{W}: world builder; unprefixed skills exist on both. Every skill only proposes or reads; the world changes only through the agent's own program.}
\footnotesize
\begin{tabular}{@{}>{\raggedright\arraybackslash}p{4.6cm} p{7.4cm} c@{}}
\toprule
\textbf{Skill} & \textbf{What it does} & \textbf{Lines} \tabularnewline
\midrule
\texttt{I.fit\_camera()} & \raggedright camera height, pitch and roll from the DA3 road plane (near band, then out to 80\,m); a proposal & 13 \tabularnewline
\texttt{I.ray\_ground(uv)} & \raggedright pixels to 3D points on the ground plane (NaN above the horizon) & 3 \tabularnewline
\texttt{D.points(t, mask)}, \texttt{I.points(mask)} & \raggedright masked pixels to 3D points from DA3 depth & 4--5 \tabularnewline
\texttt{D.project(t, P)}, \texttt{I.project(P)} & \raggedright 3D points to pixels and depth, to check a block against the image & 3 \tabularnewline
\texttt{D.ground\_z(xy)} & \raggedright ground height at any $(x, y)$ from the ego path or the camera fit & 3 \tabularnewline
\texttt{D.pose(t)}, \texttt{D.cam(t)}, \texttt{D.depth(t)} & \raggedright ego and camera poses (multi-view DA3) and metric depth & 3 each \tabularnewline
\texttt{det3d(t)} & \raggedright WildDet3D 3D boxes per frame (not tracked; headings may be 180$^\circ$ off) & 10--17 \tabularnewline
\texttt{det2d(t, cls)} & \raggedright D-FINE 2D boxes (car, truck, bus, person, traffic light, stop sign, \dots) & 9 \tabularnewline
\texttt{seg(t)}, \texttt{mask(names, src)}, \texttt{vistas(t)} & \raggedright Mask2Former and Mapillary Vistas labels and class masks (lane markings, kerbs, poles, \dots) & 3--5 \tabularnewline
\texttt{instances(group)}, \texttt{instance\_mask(t, i)} & \raggedright SAM~3 video instances (dynamic, static, building, wall) and their per-frame masks & 6--9 \tabularnewline
\texttt{pose2d(t, boxes)} & \raggedright RTMPose keypoints for person boxes & 4 \tabularnewline
\texttt{sam3(prompts, box)}, \texttt{wd3d(prompts, box)} & \raggedright SAM~3 or WildDet3D on the warm server, on a frame or a close-up box & 3--10 \tabularnewline
\texttt{W.track}, \texttt{W.static}, \texttt{W.prism}, \texttt{W.tree}, \texttt{W.line} & \raggedright the block primitives in which the world program is written (image: \texttt{cv.add\_box}, \texttt{add\_sign}, \texttt{add\_prism}, \texttt{add\_vegetation}, \texttt{add\_line}) & 2--10 \tabularnewline
\bottomrule
\end{tabular}
\label{table:skills}
\end{table}

\paragraph{Simplest form.} Each skill is a single general operation: a camera fit, a ray--plane intersection, a projection, a model query or a block constructor. It encodes no scene-specific heuristic, and it only proposes or reads. \texttt{api} prints its signature and one-line docstring, so the whole toolkit fits on the brief's API card. As the target is a general form, blocks on a ground and road model rather than an asset library or a graphics engine, the same skills serve images and video clips across Waymo Open, Argoverse~2, nuScenes and landmark photos.

\paragraph{Effect of the reduction.} With the same model (gpt-6-astra) on the first stage of a San Francisco clip, the lean skills took 23 model calls, 1.29M input tokens and no source reads, against 75 calls, 5.25M tokens and 18 source reads with the earlier toolkit. The video kernel starts in 90\,s instead of 4.5--9\,min.

\subsection{Cost}
\label{app:agent_cost}

Five mechanisms keep the construction cheap. (i)~\emph{Blocks, not assets}: a block is a class, a pose and an extent, with a trajectory if it moves; the agent never searches, places, scales or textures 3D models, and our renderer, not the agent, renders the condition. (ii)~\emph{Fewer, bigger calls}: every model call re-reads the whole context, so input tokens grow roughly quadratically with the number of calls. The world program rebuilt in seconds from cached proposals, one sheet and digest per change, compact measurement tables, long polling and no source reading all reduce the number of calls. (iii)~\emph{A compact brief and lean skills}: an older image harness of ours re-read about 20k tokens of manuals on every call, whereas a lean brief has about 5k characters, and its API card is the whole toolkit, with no source worth reading. (iv)~\emph{Warm models} answer in seconds, so the agent measures instead of guessing. (v)~\emph{General skills}: the agent composes each procedure from a few general skills instead of rewriting geometry from scratch or searching a large heuristic toolkit. On six landmark scenes with Claude Opus~5.5 at high effort, the earlier harness used 29.4M tokens against 76.5M for our first harness. The video worlds cost on average \$7.07 per clip in API usage (\$5.58--9.26 over five clips; Claude Sonnet~5.5, medium effort).

Tab.~\ref{table:agent_cost} compares our agent, with the lean skills, against a Blender agent that builds the scene from CC0 assets of Poly Haven without perception tools, on four image scenes with 3D ground truth (two from Waymo Open, two from Argoverse~2); both agents run gpt-6-astra. %
Building blocks instead of assets takes 39\% fewer input tokens and is 2.0$\times$ faster. The blocks world is also more accurate on most metrics, most clearly for map lines, which the Blender agent does not recover, and for signs, pedestrians and the camera height. It is slightly better in vehicle F1 at 4\,m, but worse in vehicle position error.

\begin{table}[h]
\centering
\caption{\textbf{Cost and accuracy of the blocks abstraction.} Our coding agent against a Blender agent that builds the scene from 3D assets, averaged over four image scenes with 3D ground truth (two from Waymo Open, two from Argoverse~2).}
\small
\begin{tabular}{l cc}
\toprule
\textbf{Metric} & \textbf{Ours (blocks)} & \textbf{Blender (assets)} \\
\midrule
Input tokens & \textbf{0.98M} & 1.60M \\
Time (min) & \textbf{11.6} & 23.7 \\
\midrule
Vehicle F1 @4\,m & \textbf{0.63} & 0.61 \\
Vehicle position error (m) & 1.49 & \textbf{1.31} \\
Pedestrian F1 & \textbf{0.25} & 0.18 \\
Sign F1 & \textbf{0.19} & 0.05 \\
Map-line F1 & \textbf{0.44} & 0.00 \\
\midrule
Camera height error (m) & \textbf{0.10} & 0.24 \\
\bottomrule
\end{tabular}
\label{table:agent_cost}
\end{table}

\section{Blocks-World Condition and Training-Set Curation}
\label{app:curation}

For training and evaluation scenes, the blocks world is not built by the agent but curated from the dataset annotations and the video by the fixed pipeline below (App.~\ref{app:requirements}). We refer to its rendering, the blocks-world condition, as the \emph{canvas}.

\subsection{Rendering and Curation}
\label{app:canvas}

\paragraph{Rendering.}
Canvases are rendered at $1920{\times}1280$ on a black background with a global floating-point z-buffer, Sutherland--Hodgman near-plane clipping and back-face culling, so that inter-instance occlusion is exact. Box edges are drawn as 2\,px black wires only where an adjacent face is front-facing, depth-tested with tolerance $\max(0.3, 0.03z)$. Dynamic instances are vehicles (red), pedestrians (white) and cyclists (yellow); stationary instances are buildings (blue, footprint prisms), vegetation (green, boxes) and traffic signs (orange). Each class occupies a hue band and each instance a unique hue within it, so no two instances in a scene share a color. Heading is encoded by a front-to-back shading gradient (front darkened by 0.22, back lightened by 0.60, opacity 0.90), fitted per pixel from the z-buffer. Vegetation boxes use a vertical opacity ramp from 0.15 at the base to 0.95 at the top, and crowns covering more than 40\% of the frame are culled per frame. HD-map road edges (orange), lane lines (blue) and crosswalks (white) are drawn as depth-occluded lines; lane centerlines are excluded.

\paragraph{Geometry lifting.}
Per-frame Mask2Former~\citep{cheng2022masked} panoptic segmentation (Cityscapes classes, with tracking) provides class masks, and Depth-Anything-3~\citep{lin2025depth} provides per-frame pointmaps, aligned to metric scale by a Huber-robust scale-and-shift fit against the ground plane or, where available, sparse LiDAR returns. Class-masked pixels, after a small per-segment boundary erosion to suppress edge bleed, are lifted into the world frame through the camera extrinsics and ego poses and accumulated over the clip. As depth error grows with range, far observations are superseded when the ego later passes closer: world space is binned into 2.5\,m cells, the closest observation distance $d_{\min}$ is recorded per cell, and a point is kept only if its observation distance is at most $\max(d_{\min}{+}8\,\text{m},\,1.4\,d_{\min})$, capped at 35\,m for cells ever observed within that range. The pruned cloud is voxelized at 0.3\,m, keeping one mean point per voxel.

\paragraph{Instance clustering.}
\label{app:cluster}
Voxels are rasterized onto a 0.4\,m bird's-eye-view grid of maximum height, normalized by the per-scene ground level (5th percentile of per-cell minimum height) and Gaussian-smoothed ($\sigma = 1.2$). Local maxima at least 2.5\,m apart and 0.8\,m above ground seed a marker-controlled watershed on the inverted height map, and clusters under 40 voxels are discarded. Each cluster then passes a distance-adaptive outlier filter: range-normalized 12-NN statistical outlier removal, a minimum cluster size decaying as $1/d^{2}$ with distance, and a rootedness constraint of at most 8\,m above the local ground along the ego path.

\paragraph{Box fitting and road priors.}
The box yaw is snapped to the tangent of the nearest HD-map lane centerline, and the extents are the $[0.08, 0.92]$ quantiles of the cluster's voxels in the yaw-rotated frame; a strict min/max would inflate the volume by ${\sim}1.9\times$ through the sparse depth-noise fringe. Ground-truth road geometry further constrains the static layer: the ground height is taken from the local road surface, and building points inside the HD-map road edges within 80\,m of the camera are purged, since the drivable surface cannot contain a building.

\paragraph{Buildings.}
For training-set construction, where building accuracy matters most, buildings are footprint prisms within 600\,m of the ego path, outlined by public building footprints where available; minimum-area rectangles are avoided, as they swallow the road and the ego. Heights come from public surveyed data where available (airborne LiDAR in US cities) and are otherwise triangulated from the video by intersecting each footprint's facade columns with the Mask2Former roofline and the Depth-Anything-3 depth of the pixels the footprint owns, using lower bounds when the roof is unobserved and nearest-neighbor filling otherwise. Where no footprints exist (Waymo Open), buildings are reconstructed from the video with the same lifting, refined with LiDAR facade fits and multi-view silhouette heights, and consolidated from facade slices into building instances.

\paragraph{Per-dataset preprocessing.}
Argoverse~2 frames are undistorted and center-cropped to $1920{\times}1280$ (3:2). Waymo lens distortion is reproduced by rendering an overscanned pinhole canvas and applying the inverse distortion map. nuScenes 3D boxes, annotated at 2\,Hz, are interpolated to the 12\,Hz camera sweeps (linear centers, SLERP rotations, per-sweep ego poses). For nuScenes, building outlines with median Mask2Former support below 0.35 across frames are removed as phantoms, and heights are clamped to the observed facade top.

\begin{rbtblock}
\subsection{Input Requirements}
\label{app:requirements}

The model itself consumes only the rendered blocks-world condition, a text prompt and, optionally, the real first frame. It never reads HD maps, LiDAR or annotation files, so any procedure that outputs a blocks world, rendered as in App.~\ref{app:canvas}, is a valid input. The auxiliary data used by the training-set curation above are therefore requirements of that curation, chosen because label quality matters most for training, and not of the method.

\paragraph{Training and evaluation scenes.}
For both the training and the evaluation scenes, dynamic instances come from the dataset 3D box annotations and the road layer from the dataset HD map, the same inputs the baselines require: MagicDrive-V2~\citep{gao2025magicdrivev2} and DreamForge~\citep{mei2024dreamforge} take ground-truth 3D boxes, an HD-map raster, six-camera calibration and ego poses, and TrackDiffusion~\citep{li2025trackdiffusion} takes ground-truth boxes projected to 2D. Our only additional layer is the static scene. Vegetation and signs are always lifted from the video; buildings use public footprints and surveyed heights only where available, and are otherwise reconstructed and triangulated from the video (App.~\ref{app:canvas}). LiDAR enters only the optional metric-scale alignment of the depth, for which the ground-plane fit is the fallback, the facade refinement of Waymo buildings, and the airborne building heights of US cities.

\paragraph{Scenes without annotations.}
Without any annotations, the coding agent (App.~\ref{app:agent}) builds the blocks world from a single image and its intrinsics, or from a front-camera clip and its calibration, with no HD map, 3D annotations or LiDAR. Tab.~\ref{table:requirements} lists, for every element of the blocks world, its source in the training-set curation and in the agent's construction.

\begin{table}[h]
\rbtcolor
\centering
\caption{\textbf{Input requirements.} Source of each blocks-world element for training-set curation and for construction by the coding agent, which uses no annotations, maps or LiDAR.}
\small
\begin{tabular}{@{}>{\raggedright\arraybackslash}p{2.3cm} p{4.8cm} p{5.9cm}@{}}
\toprule
\textbf{Element} & \textbf{Training-set curation} & \textbf{Coding agent (image or video)} \tabularnewline
\midrule
Camera & \raggedright Dataset intrinsics, extrinsics and ego poses & \raggedright Given intrinsics; height, pitch and roll from the DA3 road plane; per-frame poses from multi-view DA3 (video) \tabularnewline
Metric geometry & \raggedright DA3 pointmaps, scaled by the ground plane or sparse LiDAR & \raggedright DA3 depth; far objects ranged from known sizes or the street geometry \tabularnewline
Dynamic instances & \raggedright Dataset 3D box annotations with track IDs & \raggedright WildDet3D boxes on SAM\,3 vehicle instances, checked against D-FINE; pedestrians as plates around RTMPose skeletons \tabularnewline
Buildings & \raggedright Public footprints where available, else video and LiDAR reconstruction; surveyed or video-triangulated heights & \raggedright SAM\,3 and Vistas masks lifted through DA3 into footprint prisms; tops from the Mask2Former sky boundary \tabularnewline
Vegetation & \raggedright Geometric clustering of lifted points & \raggedright Lifted vegetation volumes \tabularnewline
Road layout & \raggedright HD-map road edges, lane lines, crosswalks; box yaw from lane centerlines & \raggedright Vistas lane markings, crosswalks and curbs lifted onto the ground; lane offsets measured from the paint \tabularnewline
Traffic signs and lights & \raggedright Geometric clustering of lifted points & \raggedright Vistas masks and D-FINE boxes; light states and sign text read from raw crops \tabularnewline
Motion & \raggedright Recorded trajectories & \raggedright Observed tracks (video) or planned by the agent (image); editable in code (App.~\ref{app:codeworld}) \tabularnewline
\bottomrule
\end{tabular}
\label{table:requirements}
\end{table}
\end{rbtblock}

\subsection{Human3.6M Augmentation}
\label{app:h36m}

To improve pedestrian generation and enable pose-level control, we synthesize 3{,}311 training clips in which Human3.6M~\citep{h36m_pami} subjects move through nuScenes training scenes. Single-person clips of subjects S1, S5, S7 and S8 are matted with MatAnyone~\citep{yang2025matanyone} and composited onto a frozen first frame of a real scene, so that only the humans (2--4 per clip) move. Each subject's ground trajectory is recovered by back-projecting its foot contact onto the scene's ground plane through the real camera, yielding a torso-centered 3D box consistent with the scene geometry. The box is rendered into the canvas like any other pedestrian, and the ground-truth COCO-17 skeleton is drawn inside it for pose-level control. The set is sampled at 15\% during the final training stage.

\section{Additional Implementation Details}
\label{app:impl}

\subsection{Training and Sampling}
\label{app:training}

\paragraph{Backbone.}
Cosmos-Predict2.5-2B~\citep{ali2025world} is a 28-block rectified-flow DiT (width 2048, 16 heads, full spatio-temporal self-attention, 3D RoPE) operating in the latent space of a Wan2.1 VAE~\citep{wan2025wan} (8$\times$ spatial and 4$\times$ temporal compression, 16 channels) with 2$\times$2 patchification and Cosmos-Reason1.1-7B text embeddings. At $1056{\times}704$, the latent grid is $88{\times}132$, \ie, $44{\times}66 = 2{,}904$ tokens per latent frame; a 25-frame training clip spans 7 latent frames and a 93-frame inference chunk 24. The DiT, VAE and text path are frozen during control-branch training.

\paragraph{Optimization.}
We use FusedAdam (weight decay 0.1, $\beta = (0.9, 0.99)$) with warm-up and cosine learning-rate schedules, power EMA, gradient clipping at 1.0, activation checkpointing, and FSDP over 8 NVIDIA L40S (46\,GB) GPUs with a global batch size of 24. Training proceeds in three stages totaling ${\sim}$27k iterations: \chg{first} on Waymo Open and Argoverse~2 (peak learning rate $8{\times}10^{-5}$), \chg{then} with nuPlan added (peak $6{\times}10^{-5}$), and a final warm restart on the full mix (peak $4{\times}10^{-5}$, 200 warm-up iterations), sampled as nuScenes 35\%, Waymo Open and Argoverse~2 40\%, Human3.6M augmentation 15\%, and nuPlan 10\%; \chg{a checkpoint of the final stage}, selected on held-out generations, is used in all experiments. The training data comprises Waymo Open (996 scenes), Argoverse~2 (729), a curated nuPlan subset (about 3k; Las Vegas, Boston, Pittsburgh), nuScenes train (700), and 3{,}311 Human3.6M composites (App.~\ref{app:h36m}).

\paragraph{Objective and conditioning.}
We use the plain rectified-flow loss (Eq.~\ref{eq:flow_loss}) with a logit-normal time distribution (shift 5). The real first frame is provided as an image condition, at timestep 0.1, in 50\% of training clips, so a single model supports both layout-only and first-frame-conditioned generation. Text and canvas conditions are each dropped with probability 0.2. Source frames are used verbatim without temporal resampling, and the fps label is randomized in $[16, 20]$ during training.

\paragraph{Captions.}
Per-scene captions are generated by Cosmos-Reason1~\citep{agarwal2025cosmos} and encoded with Cosmos-Reason1.1. At evaluation, the prompt carries the city, a road description, the time of day, and the weather, \ie, the same information given to the baselines.

\paragraph{Sampling.}
We sample with EMA weights in bf16 using UniPC with 14 steps and classifier-free guidance 7.0 with the trained default negative prompt. Each pass generates 93 frames, the temporal RoPE extent of the base model's training, as longer single passes deform. Longer videos are generated in consecutive chunks overlapping by one frame, the last generated frame of each chunk serving as the conditioning frame of the next.

\begin{rbtblock}
\paragraph{Longer-clip fine-tuning.}
\label{app:fullchunk}
The model above is trained on 25-frame clips (7 latent frames) but generates 93-frame chunks (24 latent frames) at inference, so the later frames of every chunk lie outside the temporal extent seen in training, and small errors accumulate over a rollout. For the zero-shot experiments (Sec.~\ref{sec:exp_zeroshot}, App.~\ref{app:lyft}), we therefore fine-tune the same checkpoint on 61-frame clips (16 latent frames), the longest that our compute budget allowed, with all other settings unchanged. %
This reduces the train--test mismatch in chunk length without removing it, and improves visual quality in every window of the rollout (Tab.~\ref{table:quality_time_lyft}); we use this model for all zero-shot comparisons (Tabs.~\ref{table:zeroshot} and~\ref{table:quality_time_lyft}).
\end{rbtblock}

\subsection{Control Branch}
\label{app:arch}

The \chg{blocks-world condition} is encoded by the frozen VAE and patchified into control tokens. The control branch consists of seven blocks initialized as copies of base blocks 4--10, with zero-initialized input and output projections; the output of each control block is added to the hidden state after its corresponding base block. Only the control branch is trained.

\paragraph{Control signal injection layer sweep.}
\label{app:control_injection}
Our ControlNet branch consists of trainable copies of base DiT blocks whose zero-initialised output projections add a control residual to selected blocks of the frozen 28-block backbone, so the choice of injection sites decides where in the network the blocks-world layout can steer generation. We ablate this choice with five layouts, each trained from scratch under an identical protocol (same base weights, data, schedule and seed; control blocks copied from the base blocks they feed): the default VACE-style \emph{Spaced-14} layout (blocks $0,2,\dots,26$), and four contiguous, compute-matched seven-block layouts placed at increasing depth, \emph{First-7} (0--6), \emph{Early-mid-7} (4--10), \emph{Mid-7} (10--16) and \emph{Late-7} (21--27). Depth matters strongly. Late-7, which only reaches the last quarter of the network, never learns to follow the layout: it drifts to unrelated streets, invents vehicles and replaces pedestrians with implausible objects, and on the validation clip it trails every other layout by about 5\,dB PSNR across all matched checkpoints (17.8 vs.\ 22.2--23.1\,dB; LPIPS 0.43 vs.\ 0.22--0.25).

Among the early and middle placements, Early-mid-7 learns control fastest: at a matched early checkpoint (3k iterations) it is the most faithful to the real video on pedestrian-heavy scenes (PSNR 19.4\,dB, LPIPS 0.310, vs.\ 16.8\,dB / 0.426 for Spaced-14 and 17.5\,dB / 0.384 for First-7), and over training it attains the best LPIPS of all layouts on the validation clip (0.219). With enough training, the early and middle layouts and Spaced-14 converge to similar photometric quality (21.3--21.5\,dB, LPIPS 0.255--0.257 at the final checkpoints, vs.\ 20.0\,dB for First-7). Spaced-14 reaches the lowest validation loss (0.064 vs.\ 0.082 for Early-mid-7), but it uses twice as many control blocks. We therefore adopt Early-mid-7 (Tab.~\ref{table:abl_inject}): it matches the 14-block layout in output quality at half the control parameters, trains about 16\,\% and samples about 17\,\% faster, and places control where layer-relevance analyses of diffusion transformers find structure to be decided---in the early-to-middle blocks, before the late blocks that mostly refine texture.

\begin{table}[htb!]
\begin{center}
    \centering
    \caption{\textbf{Ablation on control injection layers.} ControlNet branches injected into different blocks of the 28-block base DiT, compared on Waymo pedestrian-heavy scenes and the training validation clip. Photometric agreement with the real video (frame 0, the given frame, excluded). Matched: every arm evaluated at the same training iteration.}
    \resizebox{\linewidth}{!}{%
        \begin{tabular}{c cc ccc ccc cc c}
            \toprule
            \multirow{3}{*}{\textbf{Injection layout}}
              & \multicolumn{2}{c}{\multirow{2}{*}{\textbf{Control}}}
              & \multicolumn{3}{c}{\textbf{Iter 3k (matched)}}
              & \multicolumn{3}{c}{\textbf{Final ckpt (81k--96k)}}
              & \multicolumn{2}{c}{\textbf{Val clip, 2.5k--77.5k (matched)}}
              & \multirow{2}{*}{\textbf{Val loss}} \\
            \cmidrule(lr){4-6}\cmidrule(lr){7-9}\cmidrule(lr){10-11}
              & \multicolumn{2}{c}{}
              & \multicolumn{3}{c}{3 scenes}
              & \multicolumn{3}{c}{3 scenes}
              & \multicolumn{2}{c}{mean over 31 ckpts}
              & \\
            \cmidrule(lr){2-3}
              & Blocks & \#
              & PSNR$\uparrow$ & SSIM$\uparrow$ & LPIPS$\downarrow$
              & PSNR$\uparrow$ & SSIM$\uparrow$ & LPIPS$\downarrow$
              & PSNR$\uparrow$ & LPIPS$\downarrow$
              & 33--44k$\downarrow$ \\
            \midrule
            Spaced-14 & 0,2,\dots,26 & 14
              & 16.76 & 0.597 & 0.426
              & \underline{21.38} & \underline{0.714} & \textbf{0.255}
              & \textbf{23.08} & \underline{0.221}
              & \textbf{0.0640} \\
            \midrule
            First-7 & 0--6 & 7
              & 17.47 & 0.624 & 0.384
              & 20.00 & 0.682 & 0.290
              & 22.17 & 0.246
              & \underline{0.0817} \\
            \textbf{Early-mid-7 (Ours)} & 4--10 & 7
              & \textbf{19.41} & \underline{0.650} & \textbf{0.310}
              & 21.27 & 0.710 & \underline{0.257}
              & \underline{22.74} & \textbf{0.219}
              & 0.0822 \\
            Mid-7 & 10--16 & 7
              & \underline{19.20} & \textbf{0.662} & \underline{0.327}
              & \textbf{21.45} & \textbf{0.720} & \underline{0.257}
              & 22.69 & 0.223
              & 0.0849 \\
            Late-7 & 21--27 & 7
              & 16.16 & 0.564 & 0.476
              & 20.49 & 0.692 & 0.276
              & 17.78 & 0.432
              & 0.0911 \\
            \bottomrule
        \end{tabular}
    }
    \label{table:abl_inject}
    \vspace{-15pt}
\end{center}
\end{table}

\subsection{Instance-Level KV Caching}
\label{app:kv}

\paragraph{Writing.}
Keys and values are captured in all 28 base self-attention blocks after the per-head QK/V RMSNorm and before RoPE, in a no-gradient forward pass of the clean latent at timestep 0, and stored in bf16; the control branch is not involved. A DiT token covers $2{\times}2$ latent cells over the raw-frame support of its latent slice (frame 0 alone, then 4 raw frames); its ownership by instance $i$ is the fraction of these support cells whose z-buffered dominant instance is $i$. A token is written only if this fraction is at least $\tau_{\text{write}} = 0.5$, purest tokens first.

\paragraph{Observation selection.}
Each latent slice of an instance is scored by completeness, the mean over visible box faces of the fraction of $4{\times}4$ surface bins seen (bucketed to 0.1), and then by visible token area: $\text{score} = 10^{4}\cdot\mathrm{round}(\text{completeness}, 1) + \min(\text{area}, 9999)$. Up to four slices are selected per instance and chunk; each additional slice must show a new dominant box face or lie at least two latent frames from every accepted slice, and cover at least $0.3\times$ the area of the best slice. A slice is eligible only if the instance lies within 75\,m of the camera, and vegetation is never written.

\paragraph{Budgets and bank management.}
Each observation stores at most 512 tokens, and at most 8{,}192 tokens are written per chunk across all instances, allocated by priority $\text{score}\times\text{class weight}\times\text{novelty}$ (class weight 1.0 for dynamic and 0.3 for static classes; novelty 1.5 for instances not yet in the bank). An observation exceeding the remaining budget is uniformly thinned, to at least 4 tokens, rather than dropped. The bank keeps at most four observations per instance: a new observation is appended if fewer are stored, and otherwise replaces the weakest one if its score, multiplied by 1.25 when it shows a box face absent from all retained observations, exceeds the weakest score. At most 128 instances are held, evicting the least recently seen, then lowest-scored, first.

\paragraph{Reading and warping.}
The read set is every instance that owns at least one cell of the target chunk's correspondence rasters and has a bank entry; no appearance matching is involved. Instances are visited in descending target area, and whole observations are read while they fit a budget of 4{,}096 tokens. Each stored token carries the mean box-local coordinate $(u,v,w)\in[-1,1]^3$ of its owned support cells. Its spatial RoPE position is assigned per target latent frame: for every frame in which the instance is visible, the coordinate is transformed by the instance's box pose in that frame, projected through the camera including radial and tangential distortion, and snapped to the nearest token cell, so that each query frame attends the memory under the instance's current position; tokens with depth below 0.05\,m or outside the grid are discarded in that frame. Every stored observation keeps its own temporal position (below) and no deduplication is applied, so several observations of an instance may land on the same target cell. The box warp places 98.6\% of tokens within one cell at a 15-frame gap and 91.4\% at a 40-frame gap, compared with 87\% and 82\% for an affine warp.

\paragraph{Temporal positions.}
The temporal RoPE coordinate of a memory token is $t_{\mathrm{obs}} - \Delta$ (Eq.~\ref{eq:rope_warp}), on the same fps-scaled temporal axis as the local tokens. At inference, consecutive 93-frame chunks overlapping by one frame give $\Delta = 23$, placing the previous chunk's tokens at slots $-23$ to $0$, where slot $0$ is the shared overlap frame. During training, reference windows ending 15--60 frames before the target place memory tokens at slots $-21$ to $-4$.

\paragraph{Attention.}
Query $q$ may attend memory column $j$ only if instance $\mathrm{inst}(j)$ owns at least $\tau_{\text{read}} = 0.3$ of $q$'s support cells, so a token on an instance boundary may see the memory of both instances; background tokens attend local keys only. The mask is implemented as an additive bias of $0$ or $-10^{4}$ (bf16-safe), and allowed memory logits additionally receive a fixed bias of $+3$, at training and inference alike. The local block runs FlashAttention~\citep{dao2022flashattention} over the chunk's own tokens and the memory block runs a memory-efficient kernel with the bias; the two are merged exactly through their \texttt{log-sum-exp} statistics, with an exact backward pass.

\paragraph{Training.}
The KV model fine-tunes the self-attention (QKV and output projections), MLP and adaLN parameters of all 28 base blocks (1.53B parameters) with the control branch frozen, at learning rate $2{\times}10^{-5}$ with a global batch size of 8 on 4 L40S GPUs, on Waymo Open and Argoverse~2 clips sampled such that an instance re-appears 15--60 frames after it was last seen. To force the model to rely on the memory, the current keys of eligible cells of returning instances are removed and the loss on returning-instance cells is up-weighted, in two phases: 2{,}000 iterations with 80\% of the eligible cells dropped in every sample and a loss weight of 5, followed by a warm restart in which dropout is applied to 60\% of the samples at a per-cell rate annealed linearly from 0.8 to 0.3 over 3{,}000 iterations with a loss weight of 3; the checkpoint after 1{,}250 iterations of the second phase is used. Neither the key removal nor the loss weighting is applied at inference. \rbt{For the ablation of Tab.~\ref{table:abl_kv}, each memory variant is fine-tuned separately from the same initialization with this protocol and budget, using the memory it is evaluated with, and all variants are evaluated on the same clips with the same seeds.}

\paragraph{Memory footprint.}
Measured on the re-appearance clips of App.~\ref{app:reappear} on one L40S, a 93-frame chunk has 69{,}696 local tokens per layer. The instance bank holds on average 4{,}520 tokens (0.97\,GiB of keys and values over all 28 layers in bf16) of which 2{,}887 are read per chunk (0.62\,GiB on the GPU), adding 4.1\% to the attention FLOPs and 9\% to the chunk sampling time (276\,s $\rightarrow$ 300\,s, plus a 22\,s write pass). Caching every token of the previous chunk instead reads 68{,}970 tokens (14.7\,GiB), doubles the attention FLOPs, and raises the chunk time by 58\% and the peak GPU memory from 28\,GiB to 40\,GiB.

\begin{rbtblock}
\subsection{Computational Cost}
\label{app:compute}

Tab.~\ref{table:compute} breaks down the cost of training-set curation (App.~\ref{app:canvas}) and of generation on $1920{\times}1280$ front-camera clips of 160--199 frames. Geometry estimation and blocks-world curation run once per scene and are amortized over all generations from it; the curation is purely algorithmic, needs no GPU, and parallelizes trivially across scenes and CPU nodes. The cost of construction by the coding agent is given in App.~\ref{app:agent_cost}. At generation time, the cost is dominated by the diffusion backbone, to which the instance memory adds about 9\% wall-clock time per chunk (App.~\ref{app:kv}, \emph{Memory footprint}).

\begin{table}[h]
\rbtcolor
\centering
\caption{\textbf{Computational cost per scene} of training-set curation and generation. GPU times on a single NVIDIA L40S unless noted.}
\resizebox{\linewidth}{!}{%
\begin{tabular}{l l l r}
    \toprule
    \textbf{Stage} & \textbf{Step} & \textbf{Hardware} & \textbf{Time} \\
    \midrule
    \multirow{3}{*}{Geometry estimation (once)}
      & Depth and pointmaps (DA3) & GPU & 12.2\,s (76\,ms/frame) \\
      & Semantic segmentation (Mask2Former) & GPU & 14.9\,s (186\,ms/frame) \\
      & Dynamic-instance mask tracking (SAM3) & GPU$^\ast$ & 102\,s (0.8\,s/frame) \\
    \midrule
    \multirow{4}{*}{Blocks-world curation (once)}
      & Pointmap alignment & CPU & 30\,s \\
      & Instance clustering and box fitting & CPU & 15\,s \\
      & Building geometry & CPU & 215\,s \\
      & Canvas rendering & CPU & 146--176\,s \\
    \midrule
    \multirow{2}{*}{Generation (per 93-frame chunk)}
      & Diffusion sampling, $1056{\times}704$, 14 steps, CFG & GPU & 276\,s (2.9\,s/frame) \\
      & Instance-memory write and read & GPU & +9\% \\
    \bottomrule
\end{tabular}
}

{\footnotesize $^\ast$ NVIDIA RTX PRO 6000. On this GPU, diffusion sampling takes 158\,s per chunk (1.7\,s/frame).}
\label{table:compute}
\end{table}
\end{rbtblock}

\section{Evaluation Details}
\label{app:eval}

\subsection{Metrics}
\label{app:metrics}

\paragraph{\rbt{Visual} quality.}
FVD is the content-debiased FVD with I3D features on $256{\times}256$ center crops; FID uses clean-fid with InceptionV3 features on individual frames. Both are computed at set level, comparing the generated clips with the real clips of the same scenes, and exclude frame 0 for every method. Every method is scored at MagicDrive-V2's pixel density (half of the raw $1600{\times}900$ camera): our $1920{\times}1280$ output is resized to $675{\times}450$, Panacea to $800{\times}400$ and TrackDiffusion to $800{\times}450$, with each real reference resized identically.

\paragraph{Instance controllability.}
The conditioning 3D boxes are projected into the camera, and a box is kept on a frame only if at least 60\% of it is visible under a z-buffer of all scene objects, buildings and vegetation, at least 90\% lies inside the image, and it is at least 25\,px tall; the target is its visible part. Generated frames are parsed per frame by YOLO11x~\citep{khanam2024yolov11} at 1280\,px. Vehicles match a detection at IoU $\geq 0.3$; pedestrians match if the detection center lies inside the box and its height is within $\pm$50\%. Track is the share of conditioned objects matched in at least 50\% of their visible frames. Each method is additionally compared with a ceiling computed on the real video processed exactly like its own output (resolution and crop), so that lower-resolution baselines are not penalized for resolution (App.~\ref{app:more_exp}).

\paragraph{Ego-motion controllability.}
The camera trajectory is recovered by Depth-Anything-3 from all frames in a single pass, anchored at the first frame, and brought to metric scale with the known camera height. ATE is the position RMSE (in m and in \% of path length) and speed error is computed over 1\,s windows; we additionally report the final heading error and the turn-rate error. We selected this estimator by benchmarking Depth-Anything-3, VGGT~\citep{wang2025vggt}, VGGT-Omega, and a feature-matching baseline (SIFT with essential-matrix estimation) on real clips, where Depth-Anything-3 with camera-height scale recovered the trajectories most accurately (3.4\% of path). \rbt{The ego-motion errors in Tab.~\ref{table:ex1a} are medians over scenes; we additionally report their per-scene distributions (App.~\ref{app:ego_dist}) to show whether a few large errors dominate the averages.}

\subsection{Baseline Settings}
\label{app:baselines}

\begin{table}[h]
\centering
\caption{\textbf{Baseline settings.} Conditions and generation settings used for each baseline.}
\small
\begin{tabular}{l p{3.4cm} p{6.2cm}}
    \toprule
    \textbf{Method} & \textbf{Condition} & \textbf{Setting} \tabularnewline
    \midrule
    TrackDiffusion & \raggedright 2D box tracks\rbt{, real image} & \raggedright Public SVD-based release (YouTube-VIS weights), with our projected boxes as its 2D tracks; 12\,Hz. \tabularnewline
    Panacea$^\dagger$ & \raggedright BEV layout sequence, text, real image & \raggedright Released Panacea+ checkpoint; 2\,Hz at $512{\times}256$. \tabularnewline
    DreamForge & \raggedright BEV map, 3D boxes, text & \raggedright DiT version (DriveArena); full-length 12\,Hz multi-view generation in 25-frame autoregressive chunks with 10-frame overlap. \tabularnewline
    MagicDrive-V2 & \raggedright BEV map, 3D boxes, text & \raggedright Official checkpoint; full-length 12\,Hz multi-view generation, front camera scored. \tabularnewline
    \bottomrule
\end{tabular}
\label{table:baselines}
\end{table}

\begin{rbtblock}
\paragraph{Input-matched setting.}
For the input-matched comparison (Sec.~\ref{sec:exp_zeroshot}), every baseline additionally receives the real initial frame: MagicDrive-V2 is conditioned on it as its first frame, and DreamForge uses it as its first RGB (motion-conditioning) frame.
\end{rbtblock}

\begin{rbtblock}
\subsection{Zero-shot Lyft Level~5 Benchmark}
\label{app:lyft}

Lyft Level~5~\citep{kesten2019lyft} is used by neither our training set nor that of any baseline, so it removes any advantage from familiarity with the evaluation locations. We evaluate 80 of its 180 scenes, sampled randomly. As for all evaluation scenes, the road layer and the dynamic instances come from the dataset HD map and 3D box annotations, and the static scene from the pipeline of App.~\ref{app:canvas} (App.~\ref{app:requirements}).
Each method generates the same 15.4\,s window (185 frames) from the front camera. FID and FVD are computed against the real front-camera keyframes (5\,Hz) with matched frame counts, and the instance and ego metrics follow App.~\ref{app:metrics}. We use the model fine-tuned on 61-frame clips (App.~\ref{app:fullchunk}) for all Lyft experiments.
\end{rbtblock}

\subsection{Counterfactual Benchmark}
\label{app:cf_bench}

The benchmark contains 20 counterfactual scenes built on real nuScenes validation clips: only the box list changes, while the map, the cameras and the ego motion stay real. In 10 scenes (mode A) a real vehicle takes over an out-of-distribution motion from a trigger frame on, its real boxes being deleted from the trigger; in the other 10 (mode B) a new vehicle enters from outside the view and performs the motion. The motions (Tab.~\ref{table:cf_families}) are spin-outs recorded in CARLA~\citep{dosovitskiy2017carla} (total heading change capped at $400^\circ$), NPC control-loss takes from public CARLA scenario libraries replayed with ScenarioRunner, and synthetic skids. An injected motion is scaled to the host vehicle's speed (3.9--11\,m/s at onset), follows the terrain height, keeps at least 8\,m from the ego, and must lie on the drivable area with its whole box inside the image in at least 80\% of the frames after the onset; slides decelerate at 2--6\,m/s$^2$ with a turn rate of at most $150^\circ$/s. Pedestrians are removed from these scenes. Each scene is one 93-frame window at 12\,Hz with the trigger at frame 12. Every method generates without a real first frame, ours from the layout, map and text alone and the baselines in their stock image-free settings, since with the real first frame given, our model locks onto the real vehicle's appearance and pose instead of the injected motion. Baseline inputs are obtained by editing the injected boxes into the official nuScenes 12\,Hz annotation rows; round-tripping the real boxes through the same conversion reproduces the official rows to within 8\,mm and $0.4^\circ$.

Motion following is scored with the WildDet3D~\citep{huang2026wilddet3dscalingpromptable3d} 3D vehicle detector on each method's front view, given that method's camera intrinsics. The detection with the highest 2D IoU ($\geq 0.3$) with the projected injected box is taken as the generated vehicle, and frames count from the onset while more than half of the projected box lies inside the image. We report the detection rate, the 2D IoU, the ground-plane center error, and the heading error made front/back-symmetric, $\min(e, 180^\circ - e)$, because the detector's orientation axis is reliable while its front/back sign flips on side and rear views. MagicDrive-V2 emits 89 of the 93 frames, so every method is scored on the common span.

\begin{table}[h]
\centering
\caption{\textbf{Counterfactual scenario composition.} The 20 scenes cover three motion families, each injected into 10 mode-A (real vehicle takes over) and 10 mode-B (new vehicle enters) hosts in total.}
\small
\begin{tabular}{l c c l}
    \toprule
    \textbf{Motion} & \textbf{\#} & \textbf{Heading change} & \textbf{Source} \\
    \midrule
    Spin-out & 8 & $360$--$400^\circ$ & CARLA Town10HD recordings (5 distinct takes) \\
    NPC control loss & 5 & $79$--$137^\circ$ & CARLA scenario libraries via ScenarioRunner (3 takes) \\
    Skid & 7 & $70$--$100^\circ$ & synthetic constant-deceleration slide \\
    \bottomrule
\end{tabular}
\label{table:cf_families}
\end{table}

\subsection{Re-appearance Benchmark}
\label{app:reappear}

The benchmark contains 30 target vehicles in 29 nuPlan clips from Las Vegas that are never used in training. Each vehicle is classified per frame as visible, partial or out of view from its projected box, a z-buffer of box hulls, and Mask2Former vehicle pixels. Clips are selected automatically such that the target is clearly visible, leaves the view for 2.0--15.1\,s (mean 9.0\,s; 23 of 30 gaps $\geq$4\,s), and returns. Vehicles leave by exiting the frame (15), by being driven past or behind the ego (11), or by occlusion from another object (4). Metrics are computed on the crop of the target's projected box in the frames after its return.

\subsection{Appearance Control and Free-View Generation}
\label{app:freeview}

Appearance control uses an identical canvas and seed (0), guidance 7.0, and 93 frames at $1056{\times}704$; only the text embedding changes, with the trained default negative prompt. Free-view canvases are rendered with the same renderer and color code as the driving canvases, from virtual cameras following \emph{orbit} (45\,m altitude, 70\,m radius), \emph{low orbit} (25\,m, 45\,m), \emph{span} (a straight pass at 55\,m over 260\,m), \emph{low span} (30\,m over 180\,m), \emph{survey} (110\,m, pitched $-72^\circ$), \emph{crane} (rising from 5 to 42\,m while pitching from $-8^\circ$ to $-48^\circ$), and low \emph{FPV} flights at 4--18\,m following the road network. No aerial or free-flying footage is used in training.

\section{Additional Experiments}
\label{app:more_exp}

\paragraph{Visual quality over time.}
Tab.~\ref{table:quality_time} reports FID and FVD in 4\,s windows with an equal number of samples per window (FID on 900 frames, FVD on 150 16-frame clips). \ours{} starts far ahead, as the given real first frame anchors the first seconds (FID 28.7, FVD 221.9 in 0--4\,s), and its quality drifts as the generation moves away from that frame (FID 60.8, FVD 375.2 in the last window), whereas MagicDrive-V2, which receives no image, is flat over the clip (FID 44--47, FVD 340--351). \ours{} keeps the lowest FVD over the first 8\,s and the second-lowest thereafter. DreamForge degrades toward the end of the clip (FVD 388.7 $\rightarrow$ 519.6). Per-window values exceed the set-level values of Tab.~\ref{table:ex1a}, as each window has fewer samples.

\begin{table}[h]
\centering
\caption{\textbf{Visual quality over time.} FID and FVD in 4\,s windows on nuScenes validation. Bold: best, underline: second best.}
\resizebox{\linewidth}{!}{%
\begin{tabular}{c cccc cccc}
    \toprule
    \multirow{2}{*}{\textbf{Method}} & \multicolumn{4}{c}{FID$\downarrow$} & \multicolumn{4}{c}{FVD$\downarrow$} \\
    \cmidrule(lr){2-5}\cmidrule(lr){6-9}
      & 0--4\,s & 4--8\,s & 8--12\,s & 12--15\,s & 0--4\,s & 4--8\,s & 8--12\,s & 12--15\,s \\
    \midrule
    DreamForge~\citep{mei2024dreamforge} & 51.2 & 49.6 & 50.3 & 56.5 & 388.7 & 377.2 & 434.0 & 519.6 \\
    MagicDrive-V2~\citep{gao2025magicdrivev2} & 46.1 & \underline{45.4} & \underline{44.4} & \underline{47.3} & \underline{343.3} & \underline{340.1} & \textbf{350.8} & \textbf{345.1} \\
    \midrule
    \textbf{Ours} & \textbf{28.7} & 47.5 & 53.5 & 60.8 & \textbf{221.9} & \textbf{299.4} & \underline{363.7} & \underline{375.2} \\
    \bottomrule
\end{tabular}
}
\label{table:quality_time}
\end{table}

\begin{rbtblock}
\paragraph{Why quality declines faster on nuScenes, and the zero-shot picture.}
\label{app:quality_decline}
We trace the faster decline of \ours{} in Tab.~\ref{table:quality_time} to three factors.

\emph{(i) Familiarity with the evaluation locations.} MagicDrive-V2 and DreamForge are trained on nuScenes alone, whose training and validation splits are recorded in the same city areas, and their BEV road maps and ego pose effectively identify the location. They can therefore largely recall scenery seen during training, which keeps their later windows close to the real frames, whereas \ours, conditioned only on a view-space canvas with no global map or location input, must generate this scenery. We therefore repeat the windowed evaluation on zero-shot Lyft Level~5 with matched inputs and frame counts (Tab.~\ref{table:quality_time_lyft}, top), where \ours achieves the lowest FID and FVD in every window by a wide margin.

\emph{(ii) Similarity to the specific scenes.} With only 80 videos per window, the reference set is essentially the evaluated scenes themselves, so FID and FVD partly reward reproducing those exact scenes. As \ours follows the real initial frame closely, its first window scores exceptionally well, and its score then rises as it generates content that the initial frame never showed, even when that content is realistic. To measure realism independently of scene similarity, we additionally score each window against a \emph{cross-scene reference}: an equal number of real frames drawn from the other scenes of the test set (Tab.~\ref{table:quality_time_lyft}, bottom). Against this reference, the FID of \ours stays flat over the first 8\,s (44.9 $\rightarrow$ 44.1), so most of its early rise reflects divergence from the specific scene, not lower realism. The baselines instead score better against other scenes than against their own (\eg, DreamForge 80.6 vs.\ 89.2 at 0--4\,s): they depart from the given scene almost immediately, so the flat FID of MagicDrive-V2 (87--92) reflects early failure rather than stability. Under both references, \ours achieves the best FID and FVD in every window.

\emph{(iii) Chunk-length mismatch.} Part of the decline is genuine. The base model is trained on 25-frame clips but generates 93-frame chunks, so the later frames of each chunk are out of distribution and errors accumulate along the rollout. Fine-tuning on 61-frame clips (App.~\ref{app:fullchunk}) improves both metrics in every window and makes the FID decline substantially less steep: cross-scene FID rises from 44.9 to 55.7 over the rollout, against 57.2 to 84.8 for the model trained on 25-frame clips. FVD is lower throughout (552.2--703.3 vs.\ 667.5--828.3), although it still rises at a similar rate.

\emph{The role of memory.} The instance memory is not designed to limit this decline. FID and FVD reflect frame- and video-level statistics, which are dominated by newly generated content, whereas the memory operates at the instance level, restoring the appearance of instances that leave the view and later return; in ordinary forward driving, such revisits are rare. Its role is the consistency of the generated world under revisits, which we evaluate separately (Sec.~\ref{sec:exp_c2}, App.~\ref{app:mem_general}).
\end{rbtblock}

\begin{table}[h]
\rbtcolor
\centering
\caption{\textbf{Visual quality over time, zero-shot.} FID and FVD in 4\,s windows on 80 Lyft Level~5 scenes, with all methods receiving the real initial frame and matched frame counts. \emph{Top:} scored against the real keyframes of the same scenes. \emph{Bottom:} scored against a cross-scene reference of real frames from the other test scenes, which measures realism independently of similarity to the specific scene. \ours{} is fine-tuned on 61-frame clips (App.~\ref{app:fullchunk}). Bold: best, underline: second best.}
\resizebox{\linewidth}{!}{%
\begin{tabular}{l cccc cccc}
\toprule
\multirow{2}{*}{\textbf{Method}} & \multicolumn{4}{c}{FID$\downarrow$} & \multicolumn{4}{c}{FVD$\downarrow$} \\
\cmidrule(lr){2-5}\cmidrule(lr){6-9}
& 0--4\,s & 4--8\,s & 8--12\,s & 12--15.3\,s & 0--4\,s & 4--8\,s & 8--12\,s & 12--15.3\,s \\
\midrule
\multicolumn{9}{l}{\emph{Same-scene reference}} \\
DreamForge~\citep{mei2024dreamforge} & \underline{89.2} & 111.2 & 129.8 & 139.3 & \underline{789.4} & \underline{887.9} & \underline{913.4} & 885.0 \\
MagicDrive-V2~\citep{gao2025magicdrivev2} & 99.6 & \underline{105.4} & \underline{97.1} & \underline{100.7} & 941.7 & 985.4 & 935.3 & \underline{878.4} \\
\textbf{Ours} & \textbf{24.9} & \textbf{33.9} & \textbf{41.9} & \textbf{49.3} & \textbf{326.3} & \textbf{487.8} & \textbf{585.7} & \textbf{638.9} \\
\midrule
\multicolumn{9}{l}{\emph{Cross-scene reference}} \\
DreamForge~\citep{mei2024dreamforge} & 80.6 & 102.0 & 125.8 & 137.5 & 758.2 & 867.4 & 913.2 & 963.3 \\
MagicDrive-V2~\citep{gao2025magicdrivev2} & 87.0 & 91.6 & 87.8 & 91.7 & 876.9 & 877.7 & 956.8 & 891.4 \\
\textbf{Ours} & \textbf{44.9} & \textbf{44.1} & \textbf{48.0} & \textbf{55.7} & \textbf{552.2} & \textbf{595.0} & \textbf{641.0} & \textbf{703.3} \\
\bottomrule
\end{tabular}
}
\label{table:quality_time_lyft}
\end{table}

\begin{figure}[htb!]
    \centering
    \includegraphics[width=\linewidth]{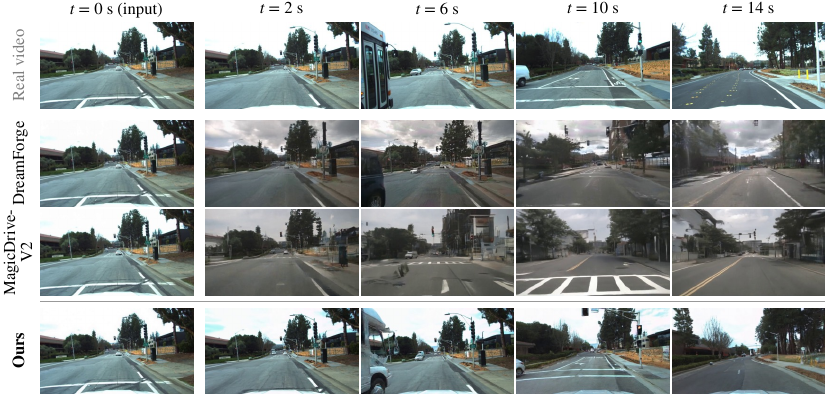}
    \caption{\textbf{Qualitative results: visual quality over time, zero-shot.} Lyft Level~5 scene \texttt{host-a011-1232731591} (closest to the median per-scene I3D distance of \ours{}); every method receives the real initial frame (left). DreamForge and MagicDrive-V2 redraw the scene within the first 2\,s, while \ours{}, fine-tuned on 61-frame clips, keeps the given scene and drifts slowly over the 15.4\,s clip (Tab.~\ref{table:quality_time_lyft}). Frames are centre-cropped to 16:9.}
    \label{fig:qual_quality_time_lyft}
\end{figure}

\paragraph{Detailed controllability.}
Tab.~\ref{table:ex1b} breaks the controllability of Tab.~\ref{table:ex1a} down by class and reports the full set of ego-motion errors. \ours{} follows the most vehicles and pedestrians and places them most precisely at the strict IoU threshold; Panacea, which receives a real image, keeps the most accurate pedestrian shapes and the lowest heading error, and DreamForge has the lowest turn-rate error, while \ours{} halves the camera position error of the closest baseline.

\begin{table}[htb!]
\begin{center}
    \centering
    \caption{\textbf{Detailed controllability in normal scenarios.} Per-class object control and full ego-motion errors on the same nuScenes clear-day scenes, where Heading and Turn denote the final heading and turn-rate errors of the recovered camera trajectory. Bold: best, underline: second best.}
    \vspace{5pt}
    \resizebox{\linewidth}{!}{%
        \begin{tabular}{c ccccc ccccc ccccc}
            \toprule
            \multirow{3}{*}{\textbf{Method}}
              & \multicolumn{10}{c}{\textbf{Object control}}
              & \multicolumn{5}{c}{\multirow{2}{*}{\textbf{Ego control}}} \\
            \cmidrule(lr){2-11}
              & \multicolumn{5}{c}{Vehicles}
              & \multicolumn{5}{c}{Pedestrians}
              & \multicolumn{5}{c}{} \\
            \cmidrule(lr){2-6}\cmidrule(lr){7-11}\cmidrule(lr){12-16}
              & Track$\uparrow$ & mIoU$\uparrow$ & R@0.3$\uparrow$ & R@0.5$\uparrow$ & CE$\downarrow$
              & Track$\uparrow$ & mIoU$\uparrow$ & R@0.3$\uparrow$ & R@0.5$\uparrow$ & CE$\downarrow$
              & ATE (m)$\downarrow$ & ATE (\%)$\downarrow$ & Speed (m/s)$\downarrow$ & Heading ($^\circ$)$\downarrow$ & Turn ($^\circ$/s)$\downarrow$ \\
            \midrule
            \textcolor{gray}{Real video}
              & \textcolor{gray}{95.9} & \textcolor{gray}{0.761} & \textcolor{gray}{96.6} & \textcolor{gray}{94.2} & \textcolor{gray}{4.7}
              & \textcolor{gray}{73.5} & \textcolor{gray}{0.594} & \textcolor{gray}{69.5} & \textcolor{gray}{51.1} & \textcolor{gray}{6.2}
              & \textcolor{gray}{2.00} & \textcolor{gray}{2.8} & \textcolor{gray}{0.15} & \textcolor{gray}{1.06} & \textcolor{gray}{0.24} \\
            \midrule
            TrackDiffusion~\citep{li2025trackdiffusion}
               & 34.5 & 0.590 & 37.5 & 24.9 & 13.0
               & 10.1 & 0.475 & 7.6 & 2.8 & 14.9
               & 22.68 & 55.8 & 5.58 & 5.59 & 1.44 \\
            Panacea$^\dagger$~\citep{wen2024panacea}
               & 59.7 & \underline{0.695} & 56.3 & 50.8 & \underline{7.6}
               & 13.6 & \textbf{0.553} & 15.3 & 9.6 & \textbf{7.9}
               & 12.10 & 15.2 & 2.69 & \textbf{1.52} & 1.03 \\
            DreamForge~\citep{mei2024dreamforge}
               & 44.0 & 0.455 & 44.7 & 12.4 & 18.6
               & 12.7 & 0.406 & 7.4 & 1.1 & 29.2
               & \underline{6.03} & \underline{8.6} & \underline{0.92} & 2.49 & \textbf{0.60} \\
            MagicDrive-V2~\citep{gao2025magicdrivev2}
               & \underline{88.6} & 0.671 & \underline{85.1} & \underline{75.6} & 8.4
               & \underline{32.2} & 0.505 & \underline{30.3} & \underline{14.5} & \underline{10.5}
               & 9.29 & 13.6 & 1.45 & \underline{1.88} & 0.74 \\
            \midrule
            \textbf{Ours}
              & \textbf{90.9} & \textbf{0.705} & \textbf{91.8} & \textbf{84.9} & \textbf{7.0}
              & \textbf{53.3} & \underline{0.510} & \textbf{50.3} & \textbf{24.8} & 11.2
              & \textbf{4.50} & \textbf{6.1} & \textbf{0.68} & 1.91 & \underline{0.62} \\
            \bottomrule
        \end{tabular}
    }
    \label{table:ex1b}
    \vspace{-15pt}
\end{center}
\end{table}

\paragraph{Ceiling-normalized tracking.}
Tab.~\ref{table:track_norm} normalizes Track by each method's own real-video ceiling, computed at its output resolution and crop. \ours{} reaches 94.7\% of its ceiling on vehicles and 72.5\% on pedestrians; even under this correction, the strongest baseline follows 92.4\% of vehicles and only 43.5\% of pedestrians relative to its ceiling.

\begin{table}[h]
\centering
\caption{\textbf{Ceiling-normalized tracking.} Track as a percentage of each method's real-video ceiling on nuScenes clear-day scenes. Bold: best, underline: second best.}
\small
\begin{tabular}{c cc}
    \toprule
    \textbf{Method} & Vehicles$\uparrow$ & Pedestrians$\uparrow$ \\
    \midrule
    TrackDiffusion~\citep{li2025trackdiffusion} & 35.8 & 13.5 \\
    Panacea$^\dagger$~\citep{wen2024panacea} & 62.1 & 19.3 \\
    DreamForge~\citep{mei2024dreamforge} & 45.9 & 17.1 \\
    MagicDrive-V2~\citep{gao2025magicdrivev2} & \underline{92.4} & \underline{43.5} \\
    \midrule
    \textbf{Ours} & \textbf{94.7} & \textbf{72.5} \\
    \bottomrule
\end{tabular}
\label{table:track_norm}
\end{table}

\paragraph{Rain and night scenes.}
Tab.~\ref{table:rain_night} reports controllability on the 24 rain and 15 night scenes of the nuScenes validation set, which are excluded from the clear-day tables. \ours{} keeps the lowest camera errors in both conditions, while MagicDrive-V2 tracks vehicles best at night, where the real-video ceiling itself drops to 91.5\%. Ego control degrades most for the baselines at night: their camera errors grow to 22--87\% of the path, against 14\% for \ours{} and 5\% for the real video.

\begin{table}[h]
\centering
\caption{\textbf{Controllability in rain and night scenes.} Vehicle tracking and ego-motion errors on the nuScenes validation scenes excluded from Tab.~\ref{table:ex1a}. Bold: best, underline: second best.}
\resizebox{0.85\linewidth}{!}{%
\begin{tabular}{c ccc ccc}
    \toprule
    \multirow{2}{*}{\textbf{Method}} & \multicolumn{3}{c}{Rain (24 scenes)} & \multicolumn{3}{c}{Night (15 scenes)} \\
    \cmidrule(lr){2-4}\cmidrule(lr){5-7}
      & Track$\uparrow$ & ATE (\%)$\downarrow$ & Speed (m/s)$\downarrow$ & Track$\uparrow$ & ATE (\%)$\downarrow$ & Speed (m/s)$\downarrow$ \\
    \midrule
    \textcolor{gray}{Real video}
      & \textcolor{gray}{87.3} & \textcolor{gray}{2.4} & \textcolor{gray}{0.22}
      & \textcolor{gray}{91.5} & \textcolor{gray}{5.1} & \textcolor{gray}{0.43} \\
    \midrule
    TrackDiffusion~\citep{li2025trackdiffusion} & 17.1 & 57.4 & 7.26 & 29.7 & 86.9 & 11.25 \\
    Panacea$^\dagger$~\citep{wen2024panacea} & 26.2 & 14.9 & 3.18 & 59.5 & 68.3 & 13.75 \\
    DreamForge~\citep{mei2024dreamforge} & 21.7 & 8.8 & 1.14 & 25.0 & \underline{22.2} & \textbf{2.77} \\
    MagicDrive-V2~\citep{gao2025magicdrivev2} & \textbf{84.3} & \underline{7.0} & \underline{0.97} & \textbf{94.6} & 34.3 & 4.60 \\
    \midrule
    \textbf{Ours} & \underline{81.4} & \textbf{6.1} & \textbf{0.81} & \underline{72.9} & \textbf{14.3} & \underline{2.86} \\
    \bottomrule
\end{tabular}
}
\label{table:rain_night}
\end{table}

\begin{rbtblock}
\paragraph{Distribution of ego-motion errors.}
\label{app:ego_dist}
Tab.~\ref{table:ego_dist} reports the per-scene distribution of the ego-motion errors of Tab.~\ref{table:ex1a}, which gives their medians: mean $\pm$ standard deviation, median and 90th percentile over scenes, with ATE given both in meters and as a percentage of the path length. \ours{} has the lowest median and 90th-percentile error on every metric, and its mean stays close to its median (ATE 5.68\,m vs.\ 4.50\,m), so its advantage is not driven by a few scenes. By contrast, the mean of MagicDrive-V2 is nearly double its median (17.90\,m vs.\ 9.29\,m), as a few large failures dominate its average.
\end{rbtblock}

\begin{table}[h]
\rbtcolor
\centering
\caption{\textbf{Distribution of ego-motion errors on nuScenes validation} (111 clear-day scenes). Mean $\pm$ standard deviation, median and 90th percentile (P90) over scenes. Bold: best, underline: second best.}
\resizebox{\linewidth}{!}{%
\begin{tabular}{l ccc ccc ccc}
\toprule
\multirow{2}{*}{\textbf{Method}} & \multicolumn{3}{c}{ATE (m)$\downarrow$} & \multicolumn{3}{c}{ATE (\%)$\downarrow$} & \multicolumn{3}{c}{Speed (m/s)$\downarrow$} \\
\cmidrule(lr){2-4}\cmidrule(lr){5-7}\cmidrule(lr){8-10}
& Mean$\pm$std & Median & P90 & Mean$\pm$std & Median & P90 & Mean$\pm$std & Median & P90 \\
\midrule
\textcolor{gray}{Real video} & \textcolor{gray}{2.25$\pm$1.73} & \textcolor{gray}{2.00} & \textcolor{gray}{4.01} & \textcolor{gray}{3.1$\pm$2.0} & \textcolor{gray}{2.8} & \textcolor{gray}{5.1} & \textcolor{gray}{0.17$\pm$0.15} & \textcolor{gray}{0.15} & \textcolor{gray}{0.32} \\
\midrule
TrackDiffusion~\citep{li2025trackdiffusion} & 26.56$\pm$22.04 & 22.68 & 56.21 & 382.8$\pm$1317.3$^\ddagger$ & 55.8 & 372.9 & 6.42$\pm$5.14 & 5.58 & 13.47 \\
Panacea$^\dagger$~\citep{wen2024panacea} & 13.95$\pm$12.70 & 12.10 & 28.50 & 22.9$\pm$28.2 & 15.2 & 43.4 & 3.58$\pm$3.39 & 2.69 & 8.03 \\
DreamForge~\citep{mei2024dreamforge} & \underline{8.02$\pm$7.54} & \underline{6.03} & \underline{17.98} & \underline{11.1$\pm$9.5} & \underline{8.6} & \underline{22.6} & \underline{1.09$\pm$0.89} & \underline{0.92} & \underline{2.37} \\
MagicDrive-V2~\citep{gao2025magicdrivev2} & 17.90$\pm$22.13 & 9.29 & 48.32 & 244.8$\pm$1387.8$^\ddagger$ & 13.6 & 78.7 & 2.51$\pm$2.97 & 1.45 & 5.50 \\
\midrule
\textbf{Ours} & \textbf{5.68$\pm$5.21} & \textbf{4.50} & \textbf{12.15} & \textbf{7.1$\pm$5.4} & \textbf{6.1} & \textbf{13.7} & \textbf{0.82$\pm$0.64} & \textbf{0.68} & \textbf{1.66} \\
\bottomrule
\end{tabular}
}

{\footnotesize $^\ddagger$ Dominated by a few scenes with very large relative errors.} %
\label{table:ego_dist}
\end{table}

\begin{figure}[htb!]
    \centering
    \includegraphics[width=\linewidth]{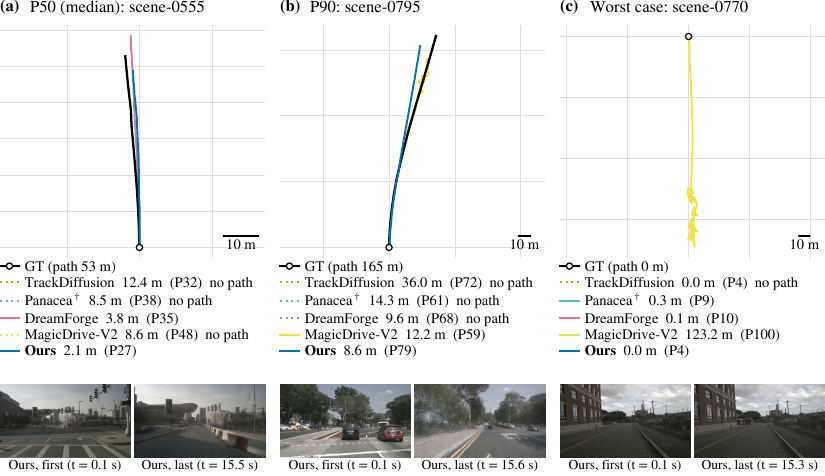}
    \caption{\textbf{Qualitative results: distribution of ego-motion errors.} Camera paths on the clear-day nuScenes validation scenes at the median (a, scene 0555), 90th percentile (b, scene 0795) and maximum (c, scene 0770) of the per-scene ATE pooled over all methods. Ground truth in black; coloured paths are recovered by Depth-Anything-3 from each generated video in the evaluator's frame (anchored at the first frame, metric scale from the camera height, no alignment). Below each panel: each method's ATE on that scene and its percentile within the method's own 111-scene distribution (P$x$). In (c) the ego vehicle stands still and MagicDrive-V2 drifts by 123\,m, the failure that pulls its mean up; \ours{} stays at 0.01\,m. TrackDiffusion's paths, and paths whose re-computation did not reproduce the scored ATE, are omitted (``no path''). Thumbnails: first and last frame generated by \ours{}.}
    \label{fig:qual_ego_dist}
\end{figure}

\begin{rbtblock}
\paragraph{Robustness to noisy conditions.}
\label{app:robust}
Blocks worlds curated from real videos contain errors in box placement and identity. As a generative model, \ours{} does not need pixel-exact conditions: it renders a coherent scene that follows the overall layout. To quantify this, we take 30 nuScenes validation scenes and perturb one clearly visible target vehicle per scene in the canvas in two ways: \emph{location jitter}, an independent Gaussian offset of the box in every frame ($\sigma = 0.1, 0.2, 0.3$\,m per axis), and \emph{box dropout}, where the box is removed in a random 10\%, 20\% or 30\% of frames, causing flicker. Controllability is measured against the clean boxes.
Controllability stays close to the clean setting as the noise grows (Tab.~\ref{table:robust}): the model generates a smooth, temporally coherent vehicle that follows the underlying trajectory rather than the frame-to-frame noise, and it bridges the frames where the box is missing.

\paragraph{Identity switches within a chunk.}
When a vehicle briefly leaves the frame and returns under a different instance ID within the same chunk, \ours{} preserves its appearance: full spatio-temporal attention within the chunk keeps the vehicle in context, and an abrupt change of appearance would be out of distribution for the model. Identity switches across chunks are discussed in App.~\ref{app:limitations}.
\end{rbtblock}

\begin{table}[h]
\rbtcolor
\centering
\caption{\textbf{Robustness to noisy conditions.} One target vehicle per scene is perturbed in the canvas (30 nuScenes validation scenes); controllability of that vehicle is measured against its clean box in the visible frames, with the center error (CE) in \% of the box diagonal.}
\small
\begin{tabular}{l c cccc}
\toprule
\textbf{Perturbation} & \textbf{Level} & Box recall{\scriptsize (\%)}$\uparrow$ & Track{\scriptsize (\%)}$\uparrow$ & mIoU$\uparrow$ & CE{\scriptsize (\%)}$\downarrow$ \\
\midrule
\textcolor{gray}{Real video} & \textcolor{gray}{--} & \textcolor{gray}{99.8} & \textcolor{gray}{99.7} & \textcolor{gray}{0.762} & \textcolor{gray}{3.66} \\
\midrule
None (clean) & -- & 96.0 & 96.4 & 0.722 & 5.77 \\
\midrule
\multirow{3}{*}{Location jitter} & $\sigma = 0.1$\,m & 96.6 & 97.0 & 0.713 & 6.15 \\
 & $\sigma = 0.2$\,m & 94.9 & 95.4 & 0.697 & 6.61 \\
 & $\sigma = 0.3$\,m & 94.3 & 94.7 & 0.681 & 7.43 \\
\midrule
\multirow{3}{*}{Box dropout (flicker)} & $p = 10\%$ & 95.4 & 95.3 & 0.706 & 6.56 \\
 & $p = 20\%$ & 96.4 & 96.3 & 0.696 & 6.95 \\
 & $p = 30\%$ & 94.1 & 93.8 & 0.688 & 7.46 \\
\bottomrule
\end{tabular}
\label{table:robust}
\end{table}

\begin{figure}[htb!]
    \centering
    \includegraphics[width=\linewidth]{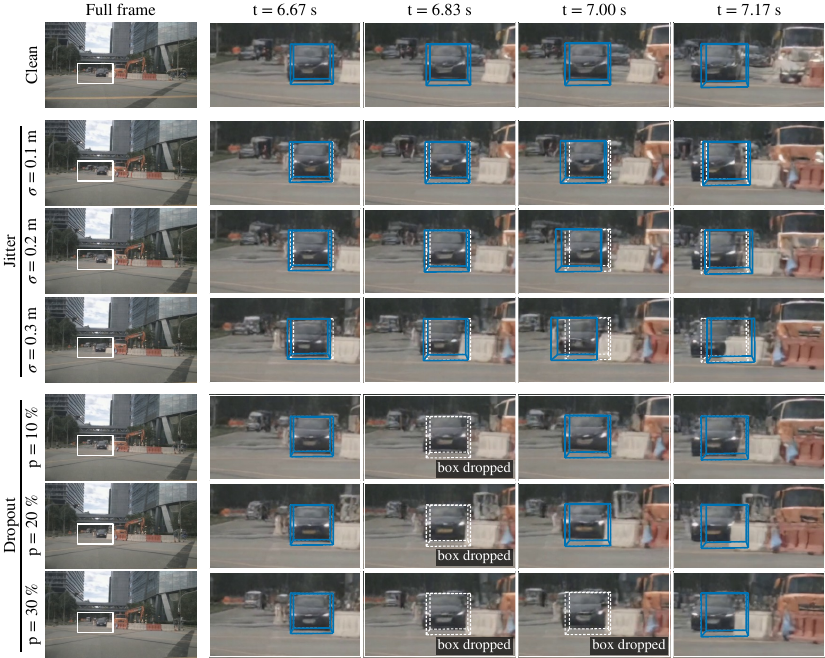}
    \caption{\textbf{Qualitative results: robustness to noisy conditions.} nuScenes validation scene-0345, one target vehicle perturbed (per-scene CE at $\sigma{=}0.3$\,m: 0.075, mean 0.074). Rows: clean boxes, location jitter ($\sigma{=}0.1/0.2/0.3$\,m), and box dropout ($p{=}10/20/30\,\%$); every row uses the same model and seed. Left: full frame at $t{=}6.67$\,s with the zoomed region (white); right: zoom on the target at four near-consecutive frames. Blue: perturbed conditioning box given to the model; dashed white: clean box. The generated vehicle follows the smooth underlying path rather than the jitter, and it is still rendered in frames whose box was dropped (``box dropped''). Full frames centre-cropped to 16:9.}
    \label{fig:qual_robust}
\end{figure}

\begin{rbtblock}
\subsection{Generality of the Instance-Level Memory}
\label{app:mem_general}

\paragraph{Buildings and vehicles.}
With the Cosmos-Predict2.5 backbone, we evaluate the memory on vehicles and on buildings, whose identity depends on fine facade detail over large image areas. We use a \emph{forward--reverse revisit} protocol on building-heavy scenes from Lyft Level~5~\citep{kesten2019lyft} and Argoverse~2~\citep{wilson2023argoverse}: the ego vehicle drives forward during the first chunk, and in the second chunk the ego trajectory and all instance trajectories are replayed in reverse. Every building and vehicle in the second chunk has therefore already been observed in the first, at the same pose. For each revisited instance, we compare its crop in the reverse chunk with its crop at the same pose in the forward chunk, using the visible area of each building's footprint prism and the projected 3D box of each vehicle, and report SSIM, LPIPS~\citep{zhang2018unreasonable} and PSNR (Tab.~\ref{table:mem_class}). %
Without memory, revisited instances drift after the chunk boundary: buildings lose or rearrange facade details such as windows, and vehicles change appearance. With memory, both retain their appearance consistency across the chunk boundary, even after leaving and re-entering the view in a new chunk.

\paragraph{Other backbones and domains.}
For the results of Tab.~\ref{table:mem_general}, we integrate the instance-level memory, with its design unchanged, into the general-purpose Wan2.1-VACE~\citep{jiang2025vace} backbone and fine-tune it on in-domain data. %
Videos are generated in consecutive chunks, each conditioned on the last frame of the previous chunk. As a model could carry identity across the boundary by copying it from that frame, we place the chunk boundary where the identity is not visible or heavily occluded, so that it can only be recovered from what the model saw earlier.
\emph{Pedestrians.} On WalkingTours~\citep{venkataramanan2024walkingtours}, we select 26 clips in which a target person leaves the frame and later re-enters, and set the boundary at a frame where that person is out of view. We crop the returning person and measure identity with a person re-identification model~\citep{he2023fastreid}: the cosine similarity to the person's first appearance and to the real person at the same frame, and the ReID Top-1 accuracy; LPIPS and PSNR measure the agreement with the real frame.
\emph{Faces.} On CelebV-HQ~\citep{zhu2022celebvhq}, we select 29 clips in which the person turns away and back, and set the boundary mid-turn, when only the profile or the back of the head is visible. ArcFace~\citep{deng2019arcface} and CurricularFace~\citep{huang2020curricularface} are face-recognition models that map an aligned face crop to an identity embedding; we report the cosine similarity between the embeddings of the frontal face that reappears in the next chunk and of the face before the turn, averaged over all clips.
In both domains, the backbone without memory generates a plausible but different person or face, whereas with memory it restores the original identity. The instance-level memory is therefore not tied to the driving domain or to our backbone, but is a general mechanism for instance consistency in long-video generation.
\end{rbtblock}

\begin{table}[h]
\rbtcolor
\centering
\caption{\textbf{Forward--reverse revisit consistency} on Lyft Level~5 and Argoverse~2 scenes (Cosmos-Predict2.5 backbone). Each revisited instance is compared with its own crop at the same pose in the forward chunk.}
\small
\begin{tabular}{l c ccc}
\toprule
\textbf{Class} & \textbf{Memory} & SSIM$\uparrow$ & LPIPS$\downarrow$ & PSNR$\uparrow$ \\
\midrule
\multirow{2}{*}{Buildings} & \xmark & 0.465 & 0.392 & 17.05 \\
& \cmark & \textbf{0.550} & \textbf{0.340} & \textbf{19.54} \\
\midrule
\multirow{2}{*}{Vehicles} & \xmark & 0.505 & 0.429 & 15.63 \\
& \cmark & \textbf{0.600} & \textbf{0.369} & \textbf{17.81} \\
\bottomrule
\end{tabular}
\label{table:mem_class}
\end{table}

\begin{figure}[htb!]
    \centering
    \includegraphics[width=\linewidth]{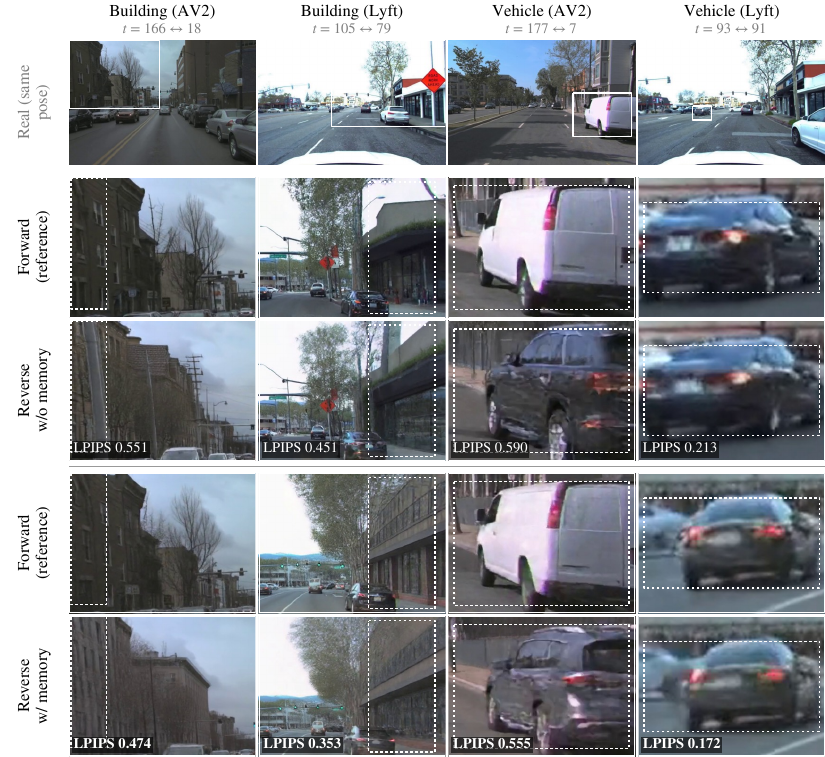}
    \caption{\textbf{Qualitative results: forward--reverse revisit consistency.} Crops of revisited buildings and vehicles (Argoverse~2 and Lyft Level~5, Cosmos-Predict2.5 backbone) at the same camera pose as in the forward chunk: return frame $t$ revisits forward frame $184-t$. Top: real frame at that pose with the crop window (white). Because the two models produce different forward chunks, each reverse crop is shown below its own model's forward reference; numbers are the LPIPS between the two (dashed: scored instance box). Instances are those nearest the median per-instance LPIPS improvement of each class. With memory, every revisited crop is closer to its forward reference (lower LPIPS), most visibly for the Lyft building facade; in the median AV2 vehicle case neither model recovers the forward-chunk van.}
    \label{fig:qual_mem_class}
\end{figure}

\begin{rbtblock}
\subsection{Input-Matched, Zero-Shot Comparison and Component Analysis}
\label{app:attribution}
\label{sec:exp_zeroshot}

\paragraph{Input-matched, zero-shot comparison.}
To remove both the input differences and any familiarity with the nuScenes locations, we re-run the comparison on Lyft Level~5~\citep{kesten2019lyft}, which none of the methods saw in training, giving both baselines the same real initial frame as \ours (80 scenes of 15.4\,s; App.~\ref{app:lyft}). Under these matched conditions, \ours outperforms both baselines in controllability and visual quality (Tab.~\ref{table:zeroshot}): the baselines reproduce the given frame but replace the street with generic, nuScenes-like scenery within about a second, whereas \ours stays faithful to it.

\paragraph{Where the gains come from.}
Tab.~\ref{table:zeroshot} also includes two controls that separate the contributions of the backbone, the initial frame and the blocks world: the Cosmos-Predict2.5 backbone given the real initial frame but no canvas, and \ours with the canvas only, without any initial frame. Both variants of \ours are trained to convergence. \emph{Controllability comes from the blocks world}: with the canvas alone and no initial frame, \ours already tracks 73.4\% of vehicles with an ego error of 4.4\% of the path, whereas its backbone without the canvas reaches only 20.8\% and 42.5\%, even though it receives the real frame. \emph{The initial frame provides similarity to the ground truth}: it fixes the appearance of the specific scene, which FID and FVD against the same scenes reward. \emph{Combining the two} gives the best visual quality, improving on the frame-only backbone (FID 37.2 $\rightarrow$ 23.6; FVD 780.4 $\rightarrow$ 548.9) as the canvas keeps the rollout on the observed street, while retaining the controllability of the canvas.

\paragraph{Visual quality without an initial frame.}
Canvas-only \ours receives no image at all and must invent the appearance of the street from coarse blocks. Even so, its FID is comparable to that of the baselines, which do receive the real frame, both against the same scenes (92.4 vs.\ 87.0 and 97.7) and against the cross-scene reference of Tab.~\ref{table:quality_time_lyft} (95.5 vs.\ 89.5 and 111.5), with a higher FVD.

\paragraph{Controllability with an initial frame.}
With the initial frame, the controllability of \ours stays at the level of the canvas-only model in vehicle tracking (73.0\% vs.\ 73.4\%) and far above that of every other frame-conditioned model (ego error 8.4\% vs.\ 40.6--59.1\% of the path). A small gap to the canvas-only model remains in ego error (8.4\% vs.\ 4.4\%) and pedestrian mIoU (0.421 vs.\ 0.464). We attribute it to the model having to satisfy two conditions at once. Without a frame, the model is free to synthesize content that fits the blocks exactly. With a real frame, it must also preserve the true geometry of the observed scene, which the coarse boxes and footprints only approximate; where the two disagree, the output follows the real scene and so deviates slightly from the specified layout and trajectory.
\end{rbtblock}

\begin{table}[h]
\rbtcolor
\centering
\caption{\textbf{Input-matched, zero-shot evaluation and component analysis.} Comparison on 80 scenes of Lyft Level~5~\citep{kesten2019lyft}, a dataset none of the methods saw during training. Init.\ marks models that receive the real initial frame; both baselines receive the same frame as \ours. The middle rows isolate the components of \ours: its backbone with the initial frame but without the blocks-world canvas, and \ours with the canvas only. FID and FVD are scored against the real frames of the same scenes and against the cross-scene reference of Tab.~\ref{table:quality_time_lyft} (other scenes). Track is in \%, with its share of the real-video ceiling in parentheses; ATE is in \% of the path length. Bold: best, underline: second best.}
\resizebox{\linewidth}{!}{%
\begin{tabular}{l c ccccc cc cc cc}
\toprule
\multirow{2}{*}{\textbf{Method}} & \multirow{2}{*}{Init.}
& \multicolumn{5}{c}{\textbf{Instance control}}
& \multicolumn{2}{c}{\textbf{Ego control}}
& \multicolumn{2}{c}{\textbf{Visual quality (same scenes)}}
& \multicolumn{2}{c}{\textbf{Visual quality (other scenes)}} \\
\cmidrule(lr){3-7}\cmidrule(lr){8-9}\cmidrule(lr){10-11}\cmidrule(lr){12-13}
& & Veh. mIoU$\uparrow$ & Veh. R@0.3$\uparrow$ & Veh. Track$\uparrow$ & Ped. mIoU$\uparrow$ & Ped. Track$\uparrow$
& ATE{\scriptsize (\%)}$\downarrow$ & Final heading{\scriptsize ($^\circ$)}$\downarrow$
& FVD$\downarrow$ & FID$\downarrow$ & FVD$\downarrow$ & FID$\downarrow$ \\
\midrule
DreamForge~\citep{mei2024dreamforge} & \cmark
& 0.481 & 36.4 & 27.6 (30.9) & 0.387 & 3.2 (6.1) & 40.6 & 2.11 & 845.0 & 97.7 & 875.5 & 111.5 \\
MagicDrive-V2~\citep{gao2025magicdrivev2} & \cmark
& 0.507 & 40.8 & 32.1 (36.0) & 0.329 & 3.2 (6.1) & 59.1 & 13.70 & 928.9 & 87.0 & 900.7 & 89.5 \\
\midrule
Baseline (Cosmos) + initial frame & \cmark
& 0.491 & 28.9 & 20.8 (23.3) & 0.346 & 1.1 (2.0) & 42.5 & 1.06 & \underline{780.4} & \underline{37.2} & \underline{642.8} & \underline{56.7} \\
\ours (blocks world only) & \xmark
& \textbf{0.640} & \textbf{79.6} & \textbf{73.4 (82.3)} & \textbf{0.464} & \textbf{21.1 (40.0)} & \textbf{4.4} & \textbf{0.34} & 1057.8 & 92.4 & 1104.9 & 95.5 \\
\midrule
\textbf{Ours} & \cmark
& \underline{0.631} & \underline{77.8} & \underline{73.0 (81.8)} & \underline{0.421} & \underline{20.0 (38.0)} & \underline{8.4} & \underline{0.55} & \textbf{548.9} & \textbf{23.6} & \textbf{622.9} & \textbf{48.2} \\
\bottomrule
\end{tabular}
}
\label{table:zeroshot}
\end{table}

\begin{figure}[htb!]
    \centering
    \includegraphics[width=\linewidth]{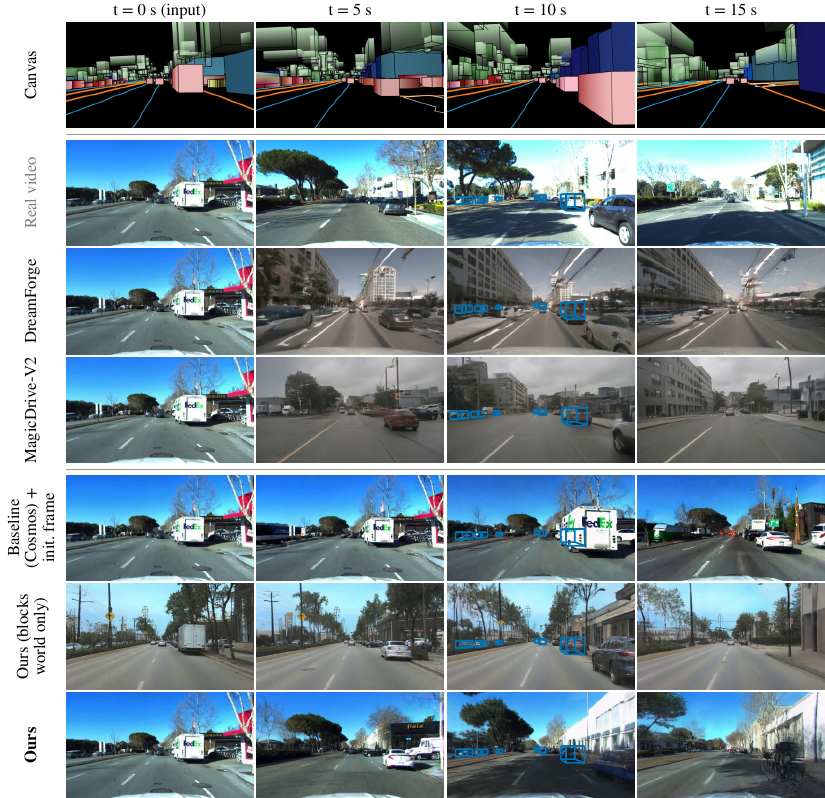}
    \caption{\textbf{Qualitative results: input-matched, zero-shot comparison and component analysis.} Lyft Level~5 scene \texttt{host-a011-1232485958} (median ego error of ours, 8.3\,\% of the path). The blocks-world canvas (top) drives layout and ego motion; the real initial frame (left) fixes appearance. DreamForge and MagicDrive-V2 receive the same initial frame but redraw the scene within seconds; Cosmos with only the initial frame keeps the appearance but does not follow the ego path (47\,\% error); the blocks world alone follows the layout (6.7\,\%) but invents the appearance. At $t=10$\,s, blue boxes show the Lyft ground-truth 3D boxes that pass the evaluator's visibility filter (vehicles solid). Frames centre-cropped to 16:9.}
    \label{fig:qual_zeroshot}
\end{figure}

\begin{rbtblock}
\subsection{Uncertainty and Breakdowns on the Re-appearance Benchmark}
\label{app:reappear_analysis}

We complement the re-appearance results of Tabs.~\ref{table:ex3} and~\ref{table:abl_kv} with uncertainty estimates and with breakdowns by absence duration and viewpoint change, over the 29 scenarios of the benchmark (App.~\ref{app:reappear}).

\paragraph{Uncertainty estimates.}
All methods are evaluated on the same scenarios, so we report paired differences with 95\% bootstrap confidence intervals (10{,}000 resamples over scenarios; one seed per method) in Tab.~\ref{table:reappear_ci}. Every interval excludes zero, and \ours wins on 22--29 of the 29 scenarios against each baseline on every metric. The memory itself also gives a significant gain, largest in identity (ReID similarity $+0.065$; ReID Top-1 26.1\% $\rightarrow$ 45.6\%).

\paragraph{Absence duration.}
\ours does not degrade as the absence grows (Tab.~\ref{table:reappear_absence}; Spearman correlation of PSNR with absence duration $\rho = +0.17$, $p = 0.37$), and it leads every baseline in every bin on both metrics. The identity gain from memory is positive in every bin and largest for the longest absences (ReID similarity $+0.069$, $+0.034$ and $+0.095$). In PSNR, memory adds 1.10\,dB and 0.91\,dB in the shortest and longest bins and is neutral at 4--10\,s ($-0.10$\,dB, CI $[-0.71, +0.61]$).

\paragraph{Viewpoint change.}
We measure the change in the camera's bearing in the vehicle's frame between the last frame before exit and the first frame after return, from the ground-truth boxes. The benchmark is dominated by small changes (median $4.5^\circ$; 22 of 29 below $30^\circ$). \ours has the best LPIPS and ReID similarity in both bins (Tab.~\ref{table:reappear_view}). In PSNR, it leads by 1.5\,dB below $30^\circ$ and is on par with the best baseline at $\geq 30^\circ$ (13.65 vs.\ 13.74, within one s.e.m., $n = 7$). The memory gain is clear below $30^\circ$ (PSNR $+0.69$ $[+0.14, +1.25]$; ReID similarity $+0.075$ $[+0.035, +0.116]$) and smaller at $\geq 30^\circ$ (PSNR $+0.03$, ReID similarity $+0.033$; not significant at $n = 7$). This is expected: after a large viewpoint change, the returning view shows surfaces that were not observed before the exit, which a memory of past appearance cannot supply. LPIPS worsens at $\geq 30^\circ$ for all methods.

In summary, the gain of the instance-level memory is statistically significant across the scenarios of the benchmark, the scores of \ours do not decay with absence duration, and \ours keeps the best identity and perceptual scores under both small and large viewpoint changes.
\end{rbtblock}

\begin{table}[h]
\rbtcolor
\centering
\caption{\textbf{Paired differences on the re-appearance benchmark} (\ours $-$ other; 29 scenarios). Mean with 95\% bootstrap confidence interval.}
\resizebox{\linewidth}{!}{%
\begin{tabular}{l ccc}
\toprule
\textbf{\ours vs.} & $\Delta$PSNR$\uparrow$ & $\Delta$LPIPS$\downarrow$ & $\Delta$ReID sim.$\uparrow$ \\
\midrule
TrackDiffusion~\citep{li2025trackdiffusion} & $+4.29$ {\scriptsize $[+3.49, +5.19]$} & $-0.207$ {\scriptsize $[-0.232, -0.183]$} & $+0.174$ {\scriptsize $[+0.124, +0.225]$} \\
Panacea$^\dagger$~\citep{wen2024panacea} & $+2.04$ {\scriptsize $[+1.12, +3.01]$} & $-0.170$ {\scriptsize $[-0.203, -0.140]$} & $+0.160$ {\scriptsize $[+0.110, +0.212]$} \\
DreamForge~\citep{mei2024dreamforge} & $+2.18$ {\scriptsize $[+1.42, +3.08]$} & $-0.114$ {\scriptsize $[-0.134, -0.095]$} & $+0.132$ {\scriptsize $[+0.085, +0.180]$} \\
MagicDrive-V2~\citep{gao2025magicdrivev2} & $+1.57$ {\scriptsize $[+0.69, +2.39]$} & $-0.077$ {\scriptsize $[-0.099, -0.055]$} & $+0.137$ {\scriptsize $[+0.086, +0.188]$} \\
\midrule
\ours w/o memory & $+0.53$ {\scriptsize $[+0.09, +0.99]$} & $-0.009$ {\scriptsize $[-0.017, -0.002]$} & $+0.065$ {\scriptsize $[+0.029, +0.101]$} \\
\bottomrule
\end{tabular}
}
\label{table:reappear_ci}
\end{table}

\begin{figure}[htb!]
    \centering
    \includegraphics[width=\linewidth]{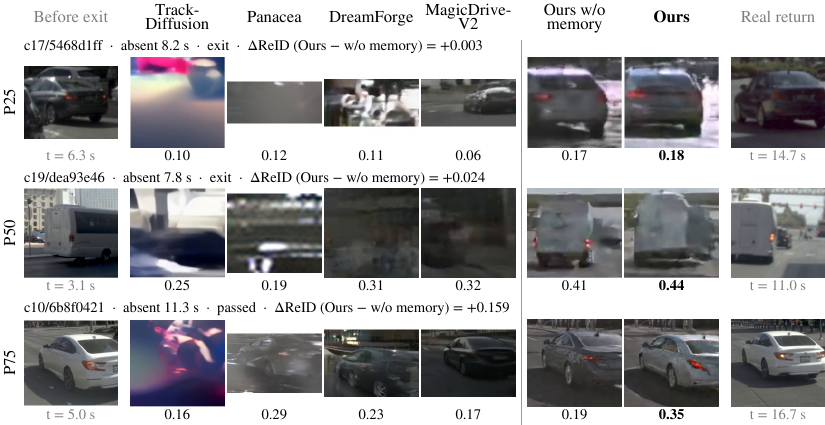}
    \caption{\textbf{Qualitative results: paired comparison on the re-appearance benchmark.} Crops of the target vehicle's projected box (+10\,\% margin, the crops the metrics are computed on) after it returns, for the scenarios at the 25th, 50th and 75th percentile of the paired memory gain $\Delta$ReID (Ours $-$ Ours w/o memory; $+0.003$, $+0.024$, $+0.159$). Left: the real target at its last visible frame before the exit; right: the real target at the shown instant. Numbers are each method's ReID similarity for that scenario (mean over all post-return frames; best in bold). Crops are shown at their own aspect ratio, without stretching. TrackDiffusion crops are taken from the evaluator's saved crop sheets.}
    \label{fig:qual_reappear_ci}
\end{figure}

\begin{table}[h]
\rbtcolor
\centering
\caption{\textbf{Re-appearance benchmark by absence duration.} Mean $\pm$ s.e.m.\ over the scenarios of each bin. Bold: best.}
\resizebox{\linewidth}{!}{%
\begin{tabular}{l cc cc cc}
\toprule
\multirow{2}{*}{\textbf{Method}} & \multicolumn{2}{c}{2--4\,s ($n=6$)} & \multicolumn{2}{c}{4--10\,s ($n=12$)} & \multicolumn{2}{c}{Over 10\,s ($n=11$)} \\
\cmidrule(lr){2-3}\cmidrule(lr){4-5}\cmidrule(lr){6-7}
& PSNR$\uparrow$ & ReID sim.$\uparrow$ & PSNR$\uparrow$ & ReID sim.$\uparrow$ & PSNR$\uparrow$ & ReID sim.$\uparrow$ \\
\midrule
TrackDiffusion~\citep{li2025trackdiffusion} & 11.14$\pm$0.58 & 0.151$\pm$0.038 & 10.07$\pm$0.41 & 0.143$\pm$0.025 & 10.49$\pm$0.59 & 0.121$\pm$0.036 \\
Panacea$^\dagger$~\citep{wen2024panacea} & 12.81$\pm$0.83 & 0.170$\pm$0.051 & 13.44$\pm$0.49 & 0.118$\pm$0.023 & 11.83$\pm$0.39 & 0.173$\pm$0.031 \\
DreamForge~\citep{mei2024dreamforge} & 11.54$\pm$0.65 & 0.196$\pm$0.046 & 12.47$\pm$0.62 & 0.156$\pm$0.024 & 13.21$\pm$0.69 & 0.191$\pm$0.023 \\
MagicDrive-V2~\citep{gao2025magicdrivev2} & 12.52$\pm$1.35 & 0.165$\pm$0.052 & 12.65$\pm$0.68 & 0.144$\pm$0.029 & 14.08$\pm$0.85 & 0.210$\pm$0.023 \\
\midrule
\ours w/o memory & 13.80$\pm$1.25 & 0.246$\pm$0.037 & \textbf{14.31$\pm$0.65} & 0.252$\pm$0.032 & 14.32$\pm$0.83 & 0.238$\pm$0.023 \\
\textbf{Ours} & \textbf{14.90$\pm$1.51} & \textbf{0.315$\pm$0.058} & 14.20$\pm$0.66 & \textbf{0.286$\pm$0.028} & \textbf{15.23$\pm$0.69} & \textbf{0.333$\pm$0.025} \\
\bottomrule
\end{tabular}
}
\label{table:reappear_absence}
\end{table}

\begin{figure}[htb!]
    \centering
    \includegraphics[width=\linewidth]{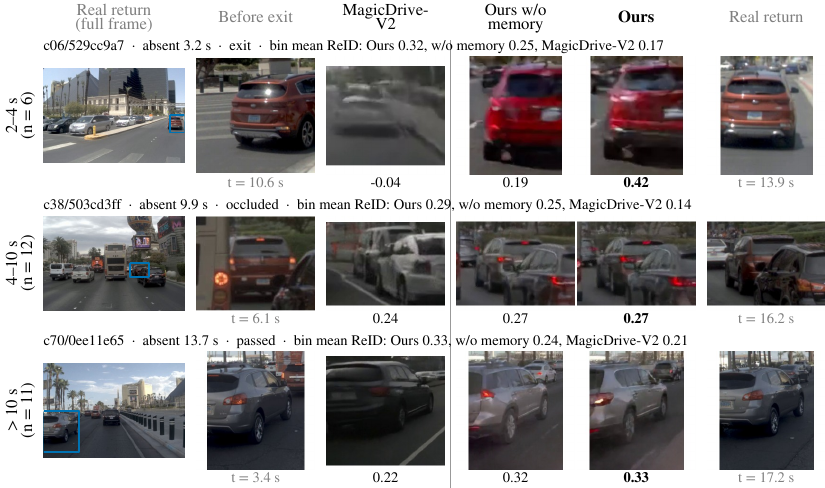}
    \caption{\textbf{Qualitative results: re-appearance by absence duration.} One scenario per absence bin (2--4\,s, 4--10\,s, $>$10\,s), chosen as the one whose ReID similarity for ours is closest to our bin mean. Left: the real frame at the return with the target's box; then crops of the target's projected box (+10\,\% margin) at its last visible frame before the exit, after the return for MagicDrive-V2, ours without and with memory, and in the real video. Numbers are per-scenario ReID similarities (best in bold); bin means are given above each row. Ours keeps the target's identity even after $>$10\,s out of view (bin mean 0.33 vs.\ 0.24 without memory). Crops are shown at their own aspect ratio, without stretching.}
    \label{fig:qual_reappear_absence}
\end{figure}

\begin{table}[h]
\rbtcolor
\centering
\caption{\textbf{Re-appearance benchmark by viewpoint change.} Change in the camera's bearing in the vehicle's frame between exit and return. Mean $\pm$ s.e.m.\ over the scenarios of each bin. Bold: best.}
\resizebox{\linewidth}{!}{%
\begin{tabular}{l ccc ccc}
\toprule
\multirow{2}{*}{\textbf{Method}} & \multicolumn{3}{c}{Below $30^\circ$ ($n=22$)} & \multicolumn{3}{c}{$\geq 30^\circ$ ($n=7$)} \\
\cmidrule(lr){2-4}\cmidrule(lr){5-7}
& PSNR$\uparrow$ & LPIPS$\downarrow$ & ReID sim.$\uparrow$ & PSNR$\uparrow$ & LPIPS$\downarrow$ & ReID sim.$\uparrow$ \\
\midrule
TrackDiffusion~\citep{li2025trackdiffusion} & 10.43$\pm$0.38 & 0.713$\pm$0.009 & 0.114$\pm$0.021 & 10.53$\pm$0.52 & 0.740$\pm$0.018 & 0.206$\pm$0.022 \\
Panacea$^\dagger$~\citep{wen2024panacea} & 12.37$\pm$0.32 & 0.667$\pm$0.018 & 0.164$\pm$0.021 & \textbf{13.74$\pm$0.79} & 0.731$\pm$0.043 & 0.107$\pm$0.037 \\
DreamForge~\citep{mei2024dreamforge} & 12.97$\pm$0.46 & 0.608$\pm$0.008 & 0.179$\pm$0.018 & 11.25$\pm$0.54 & 0.685$\pm$0.016 & 0.176$\pm$0.035 \\
MagicDrive-V2~\citep{gao2025magicdrivev2} & 13.59$\pm$0.59 & 0.581$\pm$0.012 & 0.178$\pm$0.021 & 11.84$\pm$0.87 & 0.616$\pm$0.021 & 0.159$\pm$0.042 \\
\midrule
\ours w/o memory & 14.39$\pm$0.58 & 0.505$\pm$0.012 & 0.241$\pm$0.021 & 13.63$\pm$0.69 & 0.573$\pm$0.023 & 0.259$\pm$0.031 \\
\textbf{Ours} & \textbf{15.08$\pm$0.59} & \textbf{0.496$\pm$0.012} & \textbf{0.316$\pm$0.022} & 13.65$\pm$0.53 & \textbf{0.563$\pm$0.028} & \textbf{0.291$\pm$0.041} \\
\bottomrule
\end{tabular}
}
\label{table:reappear_view}
\end{table}

\begin{figure}[htb!]
    \centering
    \includegraphics[width=\linewidth]{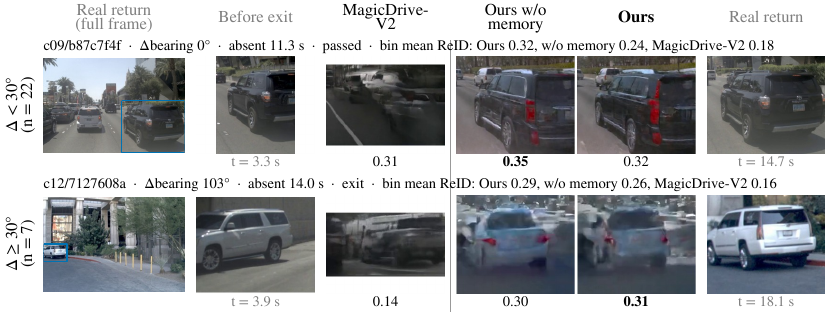}
    \caption{\textbf{Qualitative results: re-appearance by viewpoint change.} One scenario per bin of the bearing change between the target's last visible view and its return ($<$30$^\circ$ and $\geq$30$^\circ$), chosen as the one whose ReID similarity for ours is closest to our bin mean. Columns as in Fig.~\ref{fig:qual_reappear_absence}. With a large bearing change (bottom, 103$^\circ$), the returning view shows surfaces that were never seen before the exit (the SUV's rear), which cannot be recalled from memory: ours renders a plausible but differently coloured rear and gains little over the model without memory (bin means: memory gain $+0.075$ at $<$30$^\circ$ vs.\ $+0.033$ at $\geq$30$^\circ$). Crops are shown at their own aspect ratio, without stretching.}
    \label{fig:qual_reappear_view}
\end{figure}

\clearpage
\begin{rbtblock}
\section{Limitations}
\label{app:limitations}

\paragraph{Identity switches across chunks.}
The instance memory is retrieved by instance ID. If a vehicle fully leaves the view, a chunk boundary passes, and it returns under a different ID, \ours{} has no built-in mechanism to recover its identity and treats it as a new instance. Two points limit the practical impact. First, in simulation, identities are specified rather than estimated: scenes are composed or edited directly in the blocks world, so identities are consistent by construction, and ID switches arise only when reconstructing a real video whose IDs come from an upstream tracker. Second, such switches can be fixed on the blocks world itself before generation: since every instance is an explicit 3D block in world space, a returning instance can be re-associated with a stored one by class, box size and trajectory continuity, a lightweight step on the conditioning that is independent of the generator. %

\paragraph{Dependence on the training-set curation.}
Our training and evaluation scenes use dataset 3D boxes and HD maps (App.~\ref{app:requirements}). Although the model only consumes the rendered canvas and scenes can be built by the coding agent from a single image or video (App.~\ref{app:agent}), the quality of the curated training data still bounds the precision of the learned control.
\end{rbtblock}